\pdfoutput=1
\documentclass{article}

\usepackage[main, final]{neurips_2026}

\usepackage[utf8]{inputenc}
\usepackage[T1]{fontenc}

\usepackage{xcolor}
\definecolor{linkcolor}{HTML}{1B4F72} %
\usepackage[hidelinks,colorlinks=true,linkcolor=linkcolor,citecolor=linkcolor,urlcolor=linkcolor]{hyperref}
\usepackage{url}
\usepackage{microtype}
\usepackage{graphicx}
\usepackage{subcaption}
\usepackage{wrapfig}
\usepackage{booktabs}
\usepackage{placeins}
\usepackage{needspace}
\usepackage{etoolbox}
\usepackage{float}
\usepackage{longtable,array}
\usepackage{nicefrac}
\usepackage{amsmath}
\usepackage{amssymb}
\usepackage{mathtools}
\usepackage{amsthm}

\usepackage[capitalize,noabbrev]{cleveref}

\theoremstyle{plain}
\newtheorem{theorem}{Theorem}[section]
\newtheorem{proposition}[theorem]{Proposition}
\newtheorem{lemma}[theorem]{Lemma}

\theoremstyle{definition}

\theoremstyle{remark}

\newcommand{\F}{\mathcal{F}}
\newcommand{\E}{\mathbb{E}}
\newcommand{\Pp}{\mathbb{P}}

\newcommand{\w}{\mathbf{w}}
\newcounter{algorithm}
\newlength{\paperalgparskip}
\newenvironment{paperalgorithm}[2]{%
  \par\medskip\setlength{\paperalgparskip}{\parskip}%
  \noindent\begin{minipage}{\linewidth}\setlength{\parskip}{\paperalgparskip}%
  \refstepcounter{algorithm}%
  \noindent\textbf{Algorithm~\thealgorithm: #1}\label{#2}\par\smallskip
  \hrule\smallskip\begingroup\small
}{%
  \endgroup\par\smallskip\hrule\end{minipage}\par\medskip
}
\crefname{algorithm}{Algorithm}{Algorithms}
\Crefname{algorithm}{Algorithm}{Algorithms}

\usepackage{tikz}
\definecolor{redd}{HTML}{b30326}
\definecolor{bloo}{HTML}{3a4cc0}

\usetikzlibrary{arrows.meta,decorations.pathreplacing,calligraphy,positioning,backgrounds,matrix}

\definecolor{ourfirst}{HTML}{3498DB}

\definecolor{oursecond}{HTML}{1ABC9C}

\definecolor{ours}{HTML}{27AE60}

\definecolor{oursecondnocomp}{HTML}{76D7C4}

\definecolor{baseline}{HTML}{2C3E50}

\title{Adaptive Random Forests from Online Learning and Testing by Betting}

\author{%
    Salim I.~Amoukou\thanks{Correspondence to: Salim I. Amoukou
<salim.ibrahimamoukou@jpmorgan.com>}\\
  J.P. Morgan AI Research \\
  \And
  Saumitra Mishra\\
  J.P. Morgan AI Research \\
  \And
  Manuela Veloso\\
  J.P. Morgan AI Research \\
}

\hypersetup{pdftitle={Adaptive Random Forests from Online Learning and Testing by Betting},
  pdfauthor={Salim I. Amoukou, Saumitra Mishra, Manuela Veloso},
  pdfsubject={NeurIPS 2026},
  pdfkeywords={adaptive random forests, data streams, concept drift, online learning, learning with expert advice, dynamic regret, testing by betting, streaming gradient boosting}}

\begin{document}

\maketitle

\begin{abstract}
Online tree ensembles, notably Adaptive Random Forests (ARF), are standard for learning from non-stationary streams, yet key design choices remain largely heuristic. We revisit ARF from an online learning perspective and show that its design reduces to two questions: how to aggregate an evolving pool of trees, and how to renew that pool. For aggregation, we weight trees with an algorithm that has a dynamic regret guarantee, bounding the ensemble’s loss relative to the best time-varying mixture of tree losses in hindsight. For pool updates, we replace detector-driven resets with a multiscale schedule: trees receive different base lifetimes, and challengers are introduced ahead of each tree’s renewal deadline. Challengers train alongside incumbents, and anytime-valid tests on their paired losses determine promotion. We show that false promotions are controlled across all comparisons, that, with high probability, a challenger with a persistent advantage is promoted within a bounded delay if tested long enough, and that, under explicit coverage and quality conditions, the ensemble’s loss stays close to that of an oracle that restarts learning at every change point. On 33 real-world streams, our Online Random Forest (ORF) reduces aggregate loss relative to native ARF by 32.8\% in classification and 26.3\% in regression. The same reweighting lowers streaming gradient boosting’s aggregate loss, extending the approach beyond bagging.
\end{abstract}

\section{Introduction}
Many applications, from fraud detection to energy forecasting, learn from data streams whose generating distributions evolve over time. This non-stationarity, together with the streaming nature of the data, challenges traditional batch learning and motivates adaptive online algorithms.

In batch learning, tree ensembles such as Random Forests \citep{breiman2001random} and XGBoost \citep{chen2015xgboost} are strong baselines. Inspired by these methods, the data-stream literature has developed online ensembles by integrating bagging and boosting with concept-drift detectors \citep{ref_arf, bifet2010leveraging, bifet2009new, bifet2007learning, minku2011ddd} and heuristics for adding, resetting, or replacing base learners in response to distributional shifts. 

Despite their empirical success, existing streaming ensembles remain largely driven by heuristics, with limited theoretical guarantees for the overall system. We revisit these methods through the \emph{learning-with-expert-advice} framework \citep{littlestone1994weighted, vovk1990aggregating}. Taking \emph{Adaptive Random Forests} (ARF) \citep{ref_arf} as the representative algorithm, we replace its aggregation rule, drift detectors, and model-reset rules with mechanisms from \emph{online learning} \citep{orabona2025modernintroductiononlinelearning} and \emph{testing by betting}. The resulting framework is parameter-free (requiring no forgetting factor or prior knowledge of how the best tree weights in hindsight evolve over time) and detector-free; it adapts to non-stationarity automatically and improves substantially over ARF in our experiments. We also apply the same reweighting to Streaming Gradient Boosted Trees (SGBT), the leading boosting-based method, showing that the benefits extend beyond bagging-based ensembles.\looseness=-1

\section{Related works and contributions}
\paragraph{Streaming ensembles.}
Streaming ensembles are widely used for their empirical performance and, as in batch learning, fall into bagging- and boosting-based families.
Bagging methods, inspired by random forests \citep{breiman2001random}, include \emph{Adaptive Random Forests} (ARF) \citep{ref_arf,gomes2018adaptive}, \emph{Streaming Random Patches} (SRP) \citep{gomes2019streaming}, and \emph{Self-Optimising K-Nearest Leaves} (SOKNL) \citep{sun2022soknl}. ARF and SRP are strong baselines in recent comparative studies \citep{montiel2020adaptive,wang2022elastic,aspis2025driftmoe}; ARF is the standard reference for bagging-based stream learning.

Online boosting originated with OzaBoost \citep{oza2001online} and Online Smooth Boosting \citep{chen2012online}, and was later extended by methods such as AXGB \citep{montiel2020adaptive} and AdIter \citep{wang2022elastic}. Historically, bagging-based ensembles, especially ARF, have outperformed boosting approaches. More recently, \emph{Streaming Gradient Boosted Trees} (SGBT) \citep{gunasekara2024gradient,gunasekara2025gradient} have shown competitive or better results in some settings.
While most work focuses on classification \citep{read2025supervised}, regression methods include ARF \citep{gomes2018adaptive}, SGBT \citep{gunasekara2025gradient}, and SOKNL \citep{sun2022soknl}. In this work we target ARF, the leading bagging-based method and a strong choice for both tasks, and later test whether a detached prediction correction also benefits SGBT, its boosting counterpart.

\paragraph{Drift handling: heuristics vs.\ theory.}
A central design question in streaming ensembles is how to respond to concept drift. The dominant paradigm, exemplified by ARF, is heuristic and reactive: each base learner is paired with a drift detector (e.g., ADWIN \citep{bifet2007learning}), and detected drift triggers the creation or replacement of models. This ``detect-then-reset'' strategy introduces sensitive hyperparameters that can substantially affect performance \citep{read2025supervised}.

This heuristic evolution contrasts with the field's theoretical origins in \emph{Learning with Expert Advice} (LwE).
At a high level, many streaming ensembles can be interpreted as instances of the \emph{Multiplicative Weights} algorithm \citep{littlestone1994weighted, blum1997empirical}. Early systems also explicitly used meta-weights with pool management \citep{kolter2005using, kolter2007dynamic}, including strategies for adding/removing learners under drift, and came with theoretical guarantees. Recent methods introduced additional heuristic components via bagging and ad hoc reset strategies, culminating in modern algorithms such as ARF and SRP. Parallel developments occurred in online boosting, beginning with the seminal works of \citet{freund1995desicion,freund1996game} and extending to recent methods such as SGBT \citep{gunasekara2025gradient}. Over time, the original theoretical foundations and guarantees underlying these approaches, as in \citet{kolter2005using, kolter2007dynamic}, have largely receded, as research has prioritized empirical performance through heuristic design choices over formal analysis.

\paragraph{Our contribution.}
We revisit ARF through the LwE framework and modify two components:
\begin{enumerate}
    \item \textbf{Meta-weighting.}
    We replace ARF's native aggregation, running-accuracy-weighted voting in classification and median predictions in regression, with an online weighting rule having theoretical guarantees for tracking changing mixtures of trees, making it better suited to non-stationary environments.
    \item \textbf{Pool updates.}
    We remove the explicit drift detectors, which react only after a change is detected, in favor of a proactive scheme that (i) generates candidate restarts across multiple time scales using geometric lifetimes \citep{jun2017improved,gopalan2007estimating,woodruff2007efficient}, and (ii) certifies challenger promotions with anytime-valid statistical tests built by testing by betting \citep{shafer2001probability, shafer2011test, hendriks2018test,orabona2023tight}.
\end{enumerate}
We call the method that changes only the aggregation ARF-W (ARF with adaptive weighting); our main method, Online Random Forest (ORF), additionally replaces the detector-based lifecycle. The result is an ARF-style ensemble with a conditional end-to-end theoretical performance guarantee that also outperforms the original ARF empirically. The same aggregation further improves SGBT, the leading boosting method.

\newpage
\section{A unifying framework}
Our goal is to design an online ensemble for non-stationary data streams that (i) continuously incorporates new observations, (ii) forgets obsolete information, and (iii) admits performance guarantees. We formalize this objective within the framework of \emph{learning with expert advice}, which subsumes many practical streaming ensembles. At each round $t=1,\ldots,T$,  the covariates $\boldsymbol x_t$ are observed
before the outcome $\boldsymbol y_t$:
\begin{enumerate}
    \item \textbf{Expert pool.} A set of $1\le n_t\le N$ experts $\mathcal{M}_t=\{m_{t,1},\ldots,m_{t, n_t}\}$ is available. Each $m_{t,i}$ produces advice $p_{t,i}=m_{t,i}(\boldsymbol x_t)$ upon observing $\boldsymbol{x}_t$. Experts may be static or incremental learners (e.g., Hoeffding Trees \citep{domingos2000mining}), whose internal states evolve over time.
    
     \item \textbf{Meta-weights.} The meta-algorithm selects weights $\boldsymbol{w}_t$ in the simplex
    \[
     \Delta_{n_t} := \Bigl\{\boldsymbol{w}\in\mathbb{R}^{n_t}_{+}:\ \sum_{i=1}^{n_t} w_i = 1\Bigr\}.
    \]
    We denote this procedure by $\mathcal W$.
    
    \item \textbf{Ensemble prediction.} The ensemble predicts $\widehat{\boldsymbol y}_t=\sum_iw_{t,i}p_{t,i}$.
    \item \textbf{Loss feedback.} After observing $\boldsymbol y_t$, define the
    individual losses $l_{t,i}=l_t(m_{t,i})=\ell(\boldsymbol y_t,p_{t,i})$ and
    the ensemble loss $\ell_t(\mathbf w)=\ell(\boldsymbol y_t,\sum_iw_ip_{t,i})$.
    Write $\bar\ell_t(\mathbf w)=\langle\mathbf w,\boldsymbol l_t\rangle$
    for the weighted average of individual losses. For convex prediction loss,
    averaging predictions incurs no more loss than averaging their individual
    losses: $\ell_t(\mathbf w)\le\bar\ell_t(\mathbf w)$.
    \item \textbf{Meta-update.} The meta-algorithm $\mathcal W$ updates its state from the individual losses $\boldsymbol l_t=(l_{t,1},\ldots,l_{t,n_t})$ and selects the next round's weights. 
    
    \item \textbf{Pool update (base learning).} After scoring, the base learners train on the current observation according to their training rules. Pool-management decisions may add, remove, or restart models before a subsequent prediction.
\end{enumerate}
We represent the pool by $N$ reusable slots, representing the maximum pool size, with one weight coordinate per slot, and assign zero prediction weight to inactive slots. A replacement model occupies the same slot and uses the same weight coordinate. This formulation separates \emph{Pool update (base learning)} (training and managing $\mathcal M_t$) from \emph{meta-learning} (choosing $\boldsymbol w_t$). Many state-of-the-art algorithms, including ARF, SGBT, and AXGB, can be viewed as specific instantiations of this general framework. They differ primarily in their implementation of four components: the base model and its training, the weight update rule, the trigger for pool updates, and the pool-management mechanism. Table~\ref{tab:baseline-comparison} in Appendix~\ref{app:components} compares these components across forest and boosting methods. We thus address two questions: \textbf{(1)} Given a pool of trees, how should we weight their predictions? \textbf{(2)} Given a weighting rule, how should we update the pool? In the following sections, we keep ARF as is except for two components, for which we present principled replacements: the weight update rule and the pool-management mechanism.

\section{Adaptive meta-weighting}

Native ARF classification aggregates tree predictions via weighted majority voting, where each tree's vote is weighted by its running accuracy. This performance-weighted scheme is closely related to Hedge, or exponential weights, with update $w_{t+1,i}\propto w_{t,i}\exp(-\gamma l_{t,i})$ on a fixed set of slots. The learning rate $\gamma>0$ sets how strongly recent losses move the weights. In non-stationary streams, two key limitations arise. First, the right learning rate depends on the unknown rate of drift. Second, the standard Hedge guarantee compares with the \emph{best single expert in hindsight}, controlling $R_T=\sum_{t=1}^T\bar\ell_t(\boldsymbol w_t)-\min_i\sum_{t=1}^Tl_{t,i}$. This fixed comparator is weak under concept drift: one expert may be best for $t\le T/2$ and another for $t>T/2$.

\Needspace{8\baselineskip}
\paragraph{A changing benchmark.}
Consider a hypothetical allocation $u_t\in\Delta_N$ of weight across the
current trees on each round. It may keep the same allocation during a stable
period and shift weight as different trees become useful. We score it by
$\bar\ell_t(u_t)$, the weighted average of those trees' individual losses.
\emph{Dynamic regret} measures our extra cumulative weighted loss relative
to this changing benchmark:
\[
 R_T(u)=\sum_{t=1}^T\bigl[\bar\ell_t(\w_t)-\bar\ell_t(u_t)\bigr],
 \qquad u=(u_1,\ldots,u_T).
\]
To measure how much the benchmark changes, define its total reallocated weight
\[
 P_T(u)=\frac12\sum_{t=2}^T\|u_t-u_{t-1}\|_1.
\]
Moving from $(0.8,0.2)$ to $(0.7,0.3)$ contributes $0.1$; moving all weight
from one slot to another contributes one. Our goal is therefore an online algorithm whose regret grows slowly with
$P_T(u)$, without knowing this variation in advance.

\emph{Adaptive learning for Dynamic EnviRonment} (ADER)
\citep{zhang2018adaptiveonline}, presented as Algorithm~14.1 in
\citet{orabona2025modernintroductiononlinelearning}, provides such a
guarantee. Another possibility is \emph{Mirror-Descent Weighting} (MDW): Algorithm~2 of
\citet{jacobsen2022parameterfreemirror}, combined with the available-slot
reduction (Appendix~\ref{app:dr-main}). 

\begin{theorem}[Dynamic regret for changing tree weights]
\label{thm:pathwise_weighting}
Use either exact MDW (Appendix~\ref{app:dr-main}) or exact
ADER weighting (Appendix~\ref{app:ader-alternative}), with $N$ slots, horizon
$T\ge1$, and at least one available slot on each round.
If $l_{t,i}\in[0,1]$, then, for a universal constant $c_{\rm DR}>0$,
simultaneously for every $u_1,\ldots,u_T\in\Delta_N$ supported on the
available slots,
\begin{equation}
 R_T(u)\le
 \underbrace{\begin{cases}
 c_{\rm DR}\sqrt{NT\,[1+P_T(u)]\log(eT)},&\textnormal{MDW},\\[2pt]
 4\sqrt{NT\,[1+P_T(u)+\log(4+\log T)]},&\textnormal{ADER}.
 \end{cases}}_{\textnormal{cost of adapting to changing weights}}
 \label{eq:meta_pathwise}
\end{equation}
If the prediction loss is convex on a domain containing the model predictions,
then the same upper bounds apply to $\sum_{t=1}^T\ell_t(\w_t)-\sum_{t=1}^T\bar\ell_t(u_t).$
\end{theorem}

\paragraph{Interpretation.}
The guarantee holds simultaneously for every weight sequence supported on the available slots. In particular, it applies to the \textit{best changing mixture of trees in hindsight}: a sequence \(u^\star\) minimizing \(\sum_{t=1}^T\bar\ell_t(u_t)\) over these sequences subject to a total-reallocation budget \(P_T(u)\le P\), whenever this class is nonempty. For fixed $N$, the adaptation cost divided by $T$ tends to zero
when $P=o(T)$ for ADER and $P=o(T/\log(eT))$ for MDW, meaning that the total weight movement grows more slowly than the stream length. Under convexity, the forest's average prediction loss is therefore
at most the minimum average weighted individual-tree loss among these
mixture sequences, plus a vanishing term. Proposition~\ref{prop:ader_energy}
gives a sharper, data-dependent bound for ADER.

Tracking regret gives a concrete special case. If $u_t=e_{i_t}$ selects one available slot per
round and changes slots $m$ times, then $P_T(u)=m$ and the benchmark's
cumulative loss is $\sum_{t=1}^T l_{t,i_t}$. For fixed $N$, the cost per round
tends to zero when $m=o(T)$ for ADER and $m=o(T/\log(eT))$ for MDW.
Thus, the forest can compete with the best such sequence at vanishing average
cost even with an increasing number of switches satisfying these conditions.
Replacing a tree within the same slot adds no switch
or weight movement; the benchmark uses the slot's current occupant.

\section{Detector-free update scheduling}
The previous section showed how to weight a given expert pool adaptively. Under non-stationarity this is not enough: the pool itself must also evolve.

Most streaming ensembles rely on explicit \emph{concept-drift detectors} to trigger model resets or retraining. These detectors typically depend on heuristic thresholds, which can lead to instability, delayed reactions to shifts, or sensitivity to transient noise \citep{read2025supervised}. ARF, for example, employs two detectors with distinct thresholds: a \emph{warning} threshold to begin training a new model and a \emph{drift} threshold to replace an existing model.

We eliminate explicit threshold-based detectors and introduce a principled, self-regulating mechanism that maintains a diverse and adaptive expert pool. Our design has two components:
(i) \emph{geometric scheduling}, which assigns slots different base lifetimes, providing frequent fresh starts at short scales and longer comparisons at larger scales;
and (ii) \emph{competitive replacement}, which decides when a scheduled candidate has enough evidence against the incumbent to justify promotion.

\subsection{Geometric scheduling (finite slots)}
\label{sec:finite-slot-framework}

One could instantiate a fresh expert at every round, covering all possible restart times and ensuring that the meta-learner has access to a model trained from each potential change point. However, this would lead to an unboundedly growing expert pool, limiting scalability. Instead, we use a finite set of reusable slots with geometric base lifetimes \citep{hazan2009efficient,daniely2015strongly}.

\paragraph{Slots, lifetimes, and availability.}
Partition the $N$ slots as $[N]=\mathcal P\mathbin{\dot\cup}\mathcal D$, with permanent slots $\mathcal P\ne\varnothing$ and dynamic slots $\mathcal D$. Each slot $i$ holds an incumbent $m_i^{(t)}$ and one weight coordinate. Permanent incumbents never expire and remain available. Assign each dynamic slot a fixed lifetime $L_i\in\mathcal L:=\{\max\{L_{\min},2^k\}:k=0,\ldots,K-1\}$, where $L_{\min}\ge2$ is even and $K\ge1$ is an integer. Each dynamic slot may also hold one nonvoting challenger, giving at most $N+|\mathcal D|$ live learners. A pre-outcome availability rule may select which dynamic incumbents may receive weight.

\begin{figure}[!ht]
\centering
\begin{tikzpicture}[
  >=Stealth, font=\footnotesize, line cap=round, line join=round,
  state/.style={draw=black!65, rounded corners=2pt, line width=0.6pt,
    align=center, inner sep=3pt, minimum height=0.8cm},
  outcome/.style={state, text width=3.65cm, minimum height=1.1cm},
  flow/.style={-{Stealth[length=1.7mm,width=1.4mm]}, line width=0.7pt, shorten >=0.5pt}
]
\node[state, text width=2.8cm, fill=black!3] (fresh) at (0,0)
  {\textbf{Fresh incumbent}\\Installed at round $c$};
\node[state, text width=3.65cm, fill=blue!5] (pair) at (4.6,0)
  {\textbf{Incumbent and challenger}\\Both scored before training};
\draw[flow] (fresh.east) -- node[above, font=\scriptsize] {$L/2$} (pair.west);
\node[outcome, fill=green!7] (promote) at (0,-1.25)
  {\textbf{Certified promotion}\\Keep challenger and its birth;\\restart the $L$-round deadline};
\node[outcome, fill=blue!5] (retain) at (4.6,-1.25)
  {\textbf{Deadline retention}\\Keep incumbent; extend by $L$;\\new challenger next round};
\node[outcome, fill=orange!8] (renew) at (9.2,-1.25)
  {\textbf{Fresh renewal}\\Install a new incumbent;\\challenger after $L/2$ rounds};
\draw[flow, rounded corners=2pt]
  (pair.south west) -- ++(-0.35,-0.10) |- (promote.east);
\draw[flow] (pair.south) -- (retain.north);
\draw[flow, rounded corners=2pt]
  (pair.south east) -- ++(0.35,-0.10) |- (renew.west);
\node[align=left, text width=4.2cm, font=\footnotesize, anchor=west]
  at (7.25,0) {Only incumbents vote. Challengers supply paired comparisons.};
\end{tikzpicture}
\caption{Finite-slot lifecycle for a dynamic slot with base lifetime $L$. Certification is checked before the deadline retention check; without certification, the retention check determines retention or fresh renewal. Promotion preserves the challenger's training and birth history. All transitions preserve the slot's optimizer state.}
\label{fig:schedule}
\end{figure}
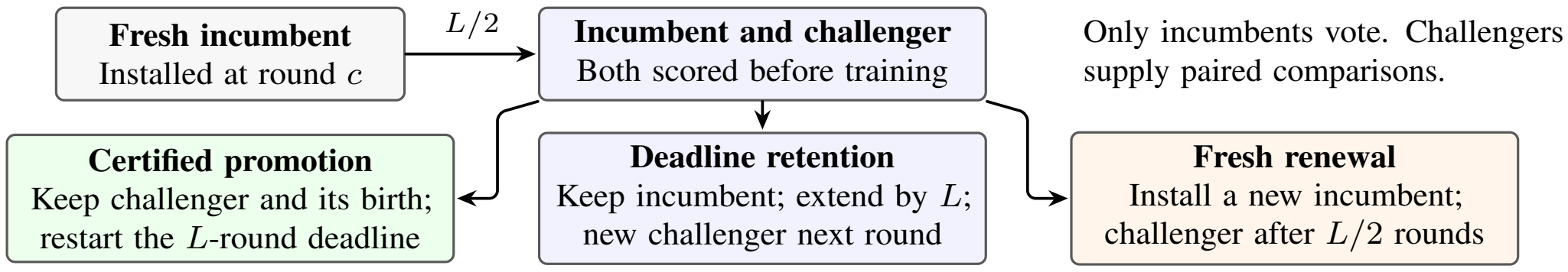

\paragraph{Challenger creation and lifecycle outcomes.}
Each dynamic slot maintains an \emph{incumbent} tree and may introduce a \emph{challenger} as a candidate replacement. Two mechanisms govern this process: \emph{certification}, which promotes the challenger when sufficient evidence from paired loss observations indicates superior performance, and a \emph{deadline retention check}, which determines whether to retain the incumbent or replace it with a fresh tree if certification has not occurred. Fix a dynamic slot and write $L=L_i$. A fresh incumbent started at $c$ has deadline $c+L$ and creates its challenger at $c+L/2$. All live learners are scored before any update. Before each prediction, certification based on earlier paired observations takes priority over the deadline retention check. Promoting a challenger born at $b$ in round $v$ preserves its state and birth time, sets its deadline to $v+L$, and schedules the next challenger at $\max\{v+1,b+L/2\}$. At an uncertified deadline $e$, the retention check either retains the incumbent, up to a maximum of $R_{\max}\ge0$ retentions since its entry as incumbent, or replaces it with a fresh tree. Retention extends the deadline to $e+L$, discards the current challenger, and starts a new one at $e+1$. All transitions preserve the slot's optimizer state and comparison counter. Figure~\ref{fig:schedule} summarizes these rules; Appendix~\ref{app:evsame_service} provides the bookkeeping and timing proofs.\looseness=-1

\paragraph{Practical instantiation.}
The evaluated ORF uses 100 slots, four permanent and 96 dynamic, with $K=48$, $L_{\min}=50$, and $R_{\max}=64$. It assigns one to three slots per power, most densely at $2^6\le L\le2^{17}$, and maintains at most 196 live trees. Base learning follows ARF; MDW supplies the primary weights, with an ADER variant evaluated separately. Appendix~\ref{app:forest-algorithms} provides the full algorithmic details.\looseness=-1

\subsection{Competitive replacement via testing by betting}
\label{sec:replacement}

The schedule above regularly creates fresh challengers. We compare each challenger with its incumbent as new outcomes arrive and promote it when enough evidence accumulates. To make this decision without fixing the comparison length in advance, we use \emph{testing by betting}~\citep{grunwald2020safe,shafer_2024,choe2024comparing}. Growing betting wealth provides evidence against the null that the challenger has no conditional advantage.

\paragraph{Incumbent--challenger advantage and null.}
Assume losses lie in $[0,1]$. Index each comparison by its dynamic slot $i$ and a counter $q\ge1$ that increments whenever a new comparison begins in that slot. Let $c_{i,q}$ denote the challenger created at round $s=s_{i,q}$ and $m_{i,q}$ the incumbent active at that time. Their identities remain fixed throughout the comparison, although both trees may continue training. The comparison terminates if either tree is replaced.
On each round $t\ge s$ while the comparison is active, define the \emph{prequential advantage} using losses from predictions made before observing the outcome:
$A_t^{(i,q)}:=l_t(m_{i,q})-l_t(c_{i,q})\in[-1,1]$.
Positive values indicate that the challenger incurs less loss than the incumbent.
Let $\F_{t^-}$ contain the information available before the current outcome, including the covariates, model predictions, and observation decision. We test the one-sided conditional null
$H_0^{(i,q)}:\ \E[A_t^{(i,q)}\mid\F_{t^-}]\le0$
almost surely on every round: given everything known before the outcome, the challenger is not expected to beat the incumbent on any round. We omit the superscripts when the comparison is clear.

\paragraph{Testing by betting.}
A bettor starts with wealth $W_{s-1}=1$ and, at each time $t\ge s$, stakes a fraction $\beta_t\in[0,1]$ of it on the challenger winning the round. The fraction is chosen before the outcome, using only the information in $\F_{t^-}$ (a \emph{predictable} choice).
After observing $A_t$, the wealth is updated as $W_t = W_{t-1}(1+\beta_t A_t)$.
Under the null, these bets have no positive expected return. Ville's inequality bounds the chance that wealth ever reaches $1/\alpha$ by $\alpha$: $\Pp_{H_0^{(i,q)}}(\sup_{t\ge s}W_t\ge1/\alpha)\le\alpha$ for any test level $\alpha\in(0,1)$. We can therefore check the threshold after every observation while retaining this error bound (\emph{anytime validity}). A crossing is evidence against the conditional null. We next show how to adaptively select the betting fractions using an online portfolio strategy with a log-wealth guarantee relative to the best fixed fraction in hindsight, enabling rapid detection of challenger improvements.

\paragraph{Portfolio-selection view.}
Following~\citet{orabona2023tight}, we can view the betting game as a portfolio with two assets: one keeps its value, and the other's return follows the challenger's advantage.
Their returns are $R_t^{(0)} := 1$ and $R_t^{(1)} := 1 + A_t \in [0,2]$.
Investing a fraction $\beta_t$ in asset $1$ and $1-\beta_t$ in asset $0$ yields the gross return
$ (1-\beta_t)R_t^{(0)} + \beta_t R_t^{(1)} \;=\; 1+\beta_t A_t$,
which is the one-step wealth multiplier of the betting game.
Designing a powerful anytime-valid test therefore reduces to selecting an effective online portfolio strategy.

We use the \emph{Universal Portfolio} (UP), which averages the wealth of all constant betting fractions $\beta\in[0,1]$ under a Jeffreys prior $F_+=\mathrm{Beta}(\tfrac12,\tfrac12)$ \citep{cover1996universal,orabona2023tight}. Fractions that have accumulated more wealth have more influence on the next bet. After any $n\ge1$ paired observations, its log wealth is at most $\log(2\sqrt n)$ below that of the best constant betting fraction in hindsight (Lemma~\ref{lem:up_regret_lb}). Appendix~\ref{sec:up_eprocess} gives the exact mixture.
At level $\alpha_{i,q}$, the comparison \emph{certifies} the challenger at the first threshold crossing,
$\tau_{i,q}:=\inf\{t\ge s_{i,q}:W_t\ge1/\alpha_{i,q}\}$.
To control errors across the whole stream, we assign each comparison a share of a total error budget $\alpha$.

\begin{theorem}[Global false-certification control]
\label{thm:certification_main}
Let $\alpha\in(0,1)$. Assign prespecified levels $\alpha_a>0$ to a countable family of distinct, predictably instantiated fixed-pair comparisons, with $\sum_a\alpha_a\le\alpha$. Under any fixed data-generating law, the probability that any comparison whose conditional null holds almost surely throughout its active lifetime certifies is at most $\alpha$.
\end{theorem}

Allocating comparison levels with total sum at most $\alpha$ controls false certifications across the entire stream (Theorem~\ref{thm:global_alpha}, Appendix~\ref{app:up}). For efficiency, we use four equally weighted betting fractions ${1/8,1/4,1/2,1}$, which retain anytime validity and achieved identical empirical performance to the continuous version. Proposition~\ref{prop:delay} establishes the certification-delay bound for the continuous version.

\paragraph{Is this a drift detector?}
Our method can be seen as an implicit drift detector, but it differs from classical approaches. Standard detectors flag distributional change via thresholded statistics, which requires careful tuning. We replace arbitrary drift thresholds with structured competition within the model class itself. Our approach is better viewed as evidence-based model selection rather than drift detection.
\par

\newpage
\section{Theoretical guarantees}
\label{sec:theory}
We now compare the ensemble with an oracle that knows when to restart.
Scheduling determines when fresh candidates are created, testing decides
when there is evidence to promote them, and weighting determines their
contribution to prediction. For analysis, fix deterministic reference boundaries
$1=\tau_1<\cdots<\tau_{S+1}=T+1$, with episodes
$I_s=[\tau_s:\tau_{s+1}-1]$ of length $L_s$. 
The oracle restarts a fresh tree $m_s^\star$ at each $\tau_s$, predicting
each outcome before using it to update that tree.

\subsection{Coverage of unknown change times}

We first show that the finite-slot lifecycle provides \emph{coverage}: fresh learners are created near any change point and remain alive long enough to accumulate observations. Both a fresh incumbent installed by renewal and a fresh challenger provide such a restart.
\begin{proposition}[Finite-slot multi-scale coverage]
\label{prop:coverage}
Follow the lifecycle of Section~\ref{sec:finite-slot-framework}, starting from a fresh initialization. Fix a dynamic slot with even base lifetime $L\ge2$ and any round $\tau$ at or after initialization. In a continued execution, the first fresh incumbent or challenger born at or after $\tau$ has birth time $b$ satisfying $0\le b-\tau\le L-1$.
The model born at $b$ remains alive and is scored on rounds $b,\ldots,b+L/2-1$, possibly changing from challenger to incumbent. The birth and all $L/2$ scoring rounds occur within the finite horizon whenever $\tau+3L/2-2\le T$.
\end{proposition}

Thus, after any change point, each maintained scale creates a fresh learner within at most $L-1$ rounds and gives it at least $L/2$ rounds to learn from new observations. This guarantees opportunities for adaptation, but not that the learner will be selected for prediction or achieve good performance, which are addressed in the result below (proof in Appendix~\ref{app:evsame_service}).
For certification, the lifecycle also ensures regular opportunities to compare challengers against incumbents. New challengers are created at most $3L/2-1$ rounds apart, and each receives at least $L/2$ rounds of paired evaluation , unless sufficient evidence allows earlier certification (Proposition~\ref{prop:evsame_service}).

\subsection{Certification delay under persistent advantage}
Before contributing to prediction, a challenger must accumulate enough
evidence to be \emph{certified}.
The next result allows an initial learning period, then assumes a persistent
expected advantage over the same paired incumbent.

\begin{proposition}[Certification delay]
\label{prop:delay}
Consider a fixed incumbent–challenger pair using the continuous Jeffreys-mixture test at level $\alpha\in(0,1)$, and fix $\delta\in(0,1)$. Suppose the first $n_0$ paired observations may have arbitrary advantages in $[-1,1]$, but from that point onward, the challenger has a conditional expected advantage of at least $\Delta\in(0,1]$ on every round in which the comparison remains active. If the pair remains active long enough, then with probability at least $1-\delta$, certification occurs within
\[
 D_{\rm obs}=n_0+
 O\!\left(\frac{n_0}{\Delta}+
 \frac{\log(1/\alpha)+\log(1/\delta)+\log(e/\Delta)}{\Delta^2}\right)
 \quad\text{\itshape actual paired observations.}
\]
\end{proposition}
The bound captures two intuitive effects. First, smaller advantages require more observations to distinguish from random fluctuations, yielding the $\Delta^{-2}$ dependence up to logarithmic factors. Second, unfavorable early observations can delay certification, contributing the $n_0/\Delta$ term. Thus, a sustained challenger advantage leads to certification with high probability, provided the comparison remains active long enough. For the continuous-test version of ORF, the lifecycle guarantees sufficient time for certification whenever $D_{\rm obs}\le L/2$ and enough rounds remain in the stream.

\subsection{End-to-end guarantee}
\label{sec:end2end}

We now connect the lifecycle guarantees to the forest's predictive performance by comparing ORF with an oracle that restarts a learner at each reference boundary. Although ORF cannot restart exactly at these boundaries, its coverage guarantee ensures that fresh learners are created within a bounded delay and given opportunities to adapt. Since they use the same base-learning algorithm on post-change observations, their performance may approach that of the oracle when the regime remains sufficiently stable.

This motivates considering a reference mixture $u_t$ over the currently available trees, whose conditional expected loss is assumed to be within $\varepsilon_s$ of the oracle's on certain \emph{useful rounds}. Both the reference weights and useful rounds are determined before observing the current outcome. Theorem~\ref{thm:pathwise_weighting} then bounds the additional loss from learning to track these changing mixtures online.

\begin{theorem}[End-to-end guarantee]
\label{thm:end2end_main_simple}
Use the exact MDW of Theorem~\ref{thm:pathwise_weighting}, with
convex prediction loss in \([0,1]\) for the forest, its models, and the
restarted reference.
Let a predictable rule choose weights \(u_t\in\Delta_N\) over the
currently available models and designate useful rounds before observing
the current outcome. Put \(u=(u_1,\ldots,u_T)\). For fixed
\(\varepsilon_s\in[0,1]\), assume on useful rounds of episode \(I_s\) that $\mathbb E[\bar\ell_t(u_t)-l_t(m_s^\star)\mid\mathcal F_{t^-}]\le\varepsilon_s$.
For deterministic bounds \(0\le g_s\le L_s\), suppose that, with probability at
least \(1-\delta_{\rm cov}\), each episode has at most \(g_s\) non-useful rounds.
Then, for every \(\delta_{\rm loss}\in(0,1)\), with probability at least
\(1-\delta_{\rm cov}-\delta_{\rm loss}\),
\begin{equation}
\begin{aligned}
 \sum_{t=1}^T\ell_t(\w_t)
 -\underbrace{\sum_{s=1}^S\sum_{t\in I_s}l_t(m_s^\star)}_{L_T^\star}
 \le{}&
 \underbrace{\sum_s g_s}_{\textnormal{coverage delay}}
 +\underbrace{\sum_s(L_s-g_s)\varepsilon_s}_{\textnormal{approximation error}}\\
 &+\underbrace{c_{\rm DR}\sqrt{NT\,[1+P_T(u)]\log(eT)}}_{\textnormal{dynamic-regret cost}}
 +\underbrace{\sqrt{2T\log(1/\delta_{\rm loss})}}_{\textnormal{loss fluctuations}}.
\end{aligned}
\label{eq:end2end_oracle_main}
\end{equation}
For exact ADER weighting, the same guarantee holds with the dynamic-regret
cost replaced by $4\sqrt{NT[1+P_T(u)+\log(4+\log T)]}$ or by~\eqref{eq:ader_energy}.
\end{theorem}

The bound separates four sources of additional loss relative to the oracle: rounds without a sufficiently competitive tree, the approximation error on useful rounds, the cost of tracking changing mixture weights, and random loss fluctuations. Thus, when the lifecycle provides timely access to well-adapted trees, the forest can approach the oracle's performance, with the remaining gap controlled by the approximation error and dynamic-regret cost (proof in
Appendix~\ref{app:episode_proof}).

\section{Experiments}
\begin{table}[t]
\centering
\caption{\textbf{Primary results with native (N) and uniform (U) ARF100.} Mean $\pm$ sample SD over three seeds; lower is better. Bold marks the minimum among all four methods, not significance. GM rows give geometric-mean loss ratios to native ARF100.}
\label{tab:main-datasets}
\footnotesize
\setlength{\tabcolsep}{3pt}
\renewcommand{\arraystretch}{0.97}
\begin{tabular}{@{}lrrrr@{}}
\toprule
Dataset & ARF100-N & ARF100-U & ARF-W & ORF \\
\midrule
\multicolumn{5}{@{}l}{\textit{Classification: half-Brier $\times10^3$}} \\
Bank Marketing & $81.89\,{\scriptstyle\pm}\,0.08$ & $81.90\,{\scriptstyle\pm}\,0.08$ & $\mathbf{81.39}\,{\scriptstyle\pm}\,0.12$ & $81.50\,{\scriptstyle\pm}\,0.22$ \\
Covtype & $103.0\,{\scriptstyle\pm}\,0.2$ & $105.3\,{\scriptstyle\pm}\,0.3$ & $\mathbf{71.40}\,{\scriptstyle\pm}\,0.36$ & $74.61\,{\scriptstyle\pm}\,0.42$ \\
EEG Eye State & $17.00\,{\scriptstyle\pm}\,0.18$ & $17.19\,{\scriptstyle\pm}\,0.19$ & $7.691\,{\scriptstyle\pm}\,0.332$ & $\mathbf{6.090}\,{\scriptstyle\pm}\,0.112$ \\
Elec2 & $80.83\,{\scriptstyle\pm}\,0.27$ & $81.38\,{\scriptstyle\pm}\,0.23$ & $55.04\,{\scriptstyle\pm}\,0.36$ & $\mathbf{53.35}\,{\scriptstyle\pm}\,0.13$ \\
Gas Sensor Drift & $141.0\,{\scriptstyle\pm}\,2.4$ & $147.5\,{\scriptstyle\pm}\,2.3$ & $87.49\,{\scriptstyle\pm}\,1.93$ & $\mathbf{52.21}\,{\scriptstyle\pm}\,0.73$ \\
Hotel Bookings & $120.1\,{\scriptstyle\pm}\,0.3$ & $121.0\,{\scriptstyle\pm}\,0.4$ & $90.53\,{\scriptstyle\pm}\,0.02$ & $\mathbf{69.87}\,{\scriptstyle\pm}\,0.18$ \\
HTTP-KDD99 & $\mathbf{0.005}\,{\scriptstyle\pm}\,0.000$ & $\mathbf{0.005}\,{\scriptstyle\pm}\,0.000$ & $\mathbf{0.005}\,{\scriptstyle\pm}\,0.000$ & $\mathbf{0.005}\,{\scriptstyle\pm}\,0.000$ \\
Image Segments & $156.1\,{\scriptstyle\pm}\,3.4$ & $162.0\,{\scriptstyle\pm}\,2.8$ & $109.3\,{\scriptstyle\pm}\,3.4$ & $\mathbf{88.84}\,{\scriptstyle\pm}\,4.47$ \\
INSECTS abrupt & $185.3\,{\scriptstyle\pm}\,0.8$ & $186.8\,{\scriptstyle\pm}\,0.8$ & $\mathbf{175.9}\,{\scriptstyle\pm}\,0.5$ & $176.6\,{\scriptstyle\pm}\,1.1$ \\
INSECTS gradual & $163.6\,{\scriptstyle\pm}\,0.5$ & $165.1\,{\scriptstyle\pm}\,0.5$ & $\mathbf{151.7}\,{\scriptstyle\pm}\,0.8$ & $153.4\,{\scriptstyle\pm}\,0.9$ \\
INSECTS recurring & $159.9\,{\scriptstyle\pm}\,0.1$ & $161.0\,{\scriptstyle\pm}\,0.1$ & $\mathbf{152.3}\,{\scriptstyle\pm}\,0.3$ & $157.6\,{\scriptstyle\pm}\,0.6$ \\
NOAA Weather & $145.6\,{\scriptstyle\pm}\,0.3$ & $145.7\,{\scriptstyle\pm}\,0.3$ & $\mathbf{144.8}\,{\scriptstyle\pm}\,0.1$ & $145.2\,{\scriptstyle\pm}\,0.5$ \\
Occupancy Detection & $9.667\,{\scriptstyle\pm}\,0.104$ & $9.700\,{\scriptstyle\pm}\,0.110$ & $6.377\,{\scriptstyle\pm}\,0.052$ & $\mathbf{5.877}\,{\scriptstyle\pm}\,0.102$ \\
Phishing & $73.71\,{\scriptstyle\pm}\,0.35$ & $74.18\,{\scriptstyle\pm}\,0.32$ & $\mathbf{70.77}\,{\scriptstyle\pm}\,0.73$ & $71.71\,{\scriptstyle\pm}\,0.84$ \\
Rialto & $195.7\,{\scriptstyle\pm}\,0.2$ & $213.1\,{\scriptstyle\pm}\,0.9$ & $147.2\,{\scriptstyle\pm}\,0.1$ & $\mathbf{126.9}\,{\scriptstyle\pm}\,0.3$ \\
Room Occupancy & $11.88\,{\scriptstyle\pm}\,0.08$ & $12.08\,{\scriptstyle\pm}\,0.07$ & $4.781\,{\scriptstyle\pm}\,0.292$ & $\mathbf{3.843}\,{\scriptstyle\pm}\,0.085$ \\
Spam & $85.15\,{\scriptstyle\pm}\,0.39$ & $86.72\,{\scriptstyle\pm}\,0.44$ & $46.86\,{\scriptstyle\pm}\,0.77$ & $\mathbf{43.05}\,{\scriptstyle\pm}\,0.81$ \\
\addlinespace[1pt]
\textit{GM ratio to native} & 1.000 & 1.017 & 0.741 & 0.672 \\
\midrule
\multicolumn{5}{@{}l}{\textit{Regression: tail-robust MAE}} \\
Abalone & $1.403\,{\scriptstyle\pm}\,0.006$ & $1.396\,{\scriptstyle\pm}\,0.005$ & $1.315\,{\scriptstyle\pm}\,0.007$ & $\mathbf{1.285}\,{\scriptstyle\pm}\,0.002$ \\
Air Quality CO & $0.3697\,{\scriptstyle\pm}\,0.0005$ & $0.3825\,{\scriptstyle\pm}\,0.0005$ & $0.3146\,{\scriptstyle\pm}\,0.0012$ & $\mathbf{0.3040}\,{\scriptstyle\pm}\,0.0020$ \\
Appliances Energy & $44.88\,{\scriptstyle\pm}\,0.01$ & $53.93\,{\scriptstyle\pm}\,0.06$ & $33.61\,{\scriptstyle\pm}\,0.06$ & $\mathbf{33.18}\,{\scriptstyle\pm}\,0.09$ \\
Beijing PM2.5 & $45.85\,{\scriptstyle\pm}\,0.12$ & $47.37\,{\scriptstyle\pm}\,0.07$ & $27.48\,{\scriptstyle\pm}\,0.07$ & $\mathbf{26.06}\,{\scriptstyle\pm}\,0.06$ \\
Bike & $76.76\,{\scriptstyle\pm}\,0.27$ & $81.92\,{\scriptstyle\pm}\,0.21$ & $65.56\,{\scriptstyle\pm}\,0.20$ & $\mathbf{61.15}\,{\scriptstyle\pm}\,0.66$ \\
Demand & $21.77\,{\scriptstyle\pm}\,0.08$ & $22.53\,{\scriptstyle\pm}\,0.10$ & $20.75\,{\scriptstyle\pm}\,0.12$ & $\mathbf{19.50}\,{\scriptstyle\pm}\,0.03$ \\
Gas Turbine & $3.259\,{\scriptstyle\pm}\,0.007$ & $3.323\,{\scriptstyle\pm}\,0.006$ & $2.509\,{\scriptstyle\pm}\,0.006$ & $\mathbf{2.412}\,{\scriptstyle\pm}\,0.005$ \\
House8L & $\mathbf{16794}\,{\scriptstyle\pm}\,51$ & $17738\,{\scriptstyle\pm}\,53$ & $17564\,{\scriptstyle\pm}\,122$ & $17601\,{\scriptstyle\pm}\,35$ \\
Household Power & $0.3598\,{\scriptstyle\pm}\,0.0021$ & $0.4097\,{\scriptstyle\pm}\,0.0021$ & $0.1592\,{\scriptstyle\pm}\,0.0007$ & $\mathbf{0.1484}\,{\scriptstyle\pm}\,0.0006$ \\
Metro & $1576\,{\scriptstyle\pm}\,4$ & $1545\,{\scriptstyle\pm}\,4$ & $1435\,{\scriptstyle\pm}\,5$ & $\mathbf{1281}\,{\scriptstyle\pm}\,4$ \\
NZEnergy & $2.005\,{\scriptstyle\pm}\,0.056$ & $2.988\,{\scriptstyle\pm}\,0.088$ & $1.035\,{\scriptstyle\pm}\,0.006$ & $\mathbf{0.7075}\,{\scriptstyle\pm}\,0.0055$ \\
Online News & $\mathbf{2473}\,{\scriptstyle\pm}\,1$ & $3221\,{\scriptstyle\pm}\,8$ & $3210\,{\scriptstyle\pm}\,13$ & $2965\,{\scriptstyle\pm}\,12$ \\
Seoul Bike & $244.1\,{\scriptstyle\pm}\,3.0$ & $259.3\,{\scriptstyle\pm}\,2.1$ & $193.9\,{\scriptstyle\pm}\,1.0$ & $\mathbf{192.2}\,{\scriptstyle\pm}\,1.9$ \\
Steel Energy & $3.411\,{\scriptstyle\pm}\,0.076$ & $4.821\,{\scriptstyle\pm}\,0.115$ & $2.683\,{\scriptstyle\pm}\,0.037$ & $\mathbf{2.506}\,{\scriptstyle\pm}\,0.043$ \\
Tetouan Power & $1626\,{\scriptstyle\pm}\,14$ & $2091\,{\scriptstyle\pm}\,13$ & $992.8\,{\scriptstyle\pm}\,1.1$ & $\mathbf{991.4}\,{\scriptstyle\pm}\,8.8$ \\
Trump Approval & $0.3068\,{\scriptstyle\pm}\,0.0009$ & $0.3157\,{\scriptstyle\pm}\,0.0020$ & $0.2867\,{\scriptstyle\pm}\,0.0021$ & $\mathbf{0.2642}\,{\scriptstyle\pm}\,0.0084$ \\
\addlinespace[1pt]
\textit{GM ratio to native} & 1.000 & 1.125 & 0.789 & 0.737 \\
\bottomrule
\end{tabular}
\vspace{3pt}
\begin{minipage}{\linewidth}\footnotesize SD describes seed-to-seed variation, not a confidence interval for a paired difference; zero SD is at displayed precision.\end{minipage}
\end{table}

\paragraph{Setup.}
We compare four forests, all built on River's ARF implementation
\citep{montiel2021river} with 100 trees. \textbf{Native ARF100 (ARF100-N)}
is the primary baseline: ARF's lifecycle with River's default aggregation,
running-accuracy-weighted voting in classification and the median in
regression. \textbf{Uniform ARF100 (ARF100-U)} replaces that aggregation by
the arithmetic mean and serves as the weighting control. \textbf{ARF-W} keeps
ARF's detector-based lifecycle and replaces the aggregation by our adaptive
weighter (MDW, Appendix~\ref{app:dr-main}). \textbf{ORF} uses
the same weighter and additionally replaces the lifecycle by geometric
renewal with challengers and deadline retention checks (Appendix~\ref{app:protocol}).
We evaluate on \textbf{33 real-world streams}, 17 classification and 16
regression, with seeds 1--3 and identical scored rows across methods. The
primary losses are half-Brier, $\tfrac12\sum_c(p_c-y_c)^2$ with one-hot $y$,
and tail-robust MAE in original target units, which excludes each run's
largest 0.1\% of absolute errors. Appendix~\ref{app:results} gives
preprocessing, horizons, and secondary metrics; Appendix~\ref{app:baselines}
adds SRP, OzaBoost, OSB, SOKNL, and ARF10.

\subsection{Main results}
Table~\ref{tab:main-datasets} reports results for every stream. We aggregate performance using the geometric mean of per-stream loss ratios relative to native ARF100, $G=\exp\bigl(\frac{1}{D}\sum_{d=1}^{D}\log(\bar L_{M,d}/\bar L_{\mathrm{ARF100-N},d})\bigr)$, where $\bar L$ denotes the loss averaged over seeds and $D$ is the number of streams. This gives equal weight to each stream, with $G<1$ indicating an improvement over the baseline. Three findings stand out.\looseness=-1

\textbf{Adaptive weighting alone gives most of the gain.} ARF-W, which changes
only the aggregation, reduces geometric-mean half-Brier by \textbf{25.9\%}
and tail-robust MAE by \textbf{21.1\%} relative to native ARF100, and by
27.1\% and 29.8\% relative to uniform ARF100. The second comparison isolates
the weighter from the lifecycle, since ARF-W and ARF differ only in how
they combine the same trees.

\textbf{Scheduled renewal adds a further gain.} ORF reduces the losses by
\textbf{32.8\%} and \textbf{26.3\%} relative to native ARF100, an improvement
of 9.4\% and 6.6\% over ARF-W.  Compared with ARF-W, ORF achieves lower mean loss on 15/16 regression streams and 9/17 classification streams, with ARF-W showing its largest advantages on Covtype and INSECTS recurring.

\textbf{Both methods beat native ARF100 almost everywhere.} They have lower
means on 16/17 classification streams (one tie) and 14/16 regression streams.
Native ARF100 remains best on House8L and Online News.
Appendix~\ref{app:synthetic-drift} shows reduced loss after abrupt and recurring
synthetic shifts, alongside a stationary example favoring native ARF100.

\subsection{Ablations}
Appendix~\ref{app:ablation} isolates each component of ORF on the same 33
streams. Removing the weighter and averaging ORF's trees uniformly raises
loss by 53\% in classification and 47\% in regression, so weighting is the
dominant factor. On the same ORF trees, the evaluated ADER variant and
MDW give similar aggregate primary losses: ADER/MDW
geometric-mean ratios are approximately 1.002 (half-Brier) and 1.006
(tail-robust MAE; Table~\ref{tab:ablation-extra}).
Of ORF's improvement over ARF-W, the geometric schedule
alone captures most; certified promotion adds under 1\%, and deadline retention checks
add about 1.2\%/0.5\% in classification/regression. Replacing the retention check's evidence
by random deadline retention at the same rate costs about 0.5\%. Under uniform voting,
ORF's loss is 1.2\% higher in classification and 3.7\% lower in regression
than ARF's.

\Needspace{10\baselineskip}
\subsection{Computational cost}
\begin{table}[t]
\centering\footnotesize
\caption{\textbf{Resource comparison under the same load, relative to ARF-W (=1).}
Geometric means over the 17 classification and 16 regression streams of three-seed mean process CPU and peak-memory ratios; lower is cheaper. Implementations and tree counts differ.}
\label{tab:controlled-cost}
\setlength{\tabcolsep}{4.5pt}
\begin{tabular}{@{}lrrrr@{}}
\toprule
& \multicolumn{2}{c}{Classification} & \multicolumn{2}{c}{Regression}\\
\cmidrule(lr){2-3}\cmidrule(l){4-5}
Method & CPU & Memory & CPU & Memory\\
\midrule
ARF100-N (native) & 0.82 & 0.83 & 1.37 & 1.03\\
ARF100-U (uniform) & 1.01 & 0.84 & 1.37 & 1.05\\
ORF & 1.36 & 1.91 & 1.41 & 1.58\\
\bottomrule
\end{tabular}
\end{table}

Table~\ref{tab:controlled-cost} reports process CPU time and peak memory
under the same load on all 33 streams, relative to ARF-W. CPU time is
reported rather than elapsed time because runs shared a machine; the
implementations are single-threaded, so the two coincide on a dedicated core,
and CPU time was stable to 2\% across repeats where elapsed time was not
(Appendix~\ref{app:results}). ARF-W costs about \(1.2\times\) native ARF100 in
classification and less in regression. ORF costs \(1.4\times\)
ARF-W's CPU and \(1.6\)--\(1.9\times\) its peak memory; on the full Covtype
stream (581,012 rows) the ratio reaches \(2.76\times\) CPU with a worst-seed
peak of 6.7\,GB against 1.4\,GB.

\section{Application to streaming gradient boosting}
\label{sec:sgbt_reweight}
The same online-learning approach also applies to boosting. SGBT and its regression counterpart
SGBR \citep{gunasekara2024gradient,gunasekara2025gradient} combine boosting
with bagging, each stage averaging a bag of trees and later stages learning
from the errors of earlier ones, and the trees are then combined by a fixed
additive rule. We test whether a learned per-tree reweighting helps here as
it helps the forest. A \emph{detached correction head} adjusts the native
booster's output without changing its training. Before the label is observed,
it reads each tree's contribution $\phi_{t,i}$ and assigns an adjustment
$u_{t,i}\in[-\rho,\rho]$, which can be positive or negative. ADER learns these
adjustments, starting from zero; $u_t=0$ reproduces the native prediction.
In regression, the candidate is $\sum_i(1+u_{t,i})\phi_{t,i}$, with a safeguard limiting the correction based on past errors; in classification, the learned adjustments to individual tree contributions are summed separately for each class and added to the booster's log-probability scores, which are then converted back into valid class probabilities.
No new trees are trained. Appendix~\ref{app:boosting-theory} gives the head's
regret bound for classification log loss and unguarded regression half-squared
loss; Appendices~\ref{app:boost-algorithms} and~\ref{app:boosting} give the
algorithms and protocol.

\paragraph{Results.}
We report SGBT's default $5\times20$ configuration, five stages of twenty
bagged trees, which matches the forests' 100 trees. Across the 33 streams, the correction
lowers the booster's aggregate loss to 0.703 (half-Brier) and 0.889
(tail-robust MAE) of its native value. The corrected booster is also a strong
competitor to the forests: ORF's half-Brier is 0.876 of its value, whereas in
regression it beats both forests, with ARF-W and ORF at 1.153 and 1.076 times
its tail-robust MAE. In cost, it uses \(0.19\times\) ARF-W's CPU in
regression but \(0.97\times\) in classification, where multiclass streams
train one committee per class, with \(3.0\times\) and \(8.8\times\) ARF-W's
peak memory, respectively.

\section{Conclusion}
We revisited Adaptive Random Forests through the lens of online learning with expert advice, focusing on adaptive tree weighting and pool renewal. ARF-W replaces native aggregation with online weighting algorithms equipped with dynamic-regret guarantees, while ORF further introduces geometric renewal and evidence-guided challenger comparisons. Across 33 real-world streams, both methods improve aggregate loss relative to native ARF100. The uniform ARF100 control and same-tree ablations show that adaptive weighting delivers the largest gains, while geometric renewal accounts for most of ORF's additional improvement, with smaller contributions from promotion and retention. Adaptive correction heads extend the approach to boosted trees. Future work could extend boosting beyond reweighting to include scheduled renewal, and explore hybrid architectures combining drift-triggered replacement, deterministic renewal, and permanent tree slots.

\clearpage

\section*{DISCLAIMER}
This paper was prepared for informational purposes by the
Artificial Intelligence Research group of JPMorgan Chase \&
Co., and its affiliates (“JP Morgan”) and is not a product of
the Research Department of JP Morgan. JP Morgan makes
no representation, and warranty whatsoever, and disclaims
all liability, for the completeness, accuracy or reliability
of the information contained herein. This document is not
intended as investment research or investment advice, or a
recommendation, offer or solicitation for the purchase or
sale of any security, financial instrument, financial product
or service, or to be used in any way for evaluating the merits
of participating in any transaction, and shall not constitute a
solicitation under any jurisdiction or to any person, if such
solicitation under such jurisdiction or to such person would
be unlawful.

© 2026 JP Morgan Chase \& Co. All rights reserved.

{
\small

\bibliographystyle{plainnat}
\bibliography{references}
}

\clearpage
\appendix
\raggedbottom
\makeatletter\setlength{\@fptop}{0pt}\makeatother %
\clubpenalty=10000
\widowpenalty=10000
\displaywidowpenalty=10000
\brokenpenalty=10000
\interlinepenalty=10000
\postdisplaypenalty=10000
\pretocmd{\section}{\Needspace{12\baselineskip}}{}{\typeout{Needspace patch failed}}
\pretocmd{\subsection}{\Needspace{10\baselineskip}}{}{\typeout{Needspace patch failed}}
\pretocmd{\subsubsection}{\Needspace{10\baselineskip}}{}{\typeout{Needspace patch failed}}
\BeforeBeginEnvironment{theorem}{\Needspace{5\baselineskip}}
\BeforeBeginEnvironment{lemma}{\Needspace{5\baselineskip}}
\BeforeBeginEnvironment{proposition}{\Needspace{5\baselineskip}}
\BeforeBeginEnvironment{corollary}{\Needspace{5\baselineskip}}
\BeforeBeginEnvironment{assumption}{\Needspace{5\baselineskip}}
\section{Online protocol, scheduling, and notation}
\label{sec:setup}
All round indices and model lifetimes are integers. We use nested information sets
\(\mathcal F_{t-1}\subseteq\mathcal F_{t^-}\subseteq\mathcal F_t\).
The pre-outcome information \(\mathcal F_{t^-}\) contains the covariates, current
model states and predictions, and the weighting, availability, and retention decisions.
The outcome and subsequent updates belong to \(\mathcal F_t\).
Models predict before learning from the current observation. Evidence from
outcome \(t\) changes the pool no earlier than the next prediction.
Losses in the bounded-loss results belong to \([0,1]\).

A physical model is an instantiated learner whose state evolves through training;
replacement creates a different physical model. A reusable slot is a coordinate
for aggregation. The available-slot weighting in Appendix~\ref{sec:meta_appendix}
allows an implementation to restrict that pool before each outcome. Let
\([N]=\mathcal P\mathbin{\dot\cup}\mathcal D\) partition the permanent and
dynamic slots, with \(\mathcal P\ne\varnothing\). Permanent slots never expire
and are always available; the evaluated dynamic-slot gate is specified in
Appendix~\ref{app:forest-algorithms}. Comparator weights refer to the current physical
occupants of the slots.

\subsection{Finite-slot lifecycle and paired evaluation}
\label{app:evsame_service}
Fix an even minimum lifetime \(L_{\min}\ge2\) and integers \(K\ge1\) and
\(R_{\max}\ge0\), the latter bounding retentions per incumbent. Assign each
dynamic slot \(i\) a fixed base lifetime
\(L_i\in\{\max\{L_{\min},2^k\}:k=0,\ldots,K-1\}\).
Each dynamic slot starts from a fresh installation, and one lifecycle pass
precedes each consecutive scored round. For one such slot, write \(L=L_i\)
and let \(a\), \(H\), and \(e\) denote the incumbent's physical birth time,
cumulative lifetime, and deadline; the slot also records its extension count.
Here \(H\) denotes cumulative lifetime; the optimizer horizon is defined separately in
Appendix~\ref{sec:meta_appendix}.
A fresh installation at \(c\) sets \(a=c\), \(H=L\), \(e=c+L\), and
extension count zero. In each pass, birth is checked before certification
and deadline actions: when no challenger is active and \(t\ge a+H/2\),
one fresh challenger is created. At most one challenger is active per slot.

A certified challenger is promoted before any retention check at the deadline in that pass.
If it was born at \(b\) and promoted at \(u\), it retains physical birth \(b\)
and its accumulated score history, and receives \(H=L\), deadline \(u+L\),
and extension count zero. A retention at deadline \(e\) preserves the
incumbent, increases \(H\) by \(L\), sets the new deadline to \(e+L\), and
discards the challenger. The next challenger is born on the following pass,
at \(e+1\). At a deadline, a failed retention condition or \(R_{\max}\) completed
retentions triggers a fresh incumbent installation. All three transitions clear the
challenger-active flag and preserve the slot's comparison counter and
aggregation state. On each processed round, every live learner is scored on its
cached pre-outcome prediction before training on the current observation,
including when it is unavailable for voting or receives no training update.
Every active pair therefore supplies a paired observation on each round.
Its only termination is its own certified promotion or the scheduled deadline.

The evaluated ORF configuration, with evidence-based retention and \(L\)-round
extensions, uses \(L_{\min}=50\) and \(R_{\max}=64\);
Appendix~\ref{app:forest-algorithms} gives its slot allocation and implementation.

The following proposition records the timing implied by these lifecycle transitions.
\begin{proposition}[Finite-slot challenger births and paired evaluation]
\label{prop:evsame_service}
Under these finite-slot transitions, a fresh installation at \(c\) in a slot of even
base lifetime \(L\ge2\) first creates a challenger at \(c+L/2\).
Every challenger born at \(b\), with scheduled deadline \(e\), has budget \(D\)
for paired observations:
\[
 \frac L2\le D=e-b\le L-1,
 \qquad b_{j+1}-b_j\le\frac{3L}{2}-1
\]
for successive challenger births \(b_j\) in a continued execution.
Every processed round \(b,\ldots,\min\{e-1,T\}\) supplies a paired observation
unless that comparison certifies earlier.
\end{proposition}
Consequently, after any \(\tau\ge c\), a new challenger birth occurs within
\(3L/2-1\) rounds whenever that budget lies inside the horizon.

\paragraph{Proof of Proposition~\ref{prop:evsame_service}.}
Let \(a\) be an incumbent's physical birth, \(u\) its entry time as incumbent,
and \(r\) its completed retentions since entry. The transitions give
\[
 a\le u,\qquad H=(r+1)L,\qquad e=u+(r+1)L.
\]
For a fresh installation at \(c\), the first birth is \(c+L/2\) and the
deadline is \(c+L\), so its comparison budget is \(D=L/2\).
After a retention at \(e=u+(r+1)L\), the next birth threshold is
\[
 a+(r+2)L/2\le u+(r+1)L=e.
\]
The birth check has already occurred in pass \(e\), so the next challenger
is born at \(e+1\). Its deadline is \(e+L\), giving budget \(L-1\).

If a challenger born at \(b\) is promoted at \(v\), at least one paired
observation has occurred, hence \(b\le v-1\). Its next challenger is born at
\[
 b'=\max\{v+1,b+L/2\},
\]
with deadline \(v+L\). If \(b'=v+1\), the new budget is \(L-1\).
Otherwise it is \((v-b)+L/2\ge L/2+1\); since \(b'\ge v+1\), it is again
at most \(L-1\). Induction over fresh installation, retention, and promotion
proves \(L/2\le D\le L-1\) for every challenger.
The per-round scoring rule supplies each observation on
\(b,\ldots,\min\{e-1,T\}\) unless the comparison succeeds earlier.
If the deadline pass occurs, certification from round \(e-1\) is acted on
before the retention check at the deadline.

Now take a challenger born at \(b\) with deadline \(e\) and \(D=e-b\).
Promotion at \(v\le e\) yields next birth
\(\max\{v+1,b+L/2\}\), a gap at most
\(\max\{D+1,L/2\}\le L\).
Retention yields next birth \(e+1\), again a gap at most \(L\).
Fresh renewal yields next birth \(e+L/2\), a gap at most
\(D+L/2\le3L/2-1\).
Together with the first-birth formula, these cases prove the bound on
successive births and the stated bound after any \(\tau\ge c\).
On a finite horizon, that conclusion concerns a realized birth whenever
\(\tau+3L/2-1\le T\). \(\square\)

\paragraph{Proof of Proposition~\ref{prop:coverage}.}
We count fresh incumbent installations and challenger creations as births
of physical models. Promotion preserves an existing physical model and is
not a new birth. We first bound the gaps between these births, then show
that each newborn remains alive long enough to receive the stated scores.

A fresh installation at \(c\) is followed by a challenger birth at
\(c+L/2\). After a challenger birth at \(b\), write \(D=e-b\) for its
comparison budget. Promotion or retention produces the next challenger
within \(L\) rounds, as proved above. If the deadline instead renews the
incumbent, that renewal itself is a fresh birth at \(e\), a gap of
\(D\le L-1\). These cases exhaust the transitions, so successive fresh
physical births are at most \(L\) rounds apart. Let \(b\) now denote the
first such birth at or after the integer scored round \(\tau\). If
\(b=\tau\), the waiting bound is immediate. Otherwise the preceding birth
\(b_-\) exists because \(\tau\) is at or after initialization, and
\(b_-\le\tau-1\). Therefore
\[
 b\le b_-+L\le\tau+L-1.
\]

A fresh incumbent born at \(b\) has deadline \(b+L\), and its first
challenger cannot be born before \(b+L/2\). Hence no transition removes
it before \(b+L/2\). A challenger born at \(b\) has deadline
\(e\ge b+L/2\). If it is promoted at \(v<b+L/2\), its physical identity
is preserved, its new deadline is \(v+L>b+L/2\), and its next challenger
is born at \(\max\{v+1,b+L/2\}\ge b+L/2\). Thus promotion cannot shorten
its physical survival below the same bound. In either case, the model
is alive on every round \(b,\ldots,b+L/2-1\).
The protocol scores every live learner on each round, including learners
unavailable for voting and rounds without training updates. These rounds
therefore supply \(L/2\) scoring and training opportunities.
Finally,
\[
 b+L/2-1\le\tau+3L/2-2,
\]
so the stated horizon condition includes all these observations. \(\square\)

\subsection{Fixed-pair observations and stopping}
A comparison retains the physical identities of its incumbent \(m\) and
challenger \(c\). Both learners may continue training; keeping their identities
fixed ties the accumulated evidence to the same comparison.
Let \(O_t\in\{0,1\}\) be pre-outcome measurable and include
whether the comparison is still active. On an observed pair define the paired advantage
\(B_t=l_t(m)-l_t(c)\in[-1,1]\); otherwise set \(B_t=0\). This is the main-text advantage $A_t$, with the same zero-on-inactive-round convention.
No prediction of an unobserved model is needed on an inactive round.
Wealth is one before a predictable start and is frozen after termination.
Stopping on a crossing after outcome \(t\) includes that factor and sets
future factors to one.

The conditional null requires
\(\mathbb E[B_t\mid\mathcal F_{t^-}]\le0\) almost surely at every round.
For power, index actual paired observations by \(j\) and use their
pre-outcome information \(\mathcal G_{j^-}\), including intervening history.
Skipped rounds do not count toward an observation budget.

\section{Anytime-valid testing preliminaries}
\label{app:up}
\begin{lemma}[Ville's inequality]
\label{lem:ville}
If \((E_t)_{t\ge0}\) is a nonnegative supermartingale with \(E_0=1\),
then, for any test level \(\alpha\in(0,1)\),
\(\Pr(\sup_{t\ge0}E_t\ge1/\alpha)\le\alpha\).
\end{lemma}
\begin{proof}
For \(\tau=\inf\{t:E_t\ge1/\alpha\}\), bounded optional stopping gives
\(1\ge\mathbb E[E_{\tau\wedge n}]
\ge\alpha^{-1}\Pr(\tau\le n)\). Let \(n\to\infty\).
To include paths that approach \(1/\alpha\) without attaining it, apply the
same argument with threshold \(c\in(1,1/\alpha)\). The displayed supremum
event implies a finite crossing of \(c\), so its probability is at most
\(1/c\). Let \(c\uparrow1/\alpha\).
\end{proof}

\subsection{Mixture e-processes and universal portfolios}
\label{sec:up_eprocess}
The asset returns \(1\) and \(1+B_t\) are nonnegative. A constant fraction
\(\beta\in[0,1]\) invested in the second asset gives return \(1+\beta B_t\).
For any fixed probability distribution \(\Pi\) on \([0,1]\), write
\[
 W_t(\beta)=\prod_{u=1}^{t}(1+\beta B_u),\qquad
 E_t^\Pi=\int_0^1W_t(\beta)\,d\Pi(\beta),\qquad E_0^\Pi=1,
\]
using the zero-before-start and stopped-increment convention above.
The products are nonnegative and bounded by \(2^t\) at finite times.
Conditional integration gives
\[
 \mathbb E[E_t^\Pi\mid\mathcal F_{t^-}]
 =\int_0^1W_{t-1}(\beta)
    \bigl(1+\beta\mathbb E[B_t\mid\mathcal F_{t^-}]\bigr)\,d\Pi(\beta)
 \le E_{t-1}^\Pi
\]
under the conditional null. The tower property gives a supermartingale on
the post-outcome filtration. This proves validity for the continuous
Jeffreys prior and for every fixed discrete mixture by the same argument.

When \(E_{t-1}^\Pi>0\), expansion of the last factor gives the predictable
portfolio fraction
\begin{equation}
 \beta_t^\Pi=
 \frac{\int_0^1\beta W_{t-1}(\beta)\,d\Pi(\beta)}
      {\int_0^1W_{t-1}(\beta)\,d\Pi(\beta)},
 \qquad E_t^\Pi=E_{t-1}^\Pi(1+\beta_t^\Pi B_t).
 \label{eq:wealth_fraction_main}
\end{equation}
If mixture wealth is zero, component wealth is zero for \(\Pi\)-almost every
fraction, so wealth remains zero. For \(F_+=\operatorname{Beta}(\tfrac12,\tfrac12)\)
the denominator is strictly positive at finite times, since every factor
is positive for \(0<\beta<1\).

The next lemma applies the two-asset universal-portfolio wealth comparison
to paired advantages \citep{cover1996universal,orabona2023tight}.
\begin{lemma}[Jeffreys-mixture log-wealth comparison]
\label{lem:up_regret_lb}
For \(n\ge1\) and any \(B_1,\ldots,B_n\in[-1,1]\), with \(\log0=-\infty\),
\[
 \log\!\int_0^1\prod_{j=1}^n(1+\beta B_j)\,dF_+(\beta)
 \ge \max_{\beta\in[0,1]}\sum_{j=1}^n\log(1+\beta B_j)-R_n,
\]
where
\[
 R_n=\log\!\left(\frac{\sqrt\pi\,\Gamma(n+1)}
                         {\Gamma(n+\tfrac12)}\right)
 \le\log(2\sqrt n)
 =\tfrac12\log n+O(1).
\]
\end{lemma}
\begin{proof}
Expand
\(W_n(\beta)=\prod_j((1-\beta)+\beta(1+B_j))
=\sum_{k=0}^n c_k\beta^k(1-\beta)^{n-k}\), where \(c_k\ge0\).
The coefficientwise Jeffreys inequality is
\[
 \frac{\max_{\beta\in[0,1]}\beta^k(1-\beta)^{n-k}}
      {\int_0^1\beta^k(1-\beta)^{n-k}\,dF_+(\beta)}
 =\frac{\pi\Gamma(n+1)(k/n)^k(1-k/n)^{n-k}}
       {\Gamma(k+\tfrac12)\Gamma(n-k+\tfrac12)}
 \le\frac{\sqrt\pi\Gamma(n+1)}{\Gamma(n+\tfrac12)},
\]
with \(0^0=1\). This is the two-asset universal-portfolio inequality
\citep{cover1996universal}; see the bound preceding Theorem 9 and its
coefficient-ratio proof in \citet[arXiv version 3, p.~16]{orabona2023tight}.
Multiplying by \(c_k\) and summing proves \(W_n(\beta)\le e^{R_n}E_n\)
for every \(\beta\). Taking logarithms proves the first assertion.
Finally \(e^{R_1}=2\) and
\[
 e^{R_{n+1}-R_n}=\frac{n+1}{n+1/2}\le\sqrt{\frac{n+1}{n}},
\]
so induction gives \(e^{R_n}\le2\sqrt n\).
The sharper expansion \(R_n=\tfrac12\log n+\tfrac12\log\pi+O(n^{-1})\)
follows by applying Stirling's formula to the displayed Gamma ratio.
\end{proof}

\subsection{Global error spending}
The following result applies Ville's inequality (Lemma~\ref{lem:ville}) and a
countable union bound to the allocated test levels.
\begin{theorem}[Global false-certification control]
\label{thm:global_alpha}
Let \(\mathcal C\) be a prespecified countable set of potential comparison
indices with levels \(\alpha_a\in(0,1)\). Each instantiated comparison has
a distinct index, a predictably chosen fixed physical pair, a fixed mixture
prior, and the stopping convention of Appendix~\ref{sec:setup}.
Fix a data-generating law \(P\), and let \(\mathcal C_0(P)\) contain those
indices for which
\(\mathbb E_P[B_t^{(a)}\mid\mathcal F_{t^-}]\le0\) almost surely at every round.
Then
\[
 P\!\left(\exists a\in\mathcal C_0(P):
        \sup_t E_t^{(a)}\ge1/\alpha_a\right)
 \le\sum_{a\in\mathcal C_0(P)}\alpha_a
 \le\sum_{a\in\mathcal C}\alpha_a.
\]
\end{theorem}
\begin{proof}
For each \(a\in\mathcal C_0(P)\), the preceding mixture argument gives a
nonnegative supermartingale starting at one, including before instantiation
and after termination. Lemma~\ref{lem:ville} bounds its crossing probability
by \(\alpha_a\). A countable union bound proves the result.
The null subfamily is defined under \(P\), not selected from realized signs
or future outcomes; comparisons outside it may have positive advantage.
Certified promotions require such a crossing, proving
Theorem~\ref{thm:certification_main} as well.
\end{proof}

For ORF, initialize each slot's comparison count at zero and increment
it before allocating a new test. The stored level is
\(\alpha_{i,q}=0.05/[96q(q+1)]\), \(q\ge1\), and \(q\) is retained across
physical replacements. Therefore
\[
 \sum_{i=1}^{96}\sum_{q=1}^{\infty}\alpha_{i,q}=0.05.
\]
The equal four-point prior has component masses \(1/4\).
Classification tests use half-Brier; regression tests use
\(\min\{(f-\widetilde y)^2/4,1\}\), so their paired differences are bounded
as required. False certification means crossing under the conditional null;
the guarantee concerns neither subsequent model quality nor deadline renewal.

\Needspace{205pt}
\subsection{The retention check}
The following elementary implication concerns cumulative losses already observed
on the comparison window.
\begin{proposition}[Retrospective evidence-backed retention]
\label{prop:retention_audit}
For one fixed incumbent \(m\) and challenger \(c\), let
\(l_j(m),l_j(c)\in[0,1]\) be losses on the same \(n\) comparison observations.
Set \(B_j^{\rm keep}=l_j(c)-l_j(m)\) and
\[
 E_n^{\rm keep}=\sum_\beta p_\beta
                  \prod_{j=1}^n(1+\beta B_j^{\rm keep}),
\]
where \(0<\beta\le1\), \(p_\beta\ge0\), and \(\sum_\beta p_\beta=1\).
Then
\[
 E_n^{\rm keep}>1
 \quad\Longrightarrow\quad
 \sum_{j=1}^n l_j(m)<\sum_{j=1}^n l_j(c).
\]
\end{proposition}
\begin{proof}
Some positive-mass component product exceeds one. Its factors are positive,
and for that \(\beta>0\),
\[
 0<\sum_j\log(1+\beta B_j^{\rm keep})
 \le\beta\sum_j B_j^{\rm keep}.
\]
This proves the strict cumulative-loss ordering.
\end{proof}
The evaluated retention rule applies this implication to the late comparison observations and
retains only while fewer than \(R_{\max}\) extensions have occurred. Threshold one
establishes the observed cumulative-loss ordering on that window, with no guarantee
of future quality. Promotion uses the significance threshold \(1/\alpha\).

\section{UP evidence accumulation under a positive advantage}
\label{sec:delay_positive_adv}
\begin{theorem}[Continuous-mixture certification after bounded burn-in]
\label{thm:up_delay_pointwise_fixed}
Consider a fixed pair's continuous Jeffreys mixture in actual paired-observation
time, with \(B_j\in[-1,1]\) and level \(\alpha\in(0,1)\).
Fix \(n_0\in\mathbb Z_{\ge0}\), \(\Delta\in(0,1]\), and
\(\delta\in(0,1)\). Before certification, suppose
\[
 \mathbb E[B_j\mid\mathcal G_{j^-}]\ge\Delta\qquad(j>n_0).
\]
The first \(n_0\) observations may be arbitrary in \([-1,1]\).
Keep the pair active and supply the observation budget below unless it
certifies earlier. Define
\[
 A_\Delta=\log\frac1\alpha
       +n_0\log\frac1{1-\Delta/2}
       +\log\frac{\pi}{(\sqrt2-1)\sqrt\Delta},
 \qquad
 n=\left\lceil\max\left\{
       \frac{32}{\Delta^2}\log\frac1\delta,\,
       \frac{8A_\Delta}{\Delta^2}\right\}\right\rceil.
\]
With probability at least \(1-\delta\), certification occurs within
\(n_0+n\) actual paired observations. The statement also holds conditionally
at a predictable comparison start when its parameters and hypotheses are
specified there.
\end{theorem}
\begin{proof}
The proof controls the average advantage after burn-in, then converts it into
a wealth lower bound for an interval of small betting fractions. Integrating
over that interval yields certification.

If the test certifies before the budget, complete the remaining proof-only
sequence by zero during any remaining burn-in indices and by \(\Delta\)
thereafter. This completion is chosen using information available before the
next observation, so the completed \(\bar B_j\) remains bounded and satisfies
the post-burn conditional-mean bound. On a path without an earlier crossing,
the active-pair and paired-evaluation assumptions ensure every increment through the
budget is actual.

Put \(X_j=\bar B_{n_0+j}\), \(1\le j\le n\), and
\(\mu_j=\mathbb E[X_j\mid\mathcal G_{(n_0+j)^-}]\ge\Delta\).
The conditional range width is at most two, so conditional Hoeffding gives
\[
 \mathbb E[\exp\{\lambda(X_j-\mu_j)\}
       \mid\mathcal G_{(n_0+j)^-}]\le e^{\lambda^2/2}.
\]
Since \(\sum_{j=1}^n\mu_j\ge n\Delta\), the event below requires
\(\sum_{j=1}^n(X_j-\mu_j)<-n\Delta/4\). Iteration over the nested pre- and
post-outcome information, followed by exponential Markov with
\(\lambda=-\Delta/4\), yields
\[
 \Pr\!\left(\sum_{j=1}^nX_j<\frac{3n\Delta}{4}\right)
 \le e^{-n\Delta^2/32}\le\delta.
\]
On the complementary event, for every
\(\beta\in[\Delta/4,\Delta/2]\), use
\(\log(1+x)\ge x-x^2\) for \(|x|\le1/2\) to obtain
\[
 \sum_{j=1}^n\log(1+\beta X_j)
 \ge\beta\sum_{j=1}^nX_j-\beta^2\sum_{j=1}^nX_j^2
 \ge n(3\beta\Delta/4-\beta^2)
 \ge n\Delta^2/8.
\]
The last quadratic is concave in \(\beta\) and equals \(\Delta^2/8\)
at both endpoints. Every burn-in factor on this interval is at least
\(1-\Delta/2>0\), and its Jeffreys mass satisfies
\[
 F_+([\Delta/4,\Delta/2])
 =\frac1\pi\int_{\Delta/4}^{\Delta/2}
             \frac{d\beta}{\sqrt{\beta(1-\beta)}}
 \ge\frac{(\sqrt2-1)\sqrt\Delta}{\pi}.
\]
Integrating only over that interval lower-bounds the completed wealth by
\[
 \frac{(\sqrt2-1)\sqrt\Delta}{\pi}
 (1-\Delta/2)^{n_0}\exp(n\Delta^2/8)\ge1/\alpha.
\]
If no actual crossing has occurred earlier, completed and actual wealth
coincide through this budget. Hence actual wealth crosses by the stated
observation, proving the probability claim. The same argument can be
conditioned at the predictable comparison start.
\end{proof}

Since \(-\log(1-\Delta/2)\le\Delta\) for \(0<\Delta\le1\), the additional
post-burn budget is
\[
 O\!\left(\frac{n_0}{\Delta}
 +\frac{\log(1/\alpha)+\log(1/\delta)+\log(e/\Delta)}{\Delta^2}\right),
\]
which proves Proposition~\ref{prop:delay}.
The result counts observed pairs: a calendar-time application must fit its
paired-evaluation window and the evaluation horizon. The common validity proof in
Appendix~\ref{sec:up_eprocess} also covers the four-point implementation;
this quantitative delay calculation specifically uses the continuous
Jeffreys prior's mass near \(\Delta\).

\section{Mirror-Descent Weighting (MDW) and the dynamic-regret guarantee}
\label{sec:meta_appendix}
We analyze the exact MDW construction used for forest weighting,
then give ADER as an alternative and as the optimizer for the detached boosting
heads. The forest guarantees compare with changing allocations of tree
weights. Selecting one tree at a time gives the switch-count specialization.
All logarithms without a subscript are natural.

\subsection{MDW and available-slot feedback}
\label{app:dr-main}
The primary experimental runs use MDW, which combines the dynamic-regret optimizer of
\citet[Algorithm~2]{jacobsen2022parameterfreemirror} with the available-slot reduction below.
Here we specify its ideal recurrence; Algorithm~\ref{alg:forest-dr} lists the
numerical safeguards in the evaluated implementation.
Let $a_t\in\{0,1\}^N$ be a pre-outcome availability mask with at least one
nonzero coordinate.
The coordinates $l_{t,i}\in[0,1]$ are the individual losses of the current
physical models, and the optimizer state persists through replacements.
Losses on unavailable coordinates may be chosen arbitrarily in $[0,1]$,
since the mask removes their contribution. Write
$\Delta(a_t)=\{u\in\Delta_N:a_t\odot u=u\}$.

For an integer horizon $H\ge1$, let $G=\sqrt N$, $\epsilon_{\rm JC}=1$, and set
\[
 J_{\rm DR}=\max\{1,\lceil\log_2\sqrt H\rceil\},\qquad
 \eta_k=\min\{2^k/(G\sqrt H),1/G\},\quad1\le k\le J_{\rm DR}.
\]
Initialize $v_{1,k}=0$, allocate $\epsilon_{\rm JC}/J_{\rm DR}$ to each
component, and define
\[
 r_t=\sum_kv_{t,k},\qquad
 V_t=4G^2+\sum_{s<t}\|h_s\|_2^2,\qquad
 \alpha_t=\frac{(\epsilon_{\rm JC}/J_{\rm DR})G^2}
 {V_t\log^2(V_t/G^2)}.
\]
Here $\alpha_t$ is an optimizer scale, distinct from the testing level $\alpha$.
For its unrestricted proposal $r_t$, first set $z_t=(r_t)_+$, its Euclidean
projection onto the nonnegative orthant. Available-slot normalization uses the
standard sleeping-expert reduction
\citep[Algorithm~12.2 and Theorem~12.13]{orabona2025modernintroductiononlinelearning}:
\begin{equation}
 \begin{gathered}
 s_t=\langle a_t,z_t\rangle,\qquad
 w_{t,i}=\frac{a_{t,i}z_{t,i}}{s_t}\quad(s_t>0),\\
 b_t=\langle\w_t,\boldsymbol l_t\rangle,\qquad
 g_t=a_t\odot(\boldsymbol l_t-b_t\mathbf1).
 \end{gathered}
 \label{eq:ader_adapter}
\end{equation}
When $s_t=0$, use uniform weights over the available coordinates.
Put $d_t=z_t-r_t$, and feed
\begin{equation}
 h_t=\begin{cases}
 g_t-\dfrac{\langle g_t,d_t\rangle_+}{\|d_t\|_2^2}d_t,&d_t\ne0,\\
 g_t,&d_t=0.
 \end{cases}
 \label{eq:expert_orthant_feedback}
\end{equation}
to the core. Its update is
\[
 \theta_{t,k}=\begin{cases}
 \dfrac{2\log(1+\|v_{t,k}\|_2/\alpha_t)}
       {\eta_k\|v_{t,k}\|_2}v_{t,k}-h_t,&v_{t,k}\ne0,\\
 -h_t,&v_{t,k}=0,
 \end{cases}
\]
\begin{equation}
 v_{t+1,k}=\alpha_{t+1}\left[
  \exp\!\left\{\frac{\eta_k}{2}
    (\|\theta_{t,k}\|_2-2\eta_k\|h_t\|_2^2)_+\right\}-1
 \right]\frac{\theta_{t,k}}{\|\theta_{t,k}\|_2},
 \label{eq:corrected_core_update}
\end{equation}
with value zero when $\theta_{t,k}=0$. The inverse gradient uses the old
$\alpha_t$ and the new point uses $\alpha_{t+1}$.

The correction in~\eqref{eq:expert_orthant_feedback} is the nonnegative-orthant
case of \citet[Algorithm~1 and Theorem~2]{cutkosky2020parameterfree}, which
refines the earlier projection reduction of \citet{cutkosky2018blackbox}.
The next lemma combines this correction with normalization.

\begin{lemma}[Expert-loss transfer for MDW]
\label{lem:expert_orthant_transfer}
For every $u_t\in\Delta(a_t)$,
\begin{equation}
 b_t-\langle u_t,\boldsymbol l_t\rangle
 \le\langle h_t,r_t-u_t\rangle,
 \qquad\|h_t\|_2\le\|g_t\|_2\le\sqrt N.
 \label{eq:jc_reduction}
\end{equation}
\end{lemma}
\begin{proof}
If $s_t>0$, then $a_t\odot z_t=s_t\w_t$, so
$\langle g_t,z_t\rangle=s_t(\langle\w_t,\boldsymbol l_t\rangle-b_t)=0$.
If $s_t=0$, every available coordinate of $z_t$ is zero, giving the same
identity. Also, $a_t\odot u_t=u_t$ and $\sum_i u_{t,i}=1$ give
$\langle g_t,u_t\rangle=\langle\boldsymbol l_t,u_t\rangle-b_t$.
Hence the excess loss is $\langle g_t,z_t-u_t\rangle$.
Since $r_t=z_t-d_t$ and the nonnegative vectors $z_t,d_t$ have disjoint supports,
$\langle d_t,r_t\rangle=-\|d_t\|_2^2$.
If $\langle g_t,d_t\rangle\le0$, then $h_t=g_t$ and
$\langle g_t,z_t-u_t\rangle
=\langle h_t,r_t-u_t\rangle+\langle g_t,d_t\rangle
\le\langle h_t,r_t-u_t\rangle$.
Otherwise, put $c=\langle g_t,d_t\rangle/\|d_t\|_2^2>0$.
Then $h_t=g_t-cd_t$, and
\[
\begin{aligned}
 \langle h_t,r_t-u_t\rangle-\langle g_t,z_t-u_t\rangle
 &=-\langle g_t,d_t\rangle-c\langle d_t,r_t-u_t\rangle\\
 &=c\langle d_t,u_t\rangle\ge0.
\end{aligned}
\]
Moreover,
$\|h_t\|_2^2=\|g_t\|_2^2-\langle g_t,d_t\rangle^2/\|d_t\|_2^2
\le\|g_t\|_2^2$.
Together with $b_t\in[0,1]$ and $|g_{t,i}|\le1$, this proves both claims.
\end{proof}

For $H\ge2$, the ideal recurrence, rate grid, initialization, component
budgets, and energy accumulator match the source algorithm. The convention
$J_{\rm DR}=1$ also defines the update for $H=1$.
The MDW numerical safeguards in Algorithm~\ref{alg:forest-dr} are
not part of the real-arithmetic guarantee below.

\subsection{Dynamic regret for changing tree weights}
\paragraph{MDW part of Theorem~\ref{thm:pathwise_weighting}.}
Use $H=T$ and fix any comparator sequence $u_t\in\Delta(a_t)$.
When $T=1$, the theorem follows from $R_1(u)\le1$.
For $T\ge2$, put
\[
 \overline\Lambda_T=T^2(T+4)\log^2(T+4)J_{\rm DR},\qquad
 \Gamma_T=\max\left\{1,\log\left(1+\frac94\overline\Lambda_T\right)\right\},
\]
and write $P_2=\sum_{t=2}^T\|u_t-u_{t-1}\|_2$.
For two simplex vectors, $z=u-v$ has zero coordinate sum, so its positive
and negative parts both have $\ell_1$ norm $\|z\|_1/2$ and
\[
 \|z\|_2^2=\|z_+\|_2^2+\|(-z)_+\|_2^2
 \le 2(\|z\|_1/2)^2=\tfrac12\|z\|_1^2.
\]
Taking square roots and summing over $t$ gives
$P_2\le\frac1{\sqrt2}\sum_{t=2}^T\|u_t-u_{t-1}\|_1=\sqrt2\,P_T(u)$.

By Lemma~\ref{lem:expert_orthant_transfer}, the linear losses
$x\mapsto\langle h_t,x\rangle$ have Lipschitz constant at most $G=\sqrt N$.
Apply \citet[Theorem~4 and Appendix~D.4]{jacobsen2022parameterfreemirror}
with $\epsilon_{\rm JC}=1$. Its comparator norm satisfies
$M=\max_t\|u_t\|_2\le1$, its path length is $P_2$, and
\[
 \sum_{t=1}^T\|h_t\|_2^2\|u_t\|_2\le NT,\qquad
 4+G^{-2}\sum_{t=1}^T\|h_t\|_2^2\le T+4.
\]
Thus its logarithmic factor is at most $\Gamma_T$.
Summing~\eqref{eq:jc_reduction} and substituting these bounds gives
\begin{equation}
\begin{split}
 R_T(u)\le{}&2\sqrt N
 +6\sqrt{2NT(1+\sqrt2P_T(u))\Gamma_T}\\
 &+4\sqrt N(1+\sqrt2P_T(u))\Gamma_T.
\end{split}
\label{eq:dr_weighting_exact}
\end{equation}
This is the source guarantee specialized to the available-slot simplex.

To obtain the simpler main-text form, use $J_{\rm DR}\le T$,
$T+4\le3T$, and $\log^2(3T)\le3T$ to get
$\overline\Lambda_T\le9T^5$ and $\Gamma_T\le5\log(eT)$.
Write $Q=(1+P_T(u))\log(eT)$. Then
$(1+\sqrt2P_T(u))\Gamma_T\le5\sqrt2Q$.
If $Q\le T$,~\eqref{eq:dr_weighting_exact} is at most
\[
 \bigl(2+6\sqrt{10\sqrt2}+20\sqrt2\bigr)\sqrt{NTQ}
 <60\sqrt{NTQ},
\]
where we used $\sqrt N\,Q\le\sqrt{NTQ}$ and $TQ\ge1$.
If $Q>T$, both $b_t$ and $\langle u_t,\boldsymbol l_t\rangle$ lie in $[0,1]$,
so $R_T(u)\le T\le\sqrt{NTQ}$.
Hence $c_{\rm DR}=60$ suffices for the MDW bound
in~\eqref{eq:meta_pathwise}, including $T=1$.
All inequalities hold for every realized feedback sequence and every
comparator sequence, so the comparator may be chosen in hindsight; no
probabilistic assumption or union bound is needed. This also permits adaptive
pre-outcome masks and feedback.
For convex prediction loss, $\ell_t(\w_t)\le\bar\ell_t(\w_t)$, which gives
the prediction-loss statement. The comparator is still scored by its weighted
individual losses $\bar\ell_t(u_t)$; the theorem makes no claim against the
prediction loss of the comparator mixture itself. \(\square\)

\paragraph{Best mixture within a budget.}
For MDW with full availability and any $P\ge0$, the set of sequences $u\in\Delta_N^T$ with $P_T(u)\le P$
contains the constant sequences and is a closed subset of the compact set
$\Delta_N^T$, because $P_T$ is continuous. The continuous function
$\sum_t\bar\ell_t(u_t)$ therefore attains its minimum on it, and
applying~\eqref{eq:meta_pathwise} to a minimizer gives
\[
 \sum_{t=1}^T\bar\ell_t(\w_t)
 \le\min_{u:\,P_T(u)\le P}\sum_{t=1}^T\bar\ell_t(u_t)
 +c_{\rm DR}\sqrt{NT(1+P)\log(eT)}
\]
simultaneously for every $P$, which is the form used in the main text.
For fixed $N$, this bound gives vanishing average regret whenever
$(1+P)\log(eT)=o(T)$; the algorithm does not need to know $P$.
At $P=0$ the objective is linear in one vector, so a minimizer sits at a
vertex: the budget-zero benchmark is the best single slot, following its
current occupant, as in the Hedge comparison. With varying availability,
restrict to $u_t\in\Delta(a_t)$. These are closed constraints, so the
minimum is still attained when the class is nonempty. The class may be
empty for small $P$, and we use
$\min\varnothing=+\infty$.

\paragraph{Single-tree specialization.}
Let $\rho=(i_t)_{t=1}^T$ select one available slot per round, $a_{t,i_t}=1$,
and let $\operatorname{sw}(\rho)=\sum_{t=2}^T\mathbf1\{i_t\ne i_{t-1}\}$
count its slot changes. For $u_t=e_{i_t}$,
\[
 \tfrac12\|u_t-u_{t-1}\|_1=\mathbf1\{i_t\ne i_{t-1}\},\qquad
 \bar\ell_t(u_t)=l_{t,i_t},
\]
so $P_T(u)=\operatorname{sw}(\rho)$ and the MDW bound
in~\eqref{eq:meta_pathwise} reads
\[
 \sum_{t=1}^T\bar\ell_t(\w_t)-\sum_{t=1}^T l_{t,i_t}
 \le c_{\rm DR}\sqrt{NT[1+\operatorname{sw}(\rho)]\log(eT)}.
\]
Minimizing over sequences with at most $m$ changes gives the tracking
special case of the main text; under convexity the left side may be replaced
by $\sum_t\ell_t(\w_t)-\sum_tl_{t,i_t}$. Every such sequence is a mixture
sequence with $P_T(u)\le m$, so the mixture benchmark with budget $m$ is
never worse than the best tree sequence with $m$ changes.
Replacing a tree while keeping its slot and weight contributes nothing to
$P_T$: the benchmark uses the current occupant. The episode comparison
separately requires that its comparator weights and useful-round indicators
be determined before the current outcome.

\subsection{ADER as an alternative}
\label{app:ader-alternative}
ADER gives an alternative simplex weighter and is the optimizer used by the
detached boosting heads, where the domain is a box. We recall its linear-loss
bound before giving the corresponding forest guarantee.
Let $\mathcal K\subseteq\mathbb R^d$ be a nonempty closed convex set of Euclidean diameter at most $D>0$,
let $G>0$, and supply an integer optimizer horizon $H\ge1$.
The following version combines projected-gradient learners at different rates
\citep{zhang2018adaptiveonline}. We use the version in
\citet[Algorithm~14.1 and Theorem~14.4]{orabona2025modernintroductiononlinelearning}
and include its linear-loss proof for completeness.

\begin{paperalgorithm}{ADER on a convex domain}{alg:reference-ader}
\textbf{Inputs:} domain $\mathcal K$, diameter bound $D$, feedback bound $G$,
horizon $H$, and initial point $x_0\in\mathcal K$.
Set
\[
 J=1+\left\lceil\log_2\sqrt{4+8H}\right\rceil,\qquad
 \eta_k=\frac{D2^k}{G\sqrt H}\ (0\le k<J),\qquad
 \gamma=\frac{\sqrt{2\log J}}{GD\sqrt H}.
\]
Initialize $x_{1,k}=x_0$ and $\pi_{1,k}=1/J$ for all $k$.
On each round $t$:
\begin{enumerate}
 \item Return the proposal $r_t=\sum_k\pi_{t,k}x_{t,k}$.
 \item Receive linear feedback $g_t$ satisfying $\|g_t\|_2\le G$.
 Cache $a_{t,k}=\langle g_t,x_{t,k}\rangle$ using the pre-update points.
 \item Update every component and its mixing weight:
 \begin{equation}
 x_{t+1,k}=\Pi_{\mathcal K}(x_{t,k}-\eta_k g_t),\qquad
 \pi_{t+1,k}=\frac{\pi_{t,k}e^{-\gamma a_{t,k}}}
                   {\sum_j\pi_{t,j}e^{-\gamma a_{t,j}}}.
 \label{eq:ader_updates}
 \end{equation}
\end{enumerate}
For forests, take $\mathcal K=\Delta_N$, $D=\sqrt2$, $G=\sqrt N$,
$H=T$, and $x_0=\mathbf1/N$; apply~\eqref{eq:ader_adapter}.
Here $z_t=r_t$, so the orthant correction is unnecessary and the core receives $g_t$.
\end{paperalgorithm}

\begin{lemma}[ADER linear-loss guarantee]
\label{lem:ader_linear}
For any $1\le T'\le H$, any feedback sequence with $\|g_t\|_2\le G$, and
any comparator path $u_1,\ldots,u_{T'}\in\mathcal K$, put
$P_2=\sum_{t=2}^{T'}\|u_t-u_{t-1}\|_2$. Algorithm~\ref{alg:reference-ader}
satisfies, simultaneously for all such paths,
\begin{equation}
 \sum_{t=1}^{T'}\langle g_t,r_t-u_t\rangle
 \le\frac{3G}{2}\sqrt{H(D^2+2DP_2)}
      +\sqrt2\,GD\sqrt{H\log J}.
 \label{eq:ader_exact}
\end{equation}
The feedback may depend on the current proposal and all preceding observations.
\end{lemma}
\begin{proof}
For each component $k$, nonexpansiveness of Euclidean projection and
$u_t\in\mathcal K$ give
\[
 \langle g_t,x_{t,k}-u_t\rangle
 \le\frac{\|x_{t,k}-u_t\|_2^2-\|x_{t+1,k}-u_t\|_2^2}{2\eta_k}
      +\frac{\eta_kG^2}{2}.
\]
For $x,u,v\in\mathcal K$,
$|\|x-u\|_2^2-\|x-v\|_2^2|\le2D\|u-v\|_2$.
The squared-distance terms telescope as
\[
\begin{aligned}
 &\sum_{t=1}^{T'}\bigl(\|x_{t,k}-u_t\|_2^2-\|x_{t+1,k}-u_t\|_2^2\bigr)\\
 &=\|x_{1,k}-u_1\|_2^2-\|x_{T'+1,k}-u_{T'}\|_2^2\\
 &\quad+\sum_{t=2}^{T'}\bigl(\|x_{t,k}-u_t\|_2^2-\|x_{t,k}-u_{t-1}\|_2^2\bigr).
\end{aligned}
\]
Bound the initial term by $D^2$, discard the nonpositive final term, and
apply the preceding inequality to each comparator change. Using $T'\le H$
therefore yields
\[
 \sum_{t=1}^{T'}\langle g_t,x_{t,k}-u_t\rangle
 \le\frac{D^2+2DP_2}{2\eta_k}+\frac{\eta_kG^2H}{2}.
\]
The continuous minimizing rate is
$\eta_* = \sqrt{D^2+2DP_2}/(G\sqrt H)$.
Since $0\le P_2\le D(H-1)$,
$\eta_0\le\eta_*\le\eta_0\sqrt{2H-1}\le\eta_{J-1}$.
The grid is dyadic, so some rate satisfies $\eta_*/2\le\eta_k\le\eta_*$, giving a component
bound of $\frac{3G}{2}\sqrt{H(D^2+2DP_2)}$.

For the mixing step, center its losses at $x_0$:
$\widetilde a_{t,k}=\langle g_t,x_{t,k}-x_0\rangle\in[-GD,GD]$.
Centering subtracts the same scalar from all component losses, so it does
not change the normalized update. The interval has width $2GD$, and
Hoeffding's finite-range inequality gives
\[
 \log\sum_k\pi_{t,k}e^{-\gamma\widetilde a_{t,k}}
 \le-\gamma\sum_k\pi_{t,k}\widetilde a_{t,k}
      +\gamma^2G^2D^2/2.
\]
Let
$Q_{t+1}=J^{-1}\sum_k\exp(-\gamma\sum_{s\le t}\widetilde a_{s,k})$.
The update implies
$Q_{t+1}/Q_t=\sum_k\pi_{t,k}e^{-\gamma\widetilde a_{t,k}}$, with $Q_1=1$.
Summing the preceding log-ratio inequality bounds $\log Q_{T'+1}$ above
by $-\gamma\sum_{t,k}\pi_{t,k}\widetilde a_{t,k}
+\gamma^2G^2D^2H/2$.
Any component $k$ gives the lower bound
$\log Q_{T'+1}\ge-\log J-\gamma\sum_t\widetilde a_{t,k}$.
Consequently,
\[
 \sum_{t=1}^{T'}\langle g_t,r_t-x_{t,k}\rangle
 \le\frac{\log J}{\gamma}+\frac{\gamma G^2D^2H}{2}
 =\sqrt2\,GD\sqrt{H\log J}.
\]
For the selected $k$, split
$r_t-u_t=(r_t-x_{t,k})+(x_{t,k}-u_t)$ and add the two bounds.
All inequalities hold for each realized
feedback sequence and every path, proving simultaneity and permitting adaptive
feedback.
\end{proof}

\paragraph{Forest guarantee.}
For the simplex instantiation in Algorithm~\ref{alg:reference-ader}, the same
available-slot adapter gives, simultaneously for every
$u_t\in\Delta(a_t)$,
\begin{equation}
 R_T(u)\le4\sqrt{NT[1+P_T(u)+\log(4+\log T)]}.
 \label{eq:ader_meta_pathwise}
\end{equation}
\emph{Proof.}
Fix any comparator sequence $u_t\in\Delta(a_t)$ and write
$P_2=\sum_{t=2}^T\|u_t-u_{t-1}\|_2$.
Since $r_t\in\Delta_N$, we have $z_t=r_t$ and
$b_t-\langle u_t,\boldsymbol l_t\rangle=\langle g_t,r_t-u_t\rangle$.
This identity and Lemma~\ref{lem:ader_linear}, with
$H=T$, $D=\sqrt2$, and $G=\sqrt N$, give
\[
 R_T(u)=\sum_{t=1}^T[\bar\ell_t(\w_t)-\bar\ell_t(u_t)]
 \le 3\sqrt{NT(P_2/\sqrt2+1/2)}+2\sqrt{NT\log J}.
\]
As shown above, $P_2\le\sqrt2\,P_T(u)$.
For $T\ge1$,
\[
 J\le2+\log_2\sqrt{4+8T}
 \le2+\frac{\log12+\log T}{2\log2}
 \le4+\log T.
\]
Writing $p=P_T(u)$, so that $P_2/\sqrt2\le p$, Cauchy--Schwarz gives
\[
 \begin{split}
 3\sqrt{p+1/2}+2\sqrt{\log J}
 &\le\sqrt{13(p+1/2+\log J)}\\
 &\le4\sqrt{p+1+\log(4+\log T)},
 \end{split}
\]
which proves~\eqref{eq:ader_meta_pathwise} and the ADER part of
Theorem~\ref{thm:pathwise_weighting}. All inequalities hold for every
realized feedback sequence and every comparator sequence, so the comparator
may be chosen in hindsight; no probabilistic assumption or union bound is
needed. For convex prediction loss, $\ell_t(\w_t)\le\bar\ell_t(\w_t)$, which
gives the same bound with prediction loss on the learner's side. The comparator
is still scored by its weighted individual losses $\bar\ell_t(u_t)$; this
guarantee makes no claim
against the prediction loss of the comparator mixture itself. \(\square\)

\paragraph{Data-dependent forest guarantee.}
The bound~\eqref{eq:ader_meta_pathwise} charges every round the worst case
$\|g_t\|_2^2\le N$. The same algorithm satisfies a bound in the realized
spread of the available trees' losses around the forest's own loss, which is
much smaller when the trees agree.

\begin{proposition}[Data-dependent ADER bound]
\label{prop:ader_energy}
In the setting of~\eqref{eq:ader_meta_pathwise}, put $b_t=\bar\ell_t(\w_t)$,
$p=P_T(u)$, $\Lambda_T=\log(4+\log T)$, and
\[
 V_T=\sum_{t=1}^T\sum_{i:\,a_{t,i}=1}(l_{t,i}-b_t)^2\le NT.
\]
Then, simultaneously for every $u_t\in\Delta(a_t)$,
\begin{equation}
 R_T(u)\le\tfrac32\sqrt{(2+4p)\,V_T}+\tfrac{\sqrt N}{2}(1+2p)
 +\sqrt{NT\Lambda_T}+\tfrac12\sqrt{T\Lambda_T/N}.
 \label{eq:ader_energy}
\end{equation}
With the meta rate $\gamma=\sqrt{2\log J/T}$ instead of the one in
Algorithm~\ref{alg:reference-ader}, the last two terms become
$\sqrt{2T\Lambda_T}$.
\end{proposition}
\begin{proof}
Write $A=D^2+2DP_2\le2+4p$, as in the proof of~\eqref{eq:ader_meta_pathwise}.
The proof of Lemma~\ref{lem:ader_linear} bounds three quantities by worst cases;
we keep the realized ones.
(i) \emph{Components.} Before $\|g_t\|_2^2$ is replaced by $G^2$, the
telescoping argument gives
$\sum_t\langle g_t,x_{t,k}-u_t\rangle\le A/(2\eta_k)+\eta_kV_T/2$, since
$\|g_t\|_2^2=\sum_{i:a_{t,i}=1}(l_{t,i}-b_t)^2$.
(ii) \emph{Grid.} The rate $\eta_V=\sqrt{A/V_T}$, with $\eta_V=\infty$ if
$V_T=0$, minimizes this bound, and $\eta_V\ge\eta_0$ because
$\eta_0^2V_T=2V_T/(NT)\le2\le A$. If
$\eta_V\le\eta_{J-1}$, some grid rate lies in $[\eta_V/2,\eta_V]$ and gives
$\tfrac32\sqrt{AV_T}$. Otherwise $\eta_{J-1}^2V_T<A$, and the top rate gives at
most $A/\eta_{J-1}$; since $2^{J-1}\ge\sqrt{4+8T}\ge2\sqrt2\sqrt T$, we have
$\eta_{J-1}\ge4/\sqrt N$, so this is at most $\tfrac{\sqrt N}{4}(2+4p)$.
(iii) \emph{Mixing.} For simplex points $x$, $\langle g_t,x\rangle\in[-b_t,1-b_t]$,
because $b_t\in[0,1]$ and $l_{t,i}\in[0,1]$. The centered component losses
$\langle g_t,x_{t,k}-x_0\rangle$ of Lemma~\ref{lem:ader_linear} therefore lie in
$[-1,1]$ rather than $[-GD,GD]$, and its mixing argument gives
$\log J/\gamma+\gamma T/2$. For
$\gamma=\sqrt{2\log J}/(GD\sqrt T)=\sqrt{\log J/(NT)}$ this equals
$\sqrt{NT\log J}+\tfrac12\sqrt{T\log J/N}$, and for $\gamma=\sqrt{2\log J/T}$ it equals
$\sqrt{2T\log J}$. Finally $J\le4+\log T$, and adding (i)--(iii) proves the claim.
\end{proof}
Because $V_T\le NT$, \eqref{eq:ader_energy} is never worse than
\eqref{eq:ader_meta_pathwise} except for the additive
$\tfrac{\sqrt N}{2}(1+2p)$, which does not grow with $T$. The remaining term
$\sqrt{NT\Lambda_T}$ comes from the mixing rate: Algorithm~\ref{alg:reference-ader}
tunes $\gamma$ for a component-loss range $GD=\sqrt{2N}$, whereas on the simplex
the range is at most one. The rate $\gamma=\sqrt{2\log J/T}$ removes $N$ from this
term; it is a different algorithm from the one evaluated.

\paragraph{Comparison of the guarantees.}
Both exact methods compete with the same available-slot comparator paths
without knowing $P_T(u)$ in advance. In~\eqref{eq:ader_meta_pathwise}, ADER's
$\log(4+\log T)$ term is additive inside the square root; MDW's
bound in~\eqref{eq:meta_pathwise} multiplies $1+P_T(u)$ by $\log(eT)$.
Thus, for fixed $N$, ADER's bound is $o(T)$ whenever $P_T(u)=o(T)$,
whereas the displayed MDW bound is $o(T)$ when
$P_T(u)=o(T/\log(eT))$. These are sufficient conditions from the bounds,
not necessary conditions for the algorithms' actual regret.

The reported ADER variant ablation uses four times the reference rates and a
$10^{-15}$ mixing-weight floor, specified in
Appendix~\ref{app:forest-algorithms}; it is distinct from the ideal update
proved here. Likewise, the numerical thresholds and exponent cap of the
evaluated MDW update are outside its exact-recurrence guarantee.
The empirical comparison in Table~\ref{tab:ablation-extra} concerns these
evaluated implementations.

\section{Episode comparison: proof and lifecycle conditions}
\label{app:episode_proof}
\paragraph{Proof of Theorem~\ref{thm:end2end_main_simple}.}
We first compare the benchmark with the restarted reference, then add the
cost of learning its weights.
Fix the deterministic reference partition.
For \(t\in I_s\), put
\(Z_t=\bar\ell_t(u_t)-l_t(m_s^\star)\), and let
\(V_t\in\{0,1\}\) mark useful rounds. Both the comparator weights \(u_t\)
and \(V_t\) are \(\mathcal F_{t^-}\)-measurable. Since \(u_t\) is a
probability vector supported on available models, its weighted individual loss
belongs to \([0,1]\), so \(Z_t\in[-1,1]\).
On useful rounds we apply the conditional-quality assumption; on the remaining
rounds we only use \(Z_t\le1\). Thus
\[
 \mathbb E[Z_t\mid\mathcal F_{t^-}]
 \le V_t\varepsilon_s+(1-V_t).
\]
On the simultaneous coverage event, each episode has at most \(g_s\)
rounds with \(V_t=0\). Since \(0\le\varepsilon_s\le1\),
\[
 \sum_{t=1}^T\mathbb E[Z_t\mid\mathcal F_{t^-}]
 \le\sum_{s=1}^S\bigl(g_s+(L_s-g_s)\varepsilon_s\bigr).
\]
Put \(M_t=Z_t-\mathbb E[Z_t\mid\mathcal F_{t^-}]\).
Centering preserves the conditional range width, which is at most two, so
conditional Hoeffding gives
\(\mathbb E[e^{\lambda M_t}\mid\mathcal F_{t^-}]\le e^{\lambda^2/2}\).
The nested information sets allow us to iterate this bound across rounds:
\[
 \mathbb E\!\left[e^{\lambda\sum_{t=1}^T M_t}\right]
 \le e^{T\lambda^2/2}.
\]
Exponential Markov with
\(\lambda=\sqrt{2\log(1/\delta_{\rm loss})/T}\) then implies, with
probability at least \(1-\delta_{\rm loss}\),
\[
 \sum_{t=1}^T\bigl(Z_t-\mathbb E[Z_t\mid\mathcal F_{t^-}]\bigr)
 \le\sqrt{2T\log(1/\delta_{\rm loss})}.
\]
For MDW, Theorem~\ref{thm:pathwise_weighting} and convexity give
\[
 \sum_{t=1}^T\ell_t(\w_t)-\sum_{t=1}^T\bar\ell_t(u_t)
 \le c_{\rm DR}\sqrt{NT[1+P_T(u)]\log(eT)}.
\]
For ADER, the same step uses
$4\sqrt{NT[1+P_T(u)+\log(4+\log T)]}$ instead, or the data-dependent right-hand
side of~\eqref{eq:ader_energy} with $p=P_T(u)$ (Proposition~\ref{prop:ader_energy}).
Each bound holds simultaneously over comparator sequences, so the predictable
choice of \(u_t\), its random total reallocated weight \(P_T(u)\), and the
realized spread $V_T$ require no further union bound. Finally,
\[
 \sum_{t=1}^T\ell_t(\w_t)-L_T^\star
 =\sum_{t=1}^T[\ell_t(\w_t)-\bar\ell_t(u_t)]+\sum_{t=1}^T Z_t.
\]
Adding the preceding bounds and taking a union bound with the coverage event
gives probability at least
\(1-\delta_{\rm cov}-\delta_{\rm loss}\), with no independence assumption.
\(\square\)

\paragraph{Specialization to a designated challenger.}
Proposition~\ref{prop:coverage} may supply a fresh incumbent, which requires
no promotion test but still needs availability and the conditional-quality
assumption for useful service. The following specialization instead follows
a designated challenger. Choosing the first challenger born at or after an
episode boundary permits the birth and paired-evaluation bounds of
Proposition~\ref{prop:evsame_service}.
Let \(B_s,C_s,a_s\ge0\) and \(\delta_s\in(0,1)\) be deterministic,
with \(\sum_s\delta_s\le\delta_{\rm cov}\).
Here \(B_s\) bounds the wait for a designated birth, \(C_s\) the time allowed
for evidence collection, and \(a_s\) any additional availability delay.
For each episode, designate at birth a particular challenger \(c_s\) and
its fixed paired incumbent using the information then available.
Suppose \(\tau_s\le b_s\le\tau_s+B_s\), and fix its test level and power
parameters at designation.
For the continuous reference test, suppose the conditional hypotheses of
Theorem~\ref{thm:up_delay_pointwise_fixed} hold, and that predictable paired
evaluation supplies its required observation budget by \(b_s+C_s\), unless
certification occurs earlier. The pair remains active through this paired evaluation.

Assume a certified candidate can start available service by the next
prediction plus at most \(a_s\) additional rounds and remains available
through the episode. Use a persistent available fallback until then and
define the comparator to follow \(c_s\) thereafter: set \(u_t=e_{i_t}\),
where \(i_t\) is the slot of the selected model.
This selection is predictable because a crossing changes the comparator
only at a subsequent prediction. On the candidate-service rounds, assume
the theorem's conditional-quality inequality relative to \(m_s^\star\).
This is the learning assumption; incumbent-relative testing advantage is
used separately for certification.

Put \(D_s=C_s+a_s\). Conditional power, expectation over the designation
history, and a union bound imply that, with
probability at least \(1-\sum_s\delta_s\), useful service begins by
\(\tau_s+B_s+D_s+1\). Thus
\[
 g_s=\min\{L_s,B_s+D_s+1\}
\]
is sufficient. If \(g_s=L_s\), the fallback alone gives the stated coverage
bound, without requiring within-episode certification. If service or
persistence has additional failure probability, include it in
\(\delta_{\rm cov}\); conditional-quality assumptions are imposed on the
predictably selected rounds, not after conditioning on eventual success.
For this single-model comparator, \(P_T(u)\) equals the number of selected-slot
changes. With one fallback and one candidate block per episode, and each
physical model retaining its slot during service, there are at most $2S$
consecutive blocks and hence \(P_T(u)\le2S-1\). On the same event, the MDW
oracle bound becomes
\[
\begin{aligned}
 \sum_{t=1}^T\ell_t(\w_t)-L_T^\star
 \le{}&\sum_s\bigl[g_s+(L_s-g_s)\varepsilon_s\bigr]\\
 &+c_{\rm DR}\sqrt{2NST\log(eT)}
   +\sqrt{2T\log(1/\delta_{\rm loss})}.
\end{aligned}
\]
The success probability is at least
$1-\delta_{\rm cov}-\delta_{\rm loss}$.

\paragraph{Finite lifetimes and handovers.}
More generally, let \(J_{s,1},\ldots,J_{s,H_s}\) be the consecutive useful
service intervals of a predictable single-model comparator \(u_t=e_{i_t}\)
in episode \(I_s\).
Each interval uses a fixed physical model; returning after a gap starts a
new interval. The uncovered count is
\(U_s=L_s-|\bigcup_hJ_{s,h}|\).
Any justified deterministic envelope \(g_s\ge U_s\) on the coverage event
can be used in the theorem. Waiting, inter-service gaps, and final gaps
after expiry all contribute. If one persistent fallback serves the gaps,
there are at most \(2H_s+1\) physical blocks in episode $s$.
If each service model retains its coordinate, the total reallocated weight is
\(P_T(u)\le2\sum_sH_s+S-1\). The dynamic-regret contribution is therefore at
most
\[
 c_{\rm DR}\sqrt{NT\left[2\sum_sH_s+S\right]\log(eT)}.
\]
Use this term together with the same coverage, approximation, and
loss-fluctuation terms in Theorem~\ref{thm:end2end_main_simple}.

\paragraph{Joint validity and performance.}
When the total testing budget is at most \(\alpha\), intersecting the
false-certification, coverage, and loss events gives joint validity and
the oracle inequality with probability at least
\(1-\alpha-\delta_{\rm cov}-\delta_{\rm loss}\).
The loss inequality itself follows from the comparator, quality, and coverage
conditions without requiring the absence of false certifications.

\section{Convex correction heads with clipped feedback}
\label{app:boosting-theory}
At a fixed round, write $p_u$ and $f_u$ for the classification prediction and unguarded regression candidate of Section~\ref{sec:sgbt_reweight}, evaluated at coefficient vector $u$.
The correction is learned on
\(\mathcal K=[-\rho,\rho]^d\), with diameter \(D=2\rho\sqrt d\).
The convex objectives are \(\mathcal L_t(u)=-\log p_u(y_t)\) for
classification and \(\mathcal L_t(u)=\tfrac12(f_u-\widetilde y_t)^2\)
for the unguarded regression candidate. Classification uses unfloored log loss
in this bound. The ADER construction in
Appendix~\ref{app:ader-alternative} applies, with the box replacing the simplex.
The pilot chooses \(G>0\) before active head rounds, and subsequent gradients
are clipped to that norm.

\paragraph{Native predictor at zero correction.}
The classification head of Section~\ref{sec:sgbt_reweight} adjusts the native
probabilities $p_t^{\rm nat}$ in log-odds space, where $c(i)$ is the class of
tree $i$:
\begin{equation}
 p_t^{\rm corr}(c)=
 \frac{p_t^{\rm nat}(c)
 \exp\!\left(\sum_{i:c(i)=c}u_{t,i}\phi_{t,i}\right)}
 {\sum_a p_t^{\rm nat}(a)
 \exp\!\left(\sum_{i:c(i)=a}u_{t,i}\phi_{t,i}\right)}.
\label{eq:boost_native_correction}
\end{equation}
The native binary probabilities are
\(\operatorname{softmax}(r,0)=\operatorname{softmax}(0,-r)\).
For \(C>2\), native one-vs-rest votes are \(\sigma(-r_c)\), normalized across
classes. Consequently the anchors of Algorithm~\ref{alg:boost-advice} satisfy
\(p^{\rm nat}=\operatorname{softmax}(a)\), and
\[
 \operatorname{softmax}\!\left(a_c+\sum_{i:c(i)=c}u_i\phi_i\right)
 =p_u,\qquad p_0=p^{\rm nat},\qquad f_0=b.
\]
The first equality follows by cancelling \(\sum_c e^{a_c}\) in
\eqref{eq:boost_native_correction}. Zero lies in the coefficient box.
These identities hold at every fixed tree state; holding \(u_t=0\) throughout
also recovers the native forecast sequence, since correction updates never
change native training. A well-defined regression guard preserves the identity:
its clipped correction is zero when \(f_0-b=0\). The explicit zero-scale
completion in Appendix~\ref{app:boost-algorithms} preserves it as well.

With the cached native advice fixed, the class scores are affine in \(u\).
Classification log loss is their log-sum-exp minus the true-class score, while
regression half-squared loss is a convex quadratic in \(u\).
Differentiating gives the gradients in Algorithm~\ref{alg:boost-head}.

The next bound applies Lemma~\ref{lem:ader_linear} through the standard
convexity and diameter argument for clipped feedback.

\begin{proposition}[ADER with clipped gradients]
\label{prop:boosting-clipping}
Let the optimizer horizon \(H\ge1\) and dimension \(d\ge1\) be integers,
and let \(G,\rho>0\). Set
\(\mathcal K=[-\rho,\rho]^d\) and \(D=2\rho\sqrt d\). Use ADER as in
Lemma~\ref{lem:ader_linear}, with
\(J=1+\lceil\log_2\sqrt{4+8H}\rceil\).
On \(1\le T'\le H\) active rounds let \(u_t\in\mathcal K\) be its decision,
let \(\mathcal L_t\) be convex, and let \(g_t\in\partial \mathcal L_t(u_t)\) be finite.
Feed
\(\bar g_t=g_t\min\{1,G/\|g_t\|_2\}\), with \(\bar g_t=0\) when \(g_t=0\).
For every path \(v_t\in\mathcal K\), put
\(P_2=\sum_{t=2}^{T'}\|v_t-v_{t-1}\|_2\). Then, pathwise,
\begin{equation}
\begin{aligned}
 \sum_{t=1}^{T'}[\mathcal L_t(u_t)-\mathcal L_t(v_t)]
 \le{}&\frac{3G}{2}\sqrt{H(D^2+2DP_2)}
       +\sqrt2\,GD\sqrt{H\log J}\\
 &+D\sum_{t=1}^{T'}(\|g_t\|_2-G)_+.
\end{aligned}
\label{eq:boosting_clipping}
\end{equation}
\end{proposition}
\begin{proof}
The clipped feedback satisfies \(\|\bar g_t\|_2\le G\).
The domain, initialization, rate grid, and pre-update meta losses in
Algorithms~\ref{alg:reference-ader} and~\ref{alg:boost-head} satisfy Lemma~\ref{lem:ader_linear}; hence its
linear-loss bound applies over the \(T'\le H\) active rounds.
Convexity and the domain diameter give, at each round,
\[
 \mathcal L_t(u_t)-\mathcal L_t(v_t)
 \le \langle g_t,u_t-v_t\rangle
 \le \langle\bar g_t,u_t-v_t\rangle
       +D\|g_t-\bar g_t\|_2.
\]
Radial clipping gives
\(\|g_t-\bar g_t\|_2=(\|g_t\|_2-G)_+\).
Sum these inequalities and substitute the explicit bound of
Lemma~\ref{lem:ader_linear}. No independence or fixed-in-advance sequence
of losses is required for this pathwise argument.
\end{proof}

\paragraph{Pilot envelopes and comparison with the native predictor.}
For binary classification,
\(\|g_t\|_2=|p_{t,1}-\mathbf1\{y_t=1\}|\,\|\phi_t\|_2\le\|\phi_t\|_2\).
For disjoint multiclass feature blocks,
\[
 \|g_t\|_2^2
 =\sum_c(p_{t,c}-\mathbf1\{y_t=c\})^2\|\phi_{t,c}\|_2^2
 \le2\max_c\|\phi_{t,c}\|_2^2.
\]
For regression, the candidate gradient throughout the box obeys
\[
 \|(b_t+\langle u,\phi_t\rangle-\widetilde y_t)\phi_t\|_2
 \le (|b_t-\widetilde y_t|+\rho\|\phi_t\|_1)\|\phi_t\|_2.
\]
Algorithm~\ref{alg:boost-head} sets \(G\) from these envelopes on the pilot
rows and then holds it fixed. Later gradients may exceed \(G\); the final
term in \eqref{eq:boosting_clipping} accounts for their excess and is zero
if no clipping is needed.

Taking the native comparator \(v_t=0\), so \(P_2=0\), and substituting
\(D=2\rho\sqrt d\) yields
\begin{equation}
 \sum_{t=1}^{T'}[\mathcal L_t(u_t)-\mathcal L_t(0)]
 \le \rho G\sqrt{dH}\bigl(3+2\sqrt{2\log J}\bigr)
    +2\rho\sqrt d\sum_{t=1}^{T'}(\|g_t\|_2-G)_+.
 \label{eq:boost_native_bound}
\end{equation}
Warm-up and pilot rounds add zero excess because they expose native forecasts.
The regression statement concerns the unguarded candidate and half squared
loss. The additional guard changes the exposed forecast, and trimmed
MAE performance is evaluated empirically.

\section{Forest algorithms and implementation specification}
\label{app:forest-algorithms}
The forest construction has three interfaces: a tree supplies advice, a weighter
combines the incumbent advice, and a lifecycle decides which physical trees
occupy the slots. The main text analyzes ideal MDW and ADER
(Appendix~\ref{sec:meta_appendix}). The primary ARF-W and ORF runs use the numerical MDW version;
Algorithms~\ref{alg:forest-adapter}--\ref{alg:ddw-lifecycle} specify that
implementation and its shared interfaces. Algorithm~\ref{alg:reference-ader}
gives the ADER alternative in Appendix~\ref{app:ader-alternative}.
Replacing the core changes weighting,
while the base-tree and lifecycle rules remain as stated below.

\subsection{Inputs, advice, and initialization}
Inputs are the task, fixed class order or frozen regression transforms, scored
horizon $H$, and run seed. Each run starts with an untrained forest and freshly
initialized optimizer. Regression uses the
500-row calibration transforms of Appendix~\ref{app:protocol}; subsequent losses
and training targets use $\widetilde y$, and evaluation forecasts are transformed
back to the original units. No regression forecast is clipped before evaluation.
The calibration prefix only fits the frozen transforms: it is neither scored
nor used for tree training, optimizer updates, or lifecycle advancement.
Trees are instantiated before the first scored prediction. The horizon sizes
the optimizer grids; reaching it does not trigger a restart.

\paragraph{Base learners.}
ARF-W, ORF, and the matched ARF controls use River 0.22.0 ARF Hoeffding trees.
Table~\ref{tab:forest-tree-settings} gives their common settings. A tree receives
training weight $k\sim\operatorname{Poisson}(6)$ and trains only if $k>0$.
ARF-W consumes one forest random-number generator in tree order. ORF assigns
each physical tree a separate generator using the implementation's eight-byte
BLAKE2b seed derived from the identifier
\texttt{seed:slot:role:serial}, where role is incumbent or challenger and serial
counts creations for that slot and role. The same generator supplies its leaf
feature subsets and Poisson draws; promotion preserves that generator.

\begin{table}[!htbp]
\centering\footnotesize
\caption{Base-tree settings shared by the forest methods. $F$ is the number of
feature keys presented at the first prediction, including regression one-hot
columns. Other behavior follows the named River 0.22.0 base learner.}
\label{tab:forest-tree-settings}
\setlength{\tabcolsep}{4pt}
\renewcommand{\arraystretch}{1.08}
\begin{tabular}{@{}p{0.31\linewidth}p{0.30\linewidth}p{0.32\linewidth}@{}}
\toprule
Setting & Classification & Regression\\
\midrule
Feature subset / grace period & $\operatorname{round}(\sqrt F)$ / 50 & same\\
Depth / binary splits & unlimited / false & same\\
Split confidence / tie threshold & $0.01$ / $0.05$ & same\\
Split criterion & information gain & variance reduction\\
Leaf predictor & naive-Bayes adaptive; threshold 0 & adaptive mean/linear; decay $0.95$\\
Numeric observer & Gaussian splitter & TEBST-equivalent splitter\\
Minimum split samples & library default & 5\\
Minimum branch / maximum share & $0.01$ / $0.99$ & not applicable\\
Memory budget (MB) & 100 & 500\\
Memory-estimate period & $2{,}000{,}000$ & same\\
Merit prepruning / poor-attribute removal & true / false & same\\
Stop memory management & false & false\\
\bottomrule
\end{tabular}
\end{table}

\paragraph{Advice and losses.}
For classification, align each sparse probability mapping to the declared class
order, filling absent classes with zero; an empty mapping gives the uniform
distribution. Validate its sum and entries to tolerance $10^{-12}$ and clip
only excursions within that tolerance, without renormalizing. Class decisions
use the first declared class attaining the maximum. For regression, an untrained
tree's \texttt{None} prediction is zero. Invalid or non-finite advice aborts a run.
For cached advice $h$ and target $y$, define
\[
\begin{array}{c@{\qquad}cc}
 & \text{classification} & \text{regression}\\[2pt]
 L(h,y) & \tfrac12\|h-e_y\|_2^2 & \min\{(h-\widetilde y)^2/4,1\}\\[2pt]
 S(h,y) & \mathbf1\{\arg\max h=y\} & 1-L(h,y)
\end{array}
\]
The weighter and paired comparisons use $L$; the ORF availability sequence uses
$S$. Regression evaluation uses the exposed forecast in original units.

\paragraph{Round and counter conventions.}
A pending prediction caches the row, all advice, availability, weights, and
forecast. Repeated prediction of that row returns the cache without advancing
time. Learning must use the same row and consumes the cache exactly once.
Slot indices below are $0,\ldots,N-1$. We let $q_i$ count comparisons already
opened, increment it before allocating a new level, and never reset it.
Paired observations are indexed from zero. These conventions distinguish
storage indices from physical birth and deadline times.

\subsection{Weighting interface and evaluated optimizer}
\begin{paperalgorithm}{Available-slot prediction and feedback}{alg:forest-adapter}
\textbf{State:} an online core with $N$ coordinates; cache empty.
The evaluated version uses Algorithm~\ref{alg:forest-dr} and
$\epsilon_{\rm num}=10^{-15}$.
The ADER alternative uses Algorithm~\ref{alg:reference-ader} on $\Delta_N$,
$D=\sqrt2$, $G=\sqrt N$, horizon $H$, and $\epsilon_{\rm num}=0$.
\begin{enumerate}
\setlength{\itemsep}{2pt}\setlength{\parskip}{0pt}
\item \textbf{Predict$(a)$:} require $a\in\{0,1\}^N$ and $\sum_i a_i>0$.
Read the core proposal $r$; set $z=(r)_+$ and $s=\langle a,z\rangle$.
If $s>\epsilon_{\rm num}$, play $w=(a\odot z)/s$; otherwise play
$w=a/\sum_i a_i$. Cache $(a,w,r,z)$ and return $w$.
\item \textbf{Update$(\boldsymbol l,a,w)$:} require a pending prediction,
the cached $a,w$, and $\boldsymbol l\in[0,1]^N$. Form
$b=\langle w,\boldsymbol l\rangle$ and
$g=a\odot(\boldsymbol l-b\mathbf1)$.
This $b$ is the weighted average of individual losses.
\item Set $d=z-r$ and $h=g$. If $\|d\|_2>\epsilon_{\rm num}$ and
$\langle g,d\rangle>0$, set
$h=g-\langle g,d\rangle d/\|d\|_2^2$.
Feed $h$ to the core, check finite state, and clear the cache.
\end{enumerate}
For the MDW bound in the main theorem, use the ideal core in
Appendix~\ref{app:dr-main} and $\epsilon_{\rm num}=0$ in this adapter.
For the ADER alternative, the simplex proposal has $d=0$, so step 3 feeds $h=g$.
Every physical-tree replacement leaves this entire weighter state intact.
\end{paperalgorithm}

\begin{paperalgorithm}{MDW core used in the reported forest runs}{alg:forest-dr}
\textbf{Initialize:} $G=\sqrt N$, $\epsilon=1$, $V=4G^2$, and $v_k=0$ for
\[
 J_{\rm DR}=\max\{1,\lceil\log_2\sqrt{\max(2,H)}\rceil\},\qquad
 \eta_k=\min\{2^k/(G\sqrt H),1/G\},\quad 1\le k\le J_{\rm DR}.
\]
With $\epsilon_{\rm num}=10^{-15}$, define
\[
 \alpha_{\rm DR}(V)=\frac{(\epsilon/J_{\rm DR})G^2}
 {V\,[\max\{\log\max(V/G^2,1+\epsilon_{\rm num}),\epsilon_{\rm num}\}]^2}.
\]
\textbf{Predict:} return $r=\sum_k v_k$.
\textbf{Update$(h)$:}
\begin{enumerate}
\setlength{\itemsep}{2pt}\setlength{\parskip}{0pt}
\item Compute $V'=V+\|h\|_2^2$, $\alpha=\alpha_{\rm DR}(V)$, and
$\alpha'=\alpha_{\rm DR}(V')$.
\item For every $k$, using the old $v_k$, put
\[
 \theta_k=
 \begin{cases}
 -h,&\|v_k\|_2\le\epsilon_{\rm num},\\
 \dfrac{2\log(1+\|v_k\|_2/\alpha)}{\eta_k\|v_k\|_2}v_k-h,
   &\text{otherwise}.
 \end{cases}
\]
If $\|\theta_k\|_2\le\epsilon_{\rm num}$, set $v'_k=0$.
Otherwise set
\[
 e_k=\min\{\tfrac12\eta_k(\|\theta_k\|_2-2\eta_k\|h\|_2^2)_+,700\},
 \qquad
 v'_k=\alpha'(e^{e_k}-1)\frac{\theta_k}{\|\theta_k\|_2}.
\]
\item Store $(V,v_k)\leftarrow(V',v'_k)$; abort on any non-finite state.
\end{enumerate}
This is the numerical form of~\eqref{eq:corrected_core_update}: the inverse
gradient uses the old scale, and the new point uses the updated scale.
Its numerical thresholds and exponent cap are not covered by the real-arithmetic guarantee.
\end{paperalgorithm}

\paragraph{The reported ADER variant.}
It uses the same expert-loss adapter and simplex component learners as
Algorithm~\ref{alg:reference-ader}, with component step sizes multiplied by four.
With $J$ components, initial points are $x_{k,1}=\mathbf1/N$, initial meta
weights are $\pi_{k,1}=1/J$, and the round counter starts at zero.
Before the meta update it replaces each current meta weight $\pi_k$ by
$\max\{\pi_k,10^{-15}\}$:
\[
 \pi'_k\propto\max\{\pi_k,10^{-15}\}
           \exp(-\gamma\langle g,x_k^{\rm old}\rangle).
\]
The meta rate is unchanged, and the predicted mixture is projected onto the
simplex before masking. This identifies the evaluated update variant separately
from the exact ADER instantiation in Appendix~\ref{app:ader-alternative}.

\subsection{ARF-W and the ARF controls}
\begin{paperalgorithm}{One cached round of ARF-W}{alg:dwarf-round}
\textbf{State:} $N=100$ incumbent trees $T_i$; one shared forest generator;
for each $i$, a warning ADWIN($0.01$), drift ADWIN($0.001$), optional background
tree $B_i$, metric, and regression residual-variance statistic. Detectors have
clock 32, five buckets, minimum window 5, and grace period 10.
Initially, all incumbents are untrained, detector and metric states are fresh,
and no background trees are present.
\begin{enumerate}
\setlength{\itemsep}{2pt}\setlength{\parskip}{0pt}
\item \textbf{Predict$(x)$:} if this row is pending, return its cache without
recomputation. Otherwise obtain and cache all incumbent advice $h_i$.
Use Algorithm~\ref{alg:forest-adapter} with $a=\mathbf1$ and return
$\widehat y=\sum_iw_ih_i$ (probability vector in classification).
\item \textbf{Learn$(x,y)$:} verify the pending row; calculate
$l_i=L(h_i,y)$ from cached advice and update the weighter.
\item For each $i$ in slot order, execute steps 3--5: obtain the tree's native point prediction
$\widehat y_i=T_i.\texttt{predict\_one}(x)$ before training it, and update its
Accuracy/MSE bookkeeping metric. Draw $k\sim\operatorname{Poisson}(6)$ from
the shared generator. If $k=0$, continue to the next tree.
\item Train $B_i$, if present, and then $T_i$ with weight $k$.
For classification set $u=\mathbf1\{\widehat y_i\ne y\}$.
For regression add $e=\widetilde y-\widehat y_i$ to the native sample-variance
statistic; if this is its first residual or its standard deviation is zero,
set $u=1/2$, otherwise set $u=(e+3s)/(6s)$. This native detector input is
not clipped.
\item Update the warning detector with $u$. On a warning, replace $B_i$ by
a fresh tree and reset that detector. Then update the drift detector with $u$.
On drift, replace $T_i$ by $B_i$ if present, or by a fresh tree otherwise;
clear the background tree and reset the drift detector and metric, and the
warning detector if $B_i$ was present.
The weighter coordinate is retained.
\item After all slots, clear the row cache.
\end{enumerate}
The native point prediction in step 3 is used for ARF detector/bookkeeping
behavior; the cached probability advice in step 2 supplies the weighter loss.
In particular, a zero Poisson draw skips both detectors.
\end{paperalgorithm}

ARF100-U uses the same native lifecycle with uniform aggregation instead of the
weighter. ARF100-N uses River's native Accuracy-weighted classification vote or
regression median; ARF10 makes that substitution with ten trees. These controls
retain the original River TEBST object in regression, whereas the forest
implementation uses the arithmetic-equivalent optimized splitter.

\subsection{ORF pool, score sequences, and paired evidence}
The ORF pool has four permanent slots $0$--$3$ and 96 dynamic slots.
For powers $p=0,\ldots,47$, put $L_p=\max\{50,2^p\}$ and allocate two
slots for $p\le5$, three for $6\le p\le17$, two for $18\le p\le35$,
and one for $p\ge36$, in increasing-power order. The permanent slots never
expire and are always available. Each dynamic slot stores its base lifetime $L$,
physical birth $b$, cumulative lifetime $H_i$, deadline $e$, extension count
$r$, score sequence, metric, persistent $q_i$, and at most one live challenger.
The current incumbent is the only tree in that slot used for prediction.
Here $H_i$ is the incumbent's cumulative lifetime, distinct from the optimizer
horizon $H$ above.

\paragraph{Fresh installation.}
$\operatorname{Fresh}(i,c)$ creates a new incumbent tree, its generator, metric,
and empty score sequence; sets $(b,H_i,e,r)=(c,L,c+L,0)$; and clears all challenger
state. It preserves $q_i$ and the weighter. Initial installations use $c=0$ and
$q_i=0$, so $(b,H_i,e,r,q_i)=(0,L,L,0,0)$. All 100 initial incumbents are
untrained, no challengers are present, and only the four permanent slots are
available until dynamic incumbents accumulate qualifying scores. The first
scored prediction advances the lifecycle clock from zero to $t=1$; an initial
$L=50$ slot therefore creates its first challenger at round 25 and has initial
deadline 50. A promoted tree
retains its physical birth and its learned state rather than calling
$\operatorname{Fresh}$.

\paragraph{Score sequence and current availability.}
Each physical tree has its own availability state, initialized with observation count
$n=0$, $m_0=1/2$, $\lambda_1=1/2$, and
$A_0=B_0=Z_0=R_0=V_0=0$. On its
$n$th score $z_n=S(h,y)$, with $n\ge1$, perform
\begin{align*}
 \psi_n&=-\tfrac14\{\log(1-\lambda_n)+\lambda_n\},&
 A_n&=A_{n-1}+\lambda_n,\\
 Z_n&=Z_{n-1}+z_n,&
 B_n&=B_{n-1}+z_n\lambda_n,\\
 R_n&=R_{n-1}+4(z_n-m_{n-1})^2\psi_n,&
 m_n&=\frac{1/2+Z_n}{n+1},\\
 V_n&=V_{n-1}+(z_n-m_n)^2,&
 \sigma_n^2&=\frac{1/4+V_n}{n+1},\\
 \lambda_{n+1}&=\min\!\left\{
 \sqrt{\frac{2\log10}{\sigma_n^2(n+1)\log(n+2)}},\frac12\right\},&
 \operatorname{LCB}_n&=\frac{B_n-\log10-R_n}{A_n}.
\end{align*}
These are the documented PMEB recursions with nominal level $0.1$
\citep{waudbysmith2022betting}. We use $\operatorname{LCB}_n$ only as a
pre-outcome availability statistic; the dynamic-regret guarantee requires no
current-risk or future-performance guarantee for it. At prediction time a dynamic incumbent is
available iff $n>0$ and its \emph{current} $\operatorname{LCB}_n\ge0$.
There is no permanent admission flag. Retention keeps the sequence and
promotion transfers the challenger's sequence. Four permanent slots ensure a
nonempty available pool.

\paragraph{Paired four-bet subroutine.}
In this subroutine, $\alpha$ is the test level and $D$ the number of paired
observations available before the deadline, rather than a domain diameter.
At a challenger birth, increment $q_i$, assign
$\alpha=0.05/[96q_i(q_i+1)]$, set the comparison budget $D=e-t$, and initialize
four component log wealths $U_\beta=V_\beta=V_\beta^{\rm late}=0$ for
$\beta\in\{1/8,1/4,1/2,1\}$. Let $j=0$ denote the next pair index and
$j_{\rm late}=\lfloor D/2\rfloor$. On each cached loss pair, put
$d=l^{\rm inc}-l^{\rm ch}$ and update
\[
 U_\beta\leftarrow U_\beta+\log(1+\beta d),\qquad
 V_\beta\leftarrow V_\beta+\log(1-\beta d).
\]
If $j\ge j_{\rm late}$, also add $\log(1-\beta d)$ to
$V_\beta^{\rm late}$; then increment $j$.
Use $\log0=-\infty$ and stable log-sum-exp to form
\[
 \log E=\operatorname{LSE}_{\beta}(U_\beta)-\log4,
 \qquad
 \log E^{\rm keep}=\operatorname{LSE}_{\beta}(V_\beta^{\rm late})-\log4.
\]
Certification is $\log E\ge\log(1/\alpha)$; a comparison with no late
observation has $\log E^{\rm keep}=0$. The forward wealth $E$ has the null-supermartingale property proved in
Appendix~\ref{sec:up_eprocess}. The reverse full-window wealth is recorded
but does not enter the retention decision with $L$-round extensions.

\begin{paperalgorithm}{One cached round of ORF}{alg:ddw-round}
\textbf{State:} the pool and persistent weighter above, with one generator per
physical tree and current lifecycle counter $t$.
\begin{enumerate}
\setlength{\itemsep}{2pt}\setlength{\parskip}{0pt}
\item \textbf{Predict$(x)$:} if this row is pending, return its cached forecast.
Otherwise advance $t$ once and execute Algorithm~\ref{alg:ddw-lifecycle}.
Cache incumbent advice $h_i$ and each live challenger's advice $h_i^{\rm ch}$.
Read the availability mask from the permanent status/current score sequence.
Call Algorithm~\ref{alg:forest-adapter} and return $\sum_iw_ih_i$.
Challenger advice is used only for its own score and paired comparison.
\item \textbf{Learn$(x,y)$:} verify the pending row. Compute every incumbent
loss $l_i=L(h_i,y)$ and update the weighter using the cached mask and weights.
\item For each slot $i$ in order, execute steps 3--4: increment the incumbent's
bookkeeping count, update its metric and availability state with $S(h_i,y)$, and, if a challenger exists,
update that pair with $(l_i,L(h_i^{\rm ch},y))$.
\item Draw $k$ from the incumbent's generator and train it with weight $k$
if $k>0$. If a challenger exists, then update its metric and availability state, draw
from its own generator, and train it if its draw is positive.
\item Clear the row cache. Use evidence from this row at the next performed
lifecycle pass; do not replace any cached model during this update.
\end{enumerate}
All live trees receive score updates and every active pair receives an
observation even when one or both Poisson training draws are zero.
\end{paperalgorithm}

\begin{paperalgorithm}{ORF lifecycle before prediction at time $t$}{alg:ddw-lifecycle}
For each dynamic slot in index order, execute the following steps once.
Write $(b,H_i,e,r)$ for its incumbent metadata and $L$ for its fixed base lifetime.
\begin{enumerate}
\setlength{\itemsep}{2pt}\setlength{\parskip}{0pt}
\item \textbf{Birth.} If no challenger is active and
$t\ge b+\lfloor H_i/2\rfloor$, create one fresh challenger with physical
birth $t$, its own generator, metric and empty availability state, and the paired
test above. Mark the comparison active. At most one challenger is active per slot.
\item \textbf{Certified promotion.} If the active comparison is certified,
replace the incumbent with that challenger, preserving its physical birth,
tree state, generator, metric, and availability state. Set $(H_i,e,r)=(L,t+L,0)$,
clear all challenger/test state, and finish this slot's pass.
\item \textbf{Deadline.} Otherwise, if $t\ge e$ and a challenger exists, retain the incumbent iff
the test has at least one observation, $\log E^{\rm keep}>0$, and $r<64$.
On retention set $(H_i,e,r)=(H_i+L,t+L,r+1)$ and discard the challenger/test.
Preserve the incumbent's birth, tree, score sequence, and generator.
If retention fails, call $\operatorname{Fresh}(i,t)$ instead.
An expired slot without a challenger also calls $\operatorname{Fresh}(i,t)$.
\item Otherwise leave the slot unchanged. Every transition preserves the
slot's comparison count and weighting state. Do not rerun the birth check
after a promotion, retention, or fresh installation in this pass.
\end{enumerate}
Certification is checked before deadline retention, including evidence from
the last comparison observation. A retention therefore starts its next
comparison on the next lifecycle pass, without another half-lifetime wait;
a promoted tree keeps its original birth clock.
\end{paperalgorithm}

\subsection{Controls and ablation substitutions}
\begin{table}[!htbp]
\centering\footnotesize
\caption{Changes defining the principal forest controls and ablations.
Unchanged components follow the algorithms above. The exact ADER reference
and the two documented optimizer ablations are identified separately.}
\label{tab:algorithm-variants}
\setlength{\tabcolsep}{4pt}
\begin{tabular}{@{}p{0.23\linewidth}p{0.71\linewidth}@{}}
\toprule
Method/arm & Substitution\\
\midrule
ARF-W & MDW weights; native ARF tree/detector lifecycle
(Algorithm~\ref{alg:dwarf-round}); all slots available.\\
ORF & MDW weights; retention with $L$-round extensions;
Algorithms~\ref{alg:ddw-round}
and~\ref{alg:ddw-lifecycle}.\\
ADER instantiation & Replace the core by Algorithm~\ref{alg:reference-ader};
use its exact available-slot reduction in Appendix~\ref{app:ader-alternative}.\\
ARF100-U & Native ARF lifecycle; uniform classification vote or regression mean.\\
ARF100-N / ARF10 & Native ARF lifecycle and aggregation; 100 / 10 trees.\\
Uniform vote on ORF trees & Replay the same physical trees and availability; use
$w_i=a_i/\sum_j a_j$.\\
Renewal without challengers & Suppress challengers and tests; call
$\operatorname{Fresh}(i,t)$ at every dynamic deadline.\\
No deadline retention & Keep challenger births and certified promotion; call
$\operatorname{Fresh}(i,t)$ at each uncrossed deadline.\\
No certified promotion & Suppress certified promotions; retain the paired comparisons
for the ordinary deadline-retention rule.\\
Random deadline retention & Keep certified promotion; use the sampling rule below,
with probabilities estimated from saved ORF decisions per stream and slot power.\\
ORF (ADER variant) & Use the documented fourfold-rate, floored-meta-weight variant above.\\
ORF (alternative DR update) & Use Algorithm~\ref{alg:forest-dr} with the updated
scale $\alpha'$ replacing $\alpha$ in the expression for $\theta_k$;
all other updates and initialization are unchanged.\\
\bottomrule
\end{tabular}
\end{table}

\paragraph{Alternative DR update.}
The alternative dynamic-regret (DR) update uses the same rate grid, initialization,
available-slot adapter, and numerical safeguards as MDW. Its sole change is to
use $\alpha'=\alpha_{\rm DR}(V+\|h\|_2^2)$ in both the inverse-gradient
calculation for $\theta_k$ and the new-radius calculation in
Algorithm~\ref{alg:forest-dr}; MDW uses the old scale in the former.
The exact MDW guarantee does not cover this altered recurrence.

\paragraph{Random deadline retention.}
For each stream $d$ and slot power $p$, let $K_{d,p}$ and $F_{d,p}$ count
retentions and deadline resets in the saved ORF event logs. Set
$\rho_{d,p}=K_{d,p}/(K_{d,p}+F_{d,p})$ when the denominator is positive;
otherwise use the stream-wide ratio $\sum_pK_{d,p}/\sum_p(K_{d,p}+F_{d,p})$.
Counts pool seeds 1--3 for 25 streams. For Bank Marketing, Gas Turbine,
Hotel Bookings, Household Power, NOAA Weather, Online News, Rialto, and
Steel Energy, they use instrumented seed-1 reruns whose predictions reproduced
the saved runs exactly. These probabilities are fixed before running the control.
Each forest uses a separate Python \texttt{random.Random} generator initialized
with its model seed, shared across slots in lifecycle order and preserved
across tree replacements. At an uncertified deadline with comparison
observations, draw $U\sim\mathrm{Uniform}[0,1)$ and retain iff
$U<\rho_{d,p}$ and $r<64$. The draw precedes the cap check; a deadline without
comparison observations renews without a draw. Certified promotion and all
other lifecycle rules are unchanged. There is one realization per model seed
(1--3). The control matches retention probabilities, not the realized counts,
timing, or identities of retained trees.

\section{SGBT/SGBR and the detached correction: algorithms}
\label{app:boost-algorithms}
The native learner and the correction have separate state. The native learner
is the configured MOA SGBT/SGBR model; it receives every labeled row and
retains its feature subspaces, bagging, stage updates, and internal tree
replacement. The head reads its pre-label predictions and updates only its
own coefficients. The response below is the class label or, in regression,
the standardized target \(\widetilde y\); output conversion back to original
units occurs after the head and guard.
In classification, the anchor \(a\) is a score vector satisfying
\(\operatorname{softmax}(a)=p^{\rm nat}\), so zero correction preserves
the native probabilities.

\paragraph{How boosting and bagging combine.}
At stage \(m\), OzaBag resamples the incoming training example separately for
its \(B\) members using Poisson(1) counts. Their mean is the stage prediction,
and the \(M\) stage predictions add to the committee score
\citep{oza2001online,gunasekara2025gradient}.
Boosting trains later stages on derivative-based residual targets computed
from preceding stages. In conventional additive-score notation, if
\(g=\partial_z L(y,z)\) and \(h=\partial_z^2 L(y,z)>0\), then
\[
 gq+\tfrac12hq^2=\tfrac12h(q+g/h)^2-\tfrac{g^2}{2h}.
\]
Thus the local quadratic target is \(-g/h\), with weight \(h\)
\citep{gunasekara2024gradient}. This explains the Newton-style stage objective;
the unchanged native training call implements its own score orientation,
learning rate, and Hessian handling. The correction uses the documented
\emph{raw} member outputs at inference: no additional learning-rate factor
multiplies the sums in Algorithm~\ref{alg:boost-advice}.

\begin{paperalgorithm}{Extract native advice and correction features}{alg:boost-advice}
\textbf{Input:} a fixed pre-label native-model state, feature vector \(x\),
\(M\) stages, \(B\) members per stage, and \(C\ge2\) classes when applicable.
\begin{enumerate}\setlength{\itemsep}{2pt}
 \item For each native committee \(c\) and stage \(m\), construct exactly the
 native stage sub-instance (its feature subspace and encoding). Read every
 member's raw prediction \(v_{c,m,j}\), \(j=1,\ldots,B\), and cache
 \[
  h_{c,m}=B^{-1}\sum_jv_{c,m,j},\qquad r_c=\sum_mh_{c,m}.
 \]
 The reported runner checks agreement with native stage and committee scores
 to tolerance \(10^{-12}\).
 \item \textbf{Binary classification:} there is one committee. Set
 \(a=(0,-r)\), \(p^{\rm nat}=\operatorname{softmax}(a)\),
 \(d=MB\), and \(\phi_{m,j}=-v_{m,j}/B\); assign every coordinate to class 1.
 This equals native \(\operatorname{softmax}(r,0)\), with class indices 0 and 1.
 \item \textbf{Multiclass classification:} use one native committee per class.
 Set \(a_c=\log\sigma(-r_c)\),
 \(p^{\rm nat}=\operatorname{softmax}(a)\), and
 \(\phi_{c,m,j}=-v_{c,m,j}/B\), assigned to class \(c\), with \(d=CMB\).
 This is the native normalization of positive one-vs-rest votes.
 Here \(\sigma(z)=(1+\exp(-z))^{-1}\); evaluate \(\log\sigma\) stably.
 \item \textbf{Regression:} there is one committee. Set
 \(b=r\), \(d=MB\), and \(\phi_{m,j}=v_{m,j}/B\).
 \item Return and retain the advice, anchor/baseline, and feature vector for
 the pending outcome. Classification anchor probabilities are also checked
 against native probabilities to tolerance \(10^{-12}\).
\end{enumerate}
\end{paperalgorithm}

\begin{paperalgorithm}{Prequential detached correction of SGBT/SGBR}{alg:boost-head}
\textbf{Inputs:} configured native learner, scored horizon \(n\ge10\), and
\((\rho,c_G)=(2,4)\) for classification or \((0.5,1)\) for regression.
Let \(w=\min\{200,\lfloor n/10\rfloor\}\) and
\(q=\min\{500,\lfloor n/10\rfloor\}\).
\textbf{State:} pilot maximum \(B_{\max}=0\), regression pilot squared-residual
sum \(R=0\); deployed ADER and guard are created after the pilot.
For scored rounds \(t=1,\ldots,n\):
\begin{enumerate}\setlength{\itemsep}{2pt}
 \item \textbf{Activate after the pilot.} At \(t=w+q+1\), set
 \(G=\max\{10^{-6},c_GB_{\max}\}\) and initialize
 Algorithm~\ref{alg:reference-ader} on
 \(\mathcal K=[-\rho,\rho]^d\), with \(D=2\rho\sqrt d\),
 horizon \(H=n\), and initial point 0. For regression also set
 \(s_0^2=R/q\), \(s^2=s_0^2\), and \(\mathcal C=\mathcal Q=0\).
 \item \textbf{Predict before observing the response.}
 During warm-up \(t\le w\), expose the native forecast.
 On subsequent rows, cache Algorithm~\ref{alg:boost-advice}'s outputs.
 During the pilot \(w<t\le w+q\), again expose the native forecast.
 On active rounds \(t>w+q\), obtain ADER's coefficient vector \(u_t\) and compute
 \[
  p_t=\operatorname{softmax}\!\left(a_c+
                     \sum_{i:c(i)=c}u_{t,i}\phi_i\right)
  \quad\text{or}\quad f_t=b+\langle u_t,\phi\rangle.
 \]
 Expose \(p_t\) in classification; in regression expose
 \(b+\lambda\delta\) from the causal guard below, caching
 the unguarded candidate \(f_t\) and capped correction \(\delta\).
 \item \textbf{Observe and score.} Receive the outcome and score the
 previously exposed forecast using the evaluation metrics and units in
 Appendix~\ref{app:protocol}.
 \item \textbf{Collect pilot statistics, if \(w<t\le w+q\).}
 Update \(B_{\max}\) with the maximum of its old value and
 \[
 B_t=\begin{cases}
 \|\phi\|_2,&\text{binary classification},\\
 \sqrt2\max_c\|\phi_c\|_2,&\text{multiclass classification},\\
 (|b-\widetilde y|+\rho\|\phi\|_1)\|\phi\|_2,&\text{regression}.
 \end{cases}
 \]
 For regression also set \(R\leftarrow R+(b-\widetilde y)^2\).
 No deployed coefficient update uses these pilot rows.
 \item \textbf{Update the active head, if \(t>w+q\).}
 Use the cached pre-label advice to form
 \[
 g_i=\phi_i(p_{t,c(i)}-\mathbf1\{y=c(i)\})
 \quad\text{or}\quad g=(f_t-\widetilde y)\phi.
 \]
 Set \(\bar g=g\min\{1,G/\|g\|_2\}\), with \(\bar g=0\) for \(g=0\),
 count a clipped round when \(\|g\|_2>G\), and pass \(\bar g\) to
 Algorithm~\ref{alg:reference-ader}. Its meta losses use the component
 points \emph{before} their projected updates. Update the regression guard
 from the cached \(\delta\) and residual \(e=b-\widetilde y\).
 \item \textbf{Train the native learner.} On every round, including warm-up
 and pilot, call the configured native model's training method once with
 \((x,y)\) or \((x,\widetilde y)\). This call computes native stage targets
 and performs bagging/tree updates. It receives no corrected prediction,
 head gradient, or guarded residual as a replacement target.
\end{enumerate}
\end{paperalgorithm}

\paragraph{Causal regression guard.}
Use the previous state \((\mathcal C,\mathcal Q,s^2)\), with
\(s=\sqrt{s^2}\), to predict:
\begin{equation}
 \delta=\operatorname{clip}(f_t-b,-4s,4s),\qquad
 \lambda=\operatorname{clip}\!\left(
              -\frac{\mathcal C}{\mathcal Q+0.1s^2},0,1\right),\qquad
 \widehat y_t=b+\lambda\delta.
 \label{eq:boost_guard_predict}
\end{equation}
For a complete mathematical specification, return \(b\) directly when
\(f_t-b=0\), and set \(\lambda=0\) when its denominator is zero. These
are explicit totalizing conventions.
After observing the standardized target, use the old scale in
\[
\begin{aligned}
 e&=b-\widetilde y,\qquad \kappa=\exp(-1/500),\quad \kappa'=\exp(-1/2000),\\
 \mathcal C&\leftarrow\kappa\mathcal C+(1-\kappa)e\delta,\qquad
 \mathcal Q\leftarrow\kappa\mathcal Q+(1-\kappa)\delta^2,\\
 s^2&\leftarrow\max\{10^{-12}s_0^2,\,
        \kappa's^2+(1-\kappa')\operatorname{clip}(e,-3s,3s)^2\}.
\end{aligned}
\]
Thus all forecast-time guard values depend only on earlier outcomes.
If \(s_0>0\), the denominator stays positive, so the zero-denominator convention
is unused. If \(s_0=0\), the stated recursion keeps \(s=\delta=0\),
so the exposed forecast remains native. The ADER gradient is evaluated at \(f_t\), not at the guarded
forecast \(\widehat y_t\).

\paragraph{Native configuration and driver state.}
The matched runs use MOA through CapyMOA 0.11, a 75\% stage feature fraction,
one-hot handling enabled internally, classification squared-loss mode disabled,
and learning rate 0.1 for classification or 1 for regression. Each stage is
\texttt{meta.OzaBag -s B} with FIMT-DD members having grace period 50,
confidence 0.01, variance-reduction splits, and the \texttt{-e} option.
Appendix~\ref{app:boosting} gives the committee shapes. Declared nominal inputs use ordinal codes; regression features
are unscaled and the target uses the same fixed prefix transform as the forests.

The evaluated implementation also updates a shadow controller in its detached advice
driver; its coefficients are never exposed. Algorithm~\ref{alg:boost-head}
shows the separate deployed controller that determines forecasts. The reported
whole-process timing includes the driver's extra work.

\section{Experimental details, additional results, and limitations}
\label{app:results}
This appendix gives the protocol and supporting results for the 33 real-world
datasets. Unless stated otherwise, scores are means over model seeds 1--3.
All dataset averages give equal weight to each stream.

\subsection{Protocol and configurations}
\label{app:protocol}
\paragraph{Prediction, scoring, and preprocessing.}
Each row is predicted before its outcome is used for training, in one fixed
row order shared by all methods and seeds. Classification half-Brier is
$\frac12\sum_c(p_c-y_c)^2\in[0,1]$, with one-hot $y$; accuracy uses the
largest predicted probability, and log loss floors the true-class probability
at $10^{-15}$. Regression MAE is measured in original target units.
Tail-robust (trimmed) MAE removes each run's largest $0.1\%$ of absolute errors
(at least one row). Trimming does not define an online loss.

For regression, the first 500 unscored rows fix the transforms. The target is
centered at its median and scaled by its interquartile range divided by
$1.3489795003921634$, with population standard deviation and then one as
fallbacks. ARF-based methods standardize numerical features by prefix means
and population standard deviations, using unit scale for constant features.
Declared nominal features are one-hot encoded in regression and remain native
in classification. Boosting uses ordinal nominal codes and unstandardized
features, with the same target transform. Internal regression feedback uses
standardized units; evaluation forecasts are transformed back without clipping.
The booster's scored warm-up and pilot are separate from this calibration prefix.
Table~\ref{tab:datasets} gives all scored horizons. The scored HTTP-KDD99
prefix contains a single class, so the forests tie there; Table~\ref{tab:long}
covers the full stream.

For three-seed mean losses $\bar L_d^A,\bar L_d^B$, the pooled ratio is
$\exp\{|\mathcal D|^{-1}\sum_{d\in\mathcal D}
\log(\bar L_d^A/\bar L_d^B)\}$.
The primary forest and boosting summaries use all 17 classification and
16 regression datasets. Reductions are one minus this ratio. Main-table
forest summaries use native ARF100 as reference; ablations state their own
denominators, so their percentage reductions are not additive.

\paragraph{Forest configurations.}
Native ARF100 (ARF100-N) uses running-accuracy-weighted classification
probabilities and an unweighted regression median. Uniform ARF100 (ARF100-U)
uses arithmetic means with the same tree and detector settings. ARF-W retains
ARF's warning/drift detectors and background trees, replacing aggregation with
MDW. ORF uses the same weighter with four permanent and 96 dynamic
slots and at most one challenger per dynamic slot. Its lifecycle uses
the lifetime allocation specified in Appendix~\ref{app:forest-algorithms}, equal four-fraction betting, persistent levels
$0.05/[96q(q+1)]$, and at most 64 deadline retentions.

Both methods use $G=10$, budget $\epsilon=1$, and the scored horizon for the
optimizer. Feedback is individual-tree half-Brier or capped squared loss
$\min\{(f_i-\widetilde y)^2/4,1\}$. Slot-weight history survives replacement.
Lifecycle decisions precede prediction, evidence uses cached predictions,
and training follows scoring. Paired observations count even when a tree's
Poisson training draw is zero. Appendix~\ref{app:forest-algorithms} gives the
tree settings, availability rule, numerical safeguards, and complete updates.
ARF-W preserves ARF's shared tree random-number generator, whereas ORF uses
separate generators per physical tree; their full comparison includes this
implementation difference.

\paragraph{Software and resources.}
Forest methods use River 0.22.0, NumPy 2.1.3, and SciPy 1.15.2 on Python 3.13.
Boosting uses CapyMOA 0.11 on Python 3.10 and Java 17; the OSB and SOKNL
baselines of Appendix~\ref{app:baselines} use CapyMOA 0.11 on Python 3.13
and Java 21. The resource study used
an AWS c8a.16xlarge with 64 AMD EPYC 9R45 vCPUs, 123 GiB memory, and no swap;
numerical libraries were single-threaded. CPU measurements include all process
threads, and peak resident memory includes JVM overhead. The same-load
measurements retain differences in runners, encodings, and total trained models.

\subsection{Real-world results}
\label{app:realworld}
Table~\ref{tab:main-datasets} contains the complete primary forest comparison.
The following tables give dataset sources, classification
accuracy, and log loss. Missing source values are shown as dashes.
Rankings may differ across metrics; the main claims use half-Brier
and tail-robust MAE.
\begingroup
\small
\setlength{\tabcolsep}{3.5pt}
\renewcommand{\arraystretch}{1.1}
\begin{longtable}{@{}lrrrrl@{}}
\caption{Dataset catalog and scored horizons for the 33 streams. Counts are reported before encoding; links identify the sources. Regression scored rows exclude 500 calibration rows.}\label{tab:datasets}\\
\toprule
Stream & Source rows & Scored rows & Features & Classes & Link \\
\midrule
\endfirsthead
\multicolumn{6}{l}{\textit{Table \ref{tab:datasets} continued}}\\
\toprule
Stream & Source rows & Scored rows & Features & Classes & Link \\
\midrule
\endhead
\bottomrule
\endfoot
\multicolumn{6}{l}{\textbf{Classification}} \\
Bank Marketing & 45,211 & 45,211 & 15 & 2 & \href{https://archive.ics.uci.edu/dataset/222}{source} \\
Covtype & 581,012 & 50,000 & 54 & 7 & \href{https://archive.ics.uci.edu/dataset/31/covertype}{source} \\
EEG Eye State & 14,980 & 14,980 & 14 & 2 & \href{https://archive.ics.uci.edu/dataset/264}{source} \\
Elec2 & 45,312 & 45,312 & 8 & 2 & \href{https://github.com/online-ml/river/blob/main/river/datasets/elec2.py}{source} \\
Gas Sensor Drift & 13,910 & 13,910 & 128 & 6 & \href{https://archive.ics.uci.edu/dataset/224/gas}{source} \\
HTTP-KDD99 & 567,498 & 50,000 & 3 & 2 & \href{https://shebuti.com/http-kddcup99-dataset/}{source} \\
Hotel Bookings & 119,390 & 119,390 & 25 & 2 & \href{https://github.com/rfordatascience/tidytuesday/tree/main/data/2020/2020-02-11}{source} \\
INSECTS abrupt & 52,848 & 52,848 & 33 & 6 & \href{https://sites.google.com/view/uspdsrepository}{source} \\
INSECTS gradual & 24,150 & 24,150 & 33 & 6 & \href{https://sites.google.com/view/uspdsrepository}{source} \\
INSECTS recurring & 79,986 & 79,986 & 33 & 6 & \href{https://sites.google.com/view/uspdsrepository}{source} \\
Image Segments & 2,310 & 2,310 & 18 & 7 & \href{https://github.com/online-ml/river/blob/main/river/datasets/segment.py}{source} \\
NOAA Weather & 18,159 & 18,159 & 8 & 2 & \href{https://github.com/vlosing/driftDatasets}{source} \\
Occupancy Detection & 20,560 & 20,560 & 8 & 2 & \href{https://archive.ics.uci.edu/dataset/357}{source} \\
Phishing & 1,250 & 1,250 & 9 & 2 & \href{https://github.com/online-ml/river/blob/main/river/datasets/phishing.py}{source} \\
Rialto & 82,250 & 82,250 & 27 & 10 & \href{https://github.com/vlosing/driftDatasets}{source} \\
Room Occupancy & 10,129 & 10,129 & 18 & 4 & \href{https://archive.ics.uci.edu/dataset/864}{source} \\
Spam & 9,324 & 9,324 & 39,916 & 2 & \href{https://spamassassin.apache.org/old/publiccorpus/}{source} \\
\midrule
\multicolumn{6}{l}{\textbf{Regression}} \\
Abalone & 4,177 & 3,677 & 8 & \textemdash & \href{https://archive.ics.uci.edu/dataset/1/abalone}{source} \\
Air Quality CO & 7,674 & 7,174 & 16 & \textemdash & \href{https://archive.ics.uci.edu/dataset/360/air\%2B}{source} \\
Appliances Energy & 19,735 & 19,235 & 21 & \textemdash & \href{https://archive.ics.uci.edu/dataset/374}{source} \\
Beijing PM$_{2.5}$ & 41,757 & 41,257 & 13 & \textemdash & \href{https://archive.ics.uci.edu/dataset/381/beijing\%2Bpm2\%2B5\%2Bdata}{source} \\
Bike & 17,379 & 16,879 & 12 & \textemdash & \href{https://github.com/nuwangunasekara/SGBR/tree/f62f7b437512e020f57c4bcd03884c4724eda5b1/exp/RDatasets}{source} \\
Demand & 150,150 & 50,000 & 8 & \textemdash & \href{https://github.com/nuwangunasekara/SGBR/blob/f62f7b437512e020f57c4bcd03884c4724eda5b1/exp/RDatasets/DemandFCreate.py}{source} \\
Gas Turbine & 36,733 & 36,233 & 9 & \textemdash & \href{https://archive.ics.uci.edu/dataset/551}{source} \\
House8L & 22,784 & 22,284 & 8 & \textemdash & \href{https://github.com/nuwangunasekara/SGBR/tree/f62f7b437512e020f57c4bcd03884c4724eda5b1/exp/RDatasets}{source} \\
Household Power & 2,049,280 & 200,000 & 8 & \textemdash & \href{https://archive.ics.uci.edu/dataset/235}{source} \\
Metro & 48,204 & 47,704 & 7 & \textemdash & \href{https://github.com/nuwangunasekara/SGBR/tree/f62f7b437512e020f57c4bcd03884c4724eda5b1/exp/RDatasets}{source} \\
NZEnergy & 3,100,666 & 20,000 & 10 & \textemdash & \href{https://github.com/nuwangunasekara/SGBR/blob/f62f7b437512e020f57c4bcd03884c4724eda5b1/exp/RDatasets/NZ_energyCreate.py}{source} \\
Online News & 39,644 & 39,144 & 58 & \textemdash & \href{https://archive.ics.uci.edu/dataset/332}{source} \\
Seoul Bike & 8,760 & 8,260 & 13 & \textemdash & \href{https://archive.ics.uci.edu/dataset/560}{source} \\
Steel Energy & 35,040 & 34,540 & 9 & \textemdash & \href{https://archive.ics.uci.edu/dataset/851}{source} \\
Tetouan Power & 52,416 & 51,916 & 8 & \textemdash & \href{https://archive.ics.uci.edu/dataset/849}{source} \\
Trump Approval & 1,001 & 501 & 6 & \textemdash & \href{https://github.com/online-ml/river/blob/main/river/datasets/trump_approval.py}{source} \\
\end{longtable}
\endgroup

\clearpage
\begingroup
\small
\setlength{\tabcolsep}{3.5pt}
\renewcommand{\arraystretch}{1.1}
\begin{longtable}{@{}lrrrr@{}}
\caption{Classification accuracy in percent (higher is better). All scores are means over seeds 1--3.}\label{tab:accuracy}\\
\toprule
Stream & ARF100-N & ARF100-U & ARF-W & ORF \\
\midrule
\endfirsthead
\multicolumn{5}{l}{\textit{Table \ref{tab:accuracy} continued}}\\
\toprule
Stream & ARF100-N & ARF100-U & ARF-W & ORF \\
\midrule
\endhead
\bottomrule
\endfoot
Bank Marketing & 89.39 & 89.4 & 89.42 & 89.27 \\
Covtype & 87.78 & 87.7 & 90.91 & 90.79 \\
EEG Eye State & 97.77 & 97.77 & 99.03 & 99.25 \\
Elec2 & 90 & 89.96 & 93.01 & 93.26 \\
Gas Sensor Drift & 81.36 & 80.89 & 89.57 & 95.67 \\
HTTP-KDD99 & 100 & 100 & 100 & 100 \\
Hotel Bookings & 84.28 & 84.16 & 88.39 & 91.58 \\
INSECTS abrupt & 76.06 & 76.02 & 76.05 & 76.08 \\
INSECTS gradual & 78.67 & 78.53 & 79.18 & 78.56 \\
INSECTS recurring & 78.82 & 78.77 & 79.05 & 78.45 \\
Image Segments & 82.81 & 82.54 & 85.4 & 89.54 \\
NOAA Weather & 79.58 & 79.57 & 79.61 & 79.46 \\
Occupancy Detection & 98.76 & 98.76 & 99.22 & 99.27 \\
Phishing & 91.33 & 91.31 & 90.83 & 90.64 \\
Rialto & 83.47 & 81.97 & 81.42 & 86.82 \\
Room Occupancy & 98.53 & 98.54 & 99.42 & 99.52 \\
Spam & 88.72 & 88.5 & 94.71 & 95.13 \\
\end{longtable}
\endgroup

\begingroup
\small
\setlength{\tabcolsep}{3.5pt}
\renewcommand{\arraystretch}{1.1}
\begin{longtable}{@{}lrrrrrr@{}}
\caption{Classification log loss, with true-class probability floored at $10^{-15}$ (lower is better). C: SGBT + correction. All scores are means over seeds 1--3; dashes denote unreported values.}\label{tab:logloss}\\
\toprule
Stream & ARF100-N & ARF100-U & ARF-W & ORF & C $5\!\times\!20$ & C $10\!\times\!10$ \\
\midrule
\endfirsthead
\multicolumn{7}{l}{\textit{Table \ref{tab:logloss} continued}}\\
\toprule
Stream & ARF100-N & ARF100-U & ARF-W & ORF & C $5\!\times\!20$ & C $10\!\times\!10$ \\
\midrule
\endhead
\bottomrule
\endfoot
Bank Marketing & \textemdash & \textemdash & 0.2868 & 0.2901 & 0.312 & 0.3573 \\
Covtype & 0.4060 & 0.4155 & 0.2845 & 0.3110 & 0.2481 & 0.3132 \\
EEG Eye State & 0.0824 & 0.0829 & 0.0716 & 0.0632 & 0.0351 & 0.0288 \\
Elec2 & 0.2826 & 0.2846 & 0.2065 & 0.2201 & 0.2177 & 0.2144 \\
Gas Sensor Drift & 0.5920 & 0.6193 & 0.4006 & 0.2718 & 0.3288 & 0.4174 \\
HTTP-KDD99 & 0.0000 & 0.0000 & 0.0000 & 0.0000 & 0.0000 & 0.0000 \\
Hotel Bookings & \textemdash & \textemdash & 0.3303 & 0.3887 & 0.2628 & 0.2472 \\
INSECTS abrupt & 0.7285 & 0.7355 & 0.6802 & 0.6797 & 0.7511 & 0.9441 \\
INSECTS gradual & 0.6650 & 0.6714 & 0.6056 & 0.6122 & 0.6677 & 0.8464 \\
INSECTS recurring & 0.6348 & 0.6393 & 0.5936 & 0.6100 & 0.6455 & 0.7944 \\
Image Segments & 0.7334 & 0.7595 & 0.5297 & 0.4595 & 0.4304 & 0.6188 \\
NOAA Weather & \textemdash & \textemdash & 0.4504 & 0.4513 & 0.4744 & 0.513 \\
Occupancy Detection & 0.0413 & 0.0417 & 0.0294 & 0.0255 & 0.0264 & 0.0282 \\
Phishing & 0.2900 & 0.2919 & 0.2715 & 0.2754 & 0.3460 & 0.4834 \\
Rialto & \textemdash & \textemdash & 0.6986 & 0.5736 & 0.4606 & 0.5473 \\
Room Occupancy & 0.0720 & 0.0723 & 0.0488 & 0.0311 & 0.1031 & 0.1285 \\
Spam & 0.2850 & 0.2891 & 0.1887 & 0.1967 & 0.1121 & 0.1122 \\
\end{longtable}
\endgroup

\subsection{Additional baselines}
\label{app:baselines}
Beyond the two ARF100 controls, we ran the streaming ensembles named in the
related work that have maintained implementations in River or CapyMOA:
Streaming Random Patches (SRP) \citep{gomes2019streaming} in both tasks,
OzaBoost \citep{oza2001online} and Online Smooth Boosting (OSB)
\citep{chen2012online} in classification, SOKNL \citep{sun2022soknl} in
regression, and a ten-tree ARF (ARF10) as a size control. SRP and ARF10 use
River 0.22 with 100 and 10 members, grace period 50, Poisson rate
$\lambda=6$, the forests' leaf rule (naive-Bayes-adaptive leaves in
classification, adaptive leaves in regression), and River's defaults
otherwise (for SRP's trees, the Hoeffding-tree default split confidence $10^{-7}$); OzaBoost is River's \texttt{AdaBoostClassifier} over 100 such
Hoeffding trees with its own example weights. OSB (MOA
\texttt{OnlineSmoothBoost}, 100 Hoeffding trees, $\gamma=0.1$) and SOKNL (100
trees, 60\% feature subspaces, ADWIN detectors, self-optimising $k$) run through CapyMOA
0.11 \citep{gomes2025capymoaefficientmachinelearning} on Java 21. Every run scored the same rows as Table~\ref{tab:main-datasets}
with seeds 1--3 on all 33 streams and had four CPU-hours. SRP and OzaBoost
did not finish Spam within that budget (fewer than 1,100 of its 9,324 rows;
DNF below). OSB returned non-finite votes from MOA at the same row for all
three seeds on 14 of the 17 classification streams, as early as the third
row; the cause was not traced and no workaround was applied, so these runs
count as failed and OSB has values on EEG Eye State, HTTP-KDD99, and Phishing
only. SGBT and SGBR are compared in Appendix~\ref{app:boosting}.

Tables~\ref{tab:baselines-brier}--\ref{tab:baselines-mae} give every
value, and Table~\ref{tab:baselines-pooled} pools the per-stream ratios over
the streams each baseline finished. ORF has lower half-Brier than ARF10, both
ARF100 controls, OzaBoost, and OSB on every stream they finished, with one tie
on HTTP-KDD99; SRP has lower half-Brier than ORF and ARF-W on Bank Marketing
and NOAA Weather. In regression, SRP has lower tail-robust MAE than ORF on Air
Quality CO, Gas Turbine, and Trump Approval, as do ARF10 and native ARF100 on
House8L and Online News; SOKNL never does. SRP's pooled regression ratio is
dominated by Metro, where its error is three orders of magnitude above the
other methods', so its median change is the more representative summary.
Error rate ranks differently from half-Brier: native ARF100 has lower
error than ORF on Bank Marketing, INSECTS gradual, INSECTS recurring, NOAA
Weather, and Phishing, as does OzaBoost on EEG Eye State, Occupancy Detection, and
Room Occupancy, although OzaBoost's half-Brier is higher on every stream (by a
factor of 3.1 in geometric mean), since its votes are poorly calibrated.

\begin{table}[htbp]
\centering\footnotesize
\setlength{\tabcolsep}{3.5pt}
\caption{\textbf{Pooled comparison with the additional baselines on all 33 streams.} Geometric means of per-stream ratios of three-seed mean losses, ORF or ARF-W over the baseline, over the streams the baseline finished; negative favors ORF or ARF-W. W/L/T counts streams where ORF (or ARF-W) is better, worse, or tied. HTTP-KDD99 has no error-rate ratio (every method has error zero).}
\label{tab:baselines-pooled}
\begin{tabular}{@{}llrrlrrlr@{}}
\toprule
Baseline & Metric & Streams & ORF & W/L/T & Median & ARF-W & W/L/T & Median \\
\midrule
\multicolumn{9}{@{}l}{\emph{Classification}}\\
ARF10 & Half-Brier & 17 & $-37.1\%$ & 16/0/1 & $-39.9\%$ & $-30.7\%$ & 16/0/1 & $-31.9\%$ \\
ARF10 & Error rate & 16 & $-42.2\%$ & 16/0/0 & $-43.1\%$ & $-32.9\%$ & 16/0/0 & $-32.0\%$ \\
ARF100-N & Half-Brier & 17 & $-32.8\%$ & 16/0/1 & $-34.0\%$ & $-25.9\%$ & 16/0/1 & $-24.8\%$ \\
ARF100-N & Error rate & 16 & $-35.2\%$ & 11/5/0 & $-28.6\%$ & $-24.7\%$ & 13/3/0 & $-20.3\%$ \\
ARF100-U & Half-Brier & 17 & $-34.0\%$ & 16/0/1 & $-34.4\%$ & $-27.1\%$ & 16/0/1 & $-30.9\%$ \\
ARF100-U & Error rate & 16 & $-35.9\%$ & 12/4/0 & $-29.9\%$ & $-25.6\%$ & 14/2/0 & $-21.2\%$ \\
SRP & Half-Brier & 16 & $-35.4\%$ & 13/2/1 & $-19.5\%$ & $-28.7\%$ & 13/2/1 & $-18.2\%$ \\
SRP & Error rate & 15 & $-40.3\%$ & 14/1/0 & $-18.6\%$ & $-30.4\%$ & 15/0/0 & $-20.9\%$ \\
OzaBoost & Half-Brier & 16 & $-68.1\%$ & 16/0/0 & $-60.9\%$ & $-64.7\%$ & 16/0/0 & $-58.5\%$ \\
OzaBoost & Error rate & 15 & $-47.0\%$ & 12/3/0 & $-43.2\%$ & $-38.1\%$ & 12/3/0 & $-38.3\%$ \\
OSB & Half-Brier & 3 & $-75.7\%$ & 3/0/0 & $-66.7\%$ & $-73.8\%$ & 3/0/0 & $-66.7\%$ \\
OSB & Error rate & 2 & $-72.9\%$ & 2/0/0 & $-50.6\%$ & $-69.5\%$ & 2/0/0 & $-50.3\%$ \\
\midrule
\multicolumn{9}{@{}l}{\emph{Regression}}\\
ARF10 & Tail-robust MAE & 16 & $-30.0\%$ & 14/2/0 & $-24.1\%$ & $-25.0\%$ & 14/2/0 & $-21.8\%$ \\
ARF100-N & Tail-robust MAE & 16 & $-26.3\%$ & 14/2/0 & $-20.8\%$ & $-21.1\%$ & 14/2/0 & $-17.8\%$ \\
ARF100-U & Tail-robust MAE & 16 & $-34.5\%$ & 16/0/0 & $-25.6\%$ & $-29.8\%$ & 16/0/0 & $-22.2\%$ \\
SRP & Tail-robust MAE & 16 & $-47.1\%$ & 13/3/0 & $-11.7\%$ & $-43.4\%$ & 11/5/0 & $-6.5\%$ \\
SOKNL & Tail-robust MAE & 16 & $-49.8\%$ & 16/0/0 & $-41.1\%$ & $-46.2\%$ & 15/1/0 & $-40.5\%$ \\
\bottomrule
\end{tabular}
\end{table}

\begin{table}[htbp]
\centering\scriptsize
\setlength{\tabcolsep}{2pt}
\caption{\textbf{Classification half-Brier with the additional baselines.} All 17 streams; means over seeds 1--3, lower is better, best in bold. DNF: the four CPU-hour limit was reached. Failed: MOA returned non-finite votes. OSB ignores the seed, so its three runs coincide.}
\label{tab:baselines-brier}
\begin{tabular}{@{}lrrrrrrrr@{}}
\toprule
Stream & ARF10 & ARF100-N & ARF100-U & SRP & OzaBoost & OSB & ARF-W & ORF \\
\midrule
Bank Marketing & 0.0843 & 0.08189 & 0.0819 & \textbf{0.08108} & 0.1828 & Failed & 0.08139 & 0.0815 \\
Covtype & 0.1103 & 0.103 & 0.1053 & 0.08452 & 0.1949 & Failed & \textbf{0.0714} & 0.07461 \\
EEG Eye State & 0.01779 & 0.017 & 0.01719 & 0.0183 & 0.04014 & 0.09328 & 0.007691 & \textbf{0.00609} \\
Elec2 & 0.08877 & 0.08083 & 0.08138 & 0.07898 & 0.1353 & Failed & 0.05504 & \textbf{0.05335} \\
Gas Sensor Drift & 0.1588 & 0.141 & 0.1475 & 0.2414 & 0.3456 & Failed & 0.08749 & \textbf{0.05221} \\
Hotel Bookings & 0.1265 & 0.1201 & 0.121 & 0.1225 & 0.1805 & Failed & 0.09053 & \textbf{0.06987} \\
HTTP-KDD99 & \textbf{$5.0\times10^{-6}$} & \textbf{$5.0\times10^{-6}$} & \textbf{$5.0\times10^{-6}$} & \textbf{$5.0\times10^{-6}$} & $6.7\times10^{-6}$ & $1.5\times10^{-5}$ & \textbf{$5.0\times10^{-6}$} & \textbf{$5.0\times10^{-6}$} \\
Image Segments & 0.1661 & 0.1561 & 0.162 & 0.2001 & 0.3637 & Failed & 0.1093 & \textbf{0.08884} \\
INSECTS abrupt & 0.1939 & 0.1853 & 0.1868 & 0.2015 & 0.3073 & Failed & \textbf{0.1759} & 0.1766 \\
INSECTS gradual & 0.1696 & 0.1636 & 0.1651 & 0.187 & 0.3083 & Failed & \textbf{0.1517} & 0.1534 \\
INSECTS recurring & 0.1666 & 0.1599 & 0.161 & 0.1848 & 0.3047 & Failed & \textbf{0.1523} & 0.1576 \\
NOAA Weather & 0.1514 & 0.1456 & 0.1457 & \textbf{0.1441} & 0.2173 & Failed & 0.1448 & 0.1452 \\
Occupancy Detection & 0.01082 & 0.009667 & 0.0097 & 0.007445 & 0.05216 & Failed & 0.006377 & \textbf{0.005877} \\
Phishing & 0.08231 & 0.07371 & 0.07418 & 0.07338 & 0.1669 & 0.1081 & \textbf{0.07077} & 0.07171 \\
Rialto & 0.2161 & 0.1957 & 0.2131 & 0.2621 & 0.4353 & Failed & 0.1472 & \textbf{0.1269} \\
Room Occupancy & 0.01379 & 0.01188 & 0.01208 & 0.01058 & 0.04986 & Failed & 0.004781 & \textbf{0.003843} \\
Spam & 0.08715 & 0.08515 & 0.08672 & DNF & DNF & Failed & 0.04686 & \textbf{0.04305} \\
\bottomrule
\end{tabular}
\end{table}

\begin{table}[htbp]
\centering\footnotesize
\setlength{\tabcolsep}{3pt}
\caption{\textbf{Classification accuracy in percent with the additional baselines.} Means over seeds 1--3 (OSB's three runs coincide); higher is better, best in bold.}
\label{tab:baselines-accuracy}
\begin{tabular}{@{}lrrrrrrrr@{}}
\toprule
Stream & ARF10 & ARF100-N & ARF100-U & SRP & OzaBoost & OSB & ARF-W & ORF \\
\midrule
Bank Marketing & 89.02 & 89.39 & 89.4 & 89.4 & 83.33 & Failed & \textbf{89.42} & 89.27 \\
Covtype & 85.78 & 87.78 & 87.7 & 89.27 & 81.83 & Failed & \textbf{90.91} & 90.79 \\
EEG Eye State & 97.75 & 97.77 & 97.77 & 97.66 & \textbf{99.51} & 90.73 & 99.03 & 99.25 \\
Elec2 & 88.58 & 90 & 89.96 & 90.52 & 92.05 & Failed & 93.01 & \textbf{93.26} \\
Gas Sensor Drift & 78.63 & 81.36 & 80.89 & 71.71 & 60.86 & Failed & 89.57 & \textbf{95.67} \\
Hotel Bookings & 82.65 & 84.28 & 84.16 & 83.45 & 81.17 & Failed & 88.39 & \textbf{91.58} \\
HTTP-KDD99 & \textbf{100} & \textbf{100} & \textbf{100} & \textbf{100} & \textbf{100} & \textbf{100} & \textbf{100} & \textbf{100} \\
Image Segments & 78.85 & 82.81 & 82.54 & 74.26 & 29.35 & Failed & 85.4 & \textbf{89.54} \\
INSECTS abrupt & 74.28 & 76.06 & 76.02 & 71.87 & 57.92 & Failed & 76.05 & \textbf{76.08} \\
INSECTS gradual & 77.27 & 78.67 & 78.53 & 73.73 & 56.63 & Failed & \textbf{79.18} & 78.56 \\
INSECTS recurring & 77.5 & 78.82 & 78.77 & 73.52 & 55.06 & Failed & \textbf{79.05} & 78.45 \\
NOAA Weather & 78.3 & 79.58 & 79.57 & 79.44 & 76.02 & Failed & \textbf{79.61} & 79.46 \\
Occupancy Detection & 98.66 & 98.76 & 98.76 & 99.15 & \textbf{99.46} & Failed & 99.22 & 99.27 \\
Phishing & 89.84 & \textbf{91.33} & 91.31 & 90.35 & 86.4 & 89.68 & 90.83 & 90.64 \\
Rialto & 74.69 & 83.47 & 81.97 & 60.78 & 32.87 & Failed & 81.42 & \textbf{86.82} \\
Room Occupancy & 98.31 & 98.53 & 98.54 & 98.9 & \textbf{99.57} & Failed & 99.42 & 99.52 \\
Spam & 88.67 & 88.72 & 88.5 & DNF & DNF & Failed & 94.71 & \textbf{95.13} \\
\bottomrule
\end{tabular}
\end{table}

\begin{table}[htbp]
\centering\footnotesize
\setlength{\tabcolsep}{3pt}
\caption{\textbf{Tail-robust regression MAE with the additional baselines.} All 16 streams; each run's largest 0.1\% of absolute errors excluded; means over seeds 1--3, lower is better, best in bold.}
\label{tab:baselines-mae}
\begin{tabular}{@{}lrrrrrrr@{}}
\toprule
Stream & ARF10 & ARF100-N & ARF100-U & SRP & SOKNL & ARF-W & ORF \\
\midrule
Abalone & 1.434 & 1.403 & 1.396 & 1.296 & 1.754 & 1.315 & \textbf{1.285} \\
Air Quality CO & 0.3942 & 0.3697 & 0.3825 & \textbf{0.2535} & 0.7901 & 0.3146 & 0.304 \\
Appliances Energy & 46.95 & 44.88 & 53.93 & 45.83 & 56.22 & 33.61 & \textbf{33.18} \\
Beijing PM$_{2.5}$ & 47.64 & 45.85 & 47.37 & 29.9 & 58.08 & 27.48 & \textbf{26.06} \\
Bike & 80.73 & 76.76 & 81.92 & 64.12 & 87.84 & 65.56 & \textbf{61.15} \\
Demand & 22.34 & 21.77 & 22.53 & 21.66 & 27.9 & 20.75 & \textbf{19.5} \\
Gas Turbine & 3.398 & 3.259 & 3.323 & \textbf{2.1} & 4.835 & 2.509 & 2.412 \\
House8L & 17{,}482 & \textbf{16{,}794} & 17{,}738 & 17{,}995 & 19{,}866 & 17{,}564 & 17{,}601 \\
Household Power & 0.3844 & 0.3598 & 0.4097 & 0.2553 & 0.3027 & 0.1592 & \textbf{0.1484} \\
Metro & 1{,}573 & 1{,}576 & 1{,}545 & 1{,}730{,}661 & 1{,}595 & 1{,}435 & \textbf{1{,}281} \\
NZEnergy & 2.148 & 2.005 & 2.988 & 1.844 & 2.89 & 1.035 & \textbf{0.7075} \\
Online News & 2{,}557 & \textbf{2{,}473} & 3{,}221 & 3{,}374 & 3{,}185 & 3{,}210 & 2{,}965 \\
Seoul Bike & 252.8 & 244.1 & 259.3 & 216.3 & 327.1 & 193.9 & \textbf{192.2} \\
Steel Energy & 3.909 & 3.411 & 4.821 & 4.594 & 17.17 & 2.683 & \textbf{2.506} \\
Tetouan Power & 1{,}815 & 1{,}626 & 2{,}091 & 2{,}122 & 4{,}633 & 992.8 & \textbf{991.4} \\
Trump Approval & 0.3174 & 0.3068 & 0.3157 & \textbf{0.1674} & 0.4272 & 0.2867 & 0.2642 \\
\bottomrule
\end{tabular}
\end{table}

\FloatBarrier

\subsection{Ablation details}
\label{app:ablation}
Table~\ref{tab:ablation-main} reports the main component comparisons over all
33 datasets. Renewal without challengers removes challengers, tests, and retention checks;
no deadline retention permits certification but always renews at the deadline.
Uniform vote on ORF trees reuses ORF's physical trees and lifecycle, unlike ARF100-U.
Random deadline retention uses ORF's observed rates as retention probabilities
(Appendix~\ref{app:forest-algorithms}), without preserving the realized counts,
timing, or identities of retained trees. These comparisons isolate the
documented changes within ORF; the comparison of renewal without challengers with ARF-W also
changes tree randomness.
\begin{table}[!htbp]
\centering
\caption{\textbf{Key ablations, pooled over all 33 real-world streams.}
Geometric-mean loss ratios (\(<1\) favors numerator) over the 17 classification (C) and 16 regression (R) streams, reconstructed from rounded summaries.}
\label{tab:ablation-main}
\footnotesize
\setlength{\tabcolsep}{5pt}
\renewcommand{\arraystretch}{1.0}
\begin{tabular}{@{}lrr@{}}
\toprule
Comparison & C & R\\
\midrule
Renewal without challengers / ARF-W & 0.924 & 0.943\\
No deadline retention / renewal without challengers (promotion) & 0.993 & 0.995\\
ORF / no deadline retention (retention checks) & 0.988 & 0.995\\
ORF / random deadline retention (retention evidence) & 0.995 & 0.996\\
Uniform vote on ORF trees / ORF & 1.532 & 1.471\\
\bottomrule
\end{tabular}
\end{table}

Table~\ref{tab:ablation-extra} gives the optimizer comparison and the interaction
between weighting and lifecycle. Writing $O,W,A,U$ for ORF, ARF-W, ARF100-U,
and uniform aggregation of ORF's trees, the interaction ratio is the geometric
mean of $\bar L_d^O\bar L_d^A/(\bar L_d^W\bar L_d^U)$.
Its value below one indicates that the lifecycle comparison is more favorable
under MDW than under uniform aggregation. This does not establish
that geometric spacing is optimal or that every replacement improves future loss.
\begin{table}[!htbp]
\centering
\caption{\textbf{Optimizer comparison and lifecycle--weighter interaction.}
Geometric-mean loss ratios over all 17 classification (C) and 16 regression
(R) datasets; below one favors the numerator. C uses half-Brier and R uses
tail-robust MAE. Except for ORF/ARF-W, computed directly from the primary
means, ratios are approximately reconstructed from rounded summaries.
The interaction is defined in the text.}
\label{tab:ablation-extra}
\small
\setlength{\tabcolsep}{5pt}
\renewcommand{\arraystretch}{1.08}
\begin{tabular}{@{}lrr@{}}
\toprule
Comparison & C & R\\
\midrule
ORF (ADER variant) / ORF (MDW) & 1.002 & 1.006\\
ORF (alternative DR update) / ORF (MDW) & 1.116 & 1.050\\
ORF (MDW) / ARF-W (MDW) & 0.906 & 0.934\\
Uniform vote on ORF trees / ARF100-U & 1.012 & 0.963\\
Lifecycle--weighter interaction & 0.895 & 0.969\\
\bottomrule
\end{tabular}
\end{table}

The ADER variant and MDW have similar aggregate primary losses. The ADER variant
and alternative DR update rows compare the documented implementations, not constants
in their theoretical regret bounds. Pooled ablation ratios reconstructed from
rounded summaries may differ in their last digit from unrounded run-level
aggregates.

\FloatBarrier
\subsection{Longer streams and cost}
\label{sec:synth_drift}
Table~\ref{tab:long} checks longer horizons. ORF still trails ARF-W on full
Covtype; HTTP's large relative reduction is a small absolute change.
NZEnergy's tail-robust MAE ratio moves from 0.684 to 0.736 at 200,000 scored
rows. Prefix rankings and gains therefore need not persist at longer horizons.
The NZEnergy evaluation does not cover the full source stream.
\begingroup
\small
\setlength{\tabcolsep}{3.5pt}
\renewcommand{\arraystretch}{1.1}
\begin{longtable}{@{}lrrrrrr@{}}
\caption{Long-stream sensitivity. Loss and CPU ratios are ORF/ARF-W; losses are half-Brier or tail-robust MAE. Covtype, HTTP, and Demand use full scored streams; NZEnergy stops at 200,000 scored rows. Memory entries are the worst-seed process peaks; host load varied.}\label{tab:long}\\
\toprule
Stream & Scored rows & Prefix & Long & CPU & ORF peak & ARF-W peak \\
\midrule
\endfirsthead
\multicolumn{7}{l}{\textit{Table \ref{tab:long} continued}}\\
\toprule
Stream & Scored rows & Prefix & Long & CPU & ORF peak & ARF-W peak \\
\midrule
\endhead
\bottomrule
\endfoot
Covtype & 581,012 & 1.045 & 1.018 & 2.76$\times$ & 6.7 GB & 1.4 GB \\
HTTP-KDD99 & 567,498 & 1.000 & 0.352 & 1.72$\times$ & 0.3 GB & 0.3 GB \\
Demand & 149,650 & 0.940 & 0.884 & 1.31$\times$ & 3.0 GB & 0.9 GB \\
NZEnergy & 200,000 & 0.684 & 0.736 & 1.07$\times$ & 2.3 GB & 2.4 GB \\
\end{longtable}
\endgroup

\paragraph{Resource comparison under the same load.}
The resource study reruns the saved configurations of seven methods on all 33
streams, with their catalog horizons and seeds 1--3, in two campaigns of the
same protocol: a fixed-seed shuffled queue ran 16 jobs concurrently on the
64-core host, without unrelated jobs, and every rerun reproduced the saved
forecasts row for row. The second campaign (25 streams) admitted a job only
when the predicted peak memory of the running jobs stayed within 100\,GB, so
42 of its stream--method cells include a run with fewer than 12 concurrent
neighbours; they are marked in Table~\ref{tab:controlled-cost-streams} and
not excluded. A reference ARF-W run repeated seven times across both
campaigns kept its CPU time within 2.2\%; its elapsed time varied by 16\%
once, from launcher overhead in the final repetition.
Table~\ref{tab:controlled-cost} summarizes task-level ratios;
Table~\ref{tab:controlled-cost-streams} gives every stream.
\begin{table}[tbp]
\centering\small
\caption{Resource comparison under the same load on every stream. Ratios of three-seed
mean measurements use ARF-W as denominator; memory is peak process memory. The last
column names the ratios whose numerator or ARF-W runs include one admitted with fewer
than 12 concurrent neighbours under the memory rule of the second campaign
(N: ARF100-N, O: ORF, C: SGBT/SGBR + correction).}
\label{tab:controlled-cost-streams}
\setlength{\tabcolsep}{4pt}
\begin{tabular}{@{}lrrrrrrl@{}}
\toprule
& \multicolumn{2}{c}{ARF100-N / ARF-W} & \multicolumn{2}{c}{ORF / ARF-W} & \multicolumn{2}{c}{\shortstack{SGBT/SGBR + correction\\ \(5\times20\) / ARF-W}} & \\
\cmidrule(lr){2-3}\cmidrule(lr){4-5}\cmidrule(lr){6-7}
Stream & CPU & Memory & CPU & Memory & CPU & Memory & Lighter load\\
\midrule
\multicolumn{8}{@{}l}{\textit{Classification}}\\
Bank Marketing & 0.82 & 0.91 & 1.39 & 2.15 & 0.16 & 1.59 & \\
Covtype & 0.81 & 0.82 & 1.42 & 2.62 & 3.23 & 40.27 & O, C\\
EEG Eye State & 0.68 & 1.16 & 1.91 & 2.57 & 0.38 & 6.73 & \\
Elec2 & 0.81 & 1.03 & 1.37 & 2.21 & 0.16 & 2.56 & N, O, C\\
Gas Sensor Drift & 0.94 & 0.80 & 1.07 & 2.13 & 12.69 & 72.21 & O, C\\
Hotel Bookings & 0.89 & 0.87 & 1.83 & 3.84 & 0.12 & 0.65 & \\
HTTP-KDD99 & 0.59 & 1.15 & 1.78 & 1.00 & 0.30 & 4.99 & \\
Image Segments & 0.94 & 1.22 & 1.08 & 1.11 & 1.81 & 15.50 & N, O, C\\
INSECTS abrupt & 0.89 & 0.86 & 1.31 & 2.81 & 5.01 & 35.13 & O\\
INSECTS gradual & 0.90 & 0.98 & 1.31 & 2.16 & 4.43 & 28.17 & \\
INSECTS recurring & 0.87 & 0.79 & 1.38 & 3.44 & 5.39 & 36.69 & N, O, C\\
NOAA Weather & 0.86 & 0.99 & 0.94 & 0.73 & 0.16 & 1.55 & \\
Occupancy Detection & 0.72 & 1.17 & 1.46 & 1.25 & 0.27 & 6.44 & \\
Phishing & 0.81 & 1.20 & 1.22 & 0.99 & 0.60 & 3.98 & O\\
Rialto & 0.89 & 0.65 & 1.52 & 9.13 & 3.89 & 33.01 & \\
Room Occupancy & 0.71 & 1.19 & 1.52 & 1.15 & 1.15 & 9.07 & N\\
Spam & 0.95 & 0.07 & 1.01 & 1.09 & 1.80 & 6.93 & N, O, C\\
\midrule
\multicolumn{8}{@{}l}{\textit{Regression}}\\
Abalone & 1.60 & 1.21 & 1.42 & 1.17 & 0.37 & 4.55 & N, O, C\\
Air Quality CO & 1.46 & 1.15 & 1.46 & 1.35 & 0.27 & 4.51 & N, O, C\\
Appliances Energy & 1.67 & 1.06 & 1.18 & 1.60 & 0.19 & 5.28 & N\\
Beijing PM2.5 & 1.50 & 1.01 & 1.99 & 3.87 & 0.16 & 3.88 & C\\
Bike & 1.28 & 1.11 & 1.53 & 1.81 & 0.17 & 3.34 & \\
Demand & 1.20 & 1.00 & 1.16 & 1.73 & 0.06 & 1.17 & \\
Gas Turbine & 1.62 & 0.90 & 1.81 & 2.96 & 0.22 & 5.60 & \\
House8L & 1.18 & 1.04 & 1.14 & 0.76 & 0.13 & 1.34 & \\
Household Power & 1.35 & 0.67 & 2.73 & 4.95 & 0.16 & 2.33 & \\
Metro & 1.21 & 1.04 & 1.23 & 1.06 & 0.13 & 1.92 & N, O, C\\
NZEnergy & 1.26 & 1.06 & 1.17 & 1.12 & 0.08 & 1.97 & N\\
Online News & 1.29 & 0.97 & 0.81 & 0.56 & 0.16 & 1.26 & \\
Seoul Bike & 1.38 & 1.14 & 1.35 & 1.49 & 0.20 & 4.10 & \\
Steel Energy & 1.30 & 0.93 & 1.34 & 1.51 & 0.18 & 3.18 & \\
Tetouan Power & 1.47 & 1.03 & 1.80 & 2.99 & 0.18 & 4.07 & N, O, C\\
Trump Approval & 1.26 & 1.26 & 1.29 & 1.00 & 1.80 & 4.97 & O\\
\bottomrule
\end{tabular}
\end{table}

Multiclass streams are costly for boosting because SGBT trains one committee
per class: on Gas Sensor Drift (six classes) SGBT + correction ($5\times20$) uses 3321 CPU
seconds and 22.6\,GB, versus 262 seconds and 0.31\,GB for ARF-W and 280 seconds
and 0.67\,GB for ORF. Native boosting was not timed separately, so the cost of
SGBT/SGBR + correction includes both learner and head. Long-stream timings used
varying host loads. These are implementation-level measurements, including the
optimized regression splitter used by ARF-W/ORF, rather than equal-compute comparisons.

\subsection{Boosting protocol and per-dataset comparisons}
\label{app:boosting}
\paragraph{Learner and correction.}
SGBT/SGBR uses MOA FIMT-DD trees with grace period 50, confidence 0.01, the
\texttt{-e} option, 75\% of features, and OzaBag within each stage.
The learning rate is 0.1 for classification and 1 for regression.
Binary classification and regression use one committee; multiclass classification
uses one per class. Boosting tree counts are per committee.

Algorithms~\ref{alg:boost-advice} and~\ref{alg:boost-head} specify the native
anchors, tree features, warm-up/pilot, ADER update, and causal guard.
The classification head uses log loss on $[-2,2]^d$ with pilot $G$-factor 4.
The regression head uses candidate half-squared loss on $[-0.5,0.5]^d$ with
$G$-factor 1, while evaluation uses the guarded forecast. Warm-up and pilot
expose native forecasts and remain in the scores. The guard uses cap multiple 4,
moment window 500, scale window 2000, and ridge fraction 0.1.
Native boosters and their + correction variants share trained trees; their comparison measures the complete head change,
including the regression guard.

\paragraph{Pooled comparisons across shapes.}
Table~\ref{tab:sgbt-main} pools both 100-tree shapes over all 33 datasets;
Table~\ref{tab:boost100} gives every real-world dataset and
Table~\ref{tab:logloss} the corresponding classification log losses.
At both 100-tree shapes the correction improves
native aggregate loss; both forests have lower aggregate classification
half-Brier than SGBT + correction, while both SGBR + correction configurations have
lower aggregate tail-robust MAE than ARF-W and ORF. Classification rankings
also depend on the metric (Table~\ref{tab:logloss}). Since the methods also differ in tree implementations,
categorical encodings, and numbers of multiclass committees, the loss
comparisons do not establish an equal-compute ranking of the model families.
\begin{table}[!htbp]
\centering
\caption{\textbf{SGBT/SGBR + correction with 100 trees per committee.}
Geometric means over 17 classification (half-Brier) and 16 regression (tail-robust MAE) datasets of three-seed mean-loss ratios; below one favors the numerator. C denotes SGBT/SGBR + correction.}
\label{tab:sgbt-main}
\small
\setlength{\tabcolsep}{4pt}
\begin{tabular}{@{}llrrr@{}}
\toprule
Task & Stages $\times$ trees & C/native & ARF-W/C & ORF/C\\
\midrule
Classification & $5\times20$  & 0.703 & 0.966 & 0.876\\
Classification & $10\times10$ & 0.689 & 0.964 & 0.874\\
Regression     & $5\times20$  & 0.889 & 1.153 & 1.076\\
Regression     & $10\times10$ & 0.929 & 1.158 & 1.081\\
\bottomrule
\end{tabular}
\end{table}
\FloatBarrier
\begingroup
\small
\setlength{\tabcolsep}{3.5pt}
\renewcommand{\arraystretch}{1.08}
\begin{longtable}{@{}lrrrrrr@{}}
\caption{Boosting with 100 trees per committee on all 33 streams. N: native SGBT/SGBR; C: SGBT/SGBR + correction, including the regression guard. Entries are means over seeds 1--3; lower is better. Regression uses tail-robust MAE in original target units.}\label{tab:boost100}\\
\toprule
Stream & N $5\!\times\!20$ & C $5\!\times\!20$ & N $10\!\times\!10$ & C $10\!\times\!10$ & ARF-W & ORF \\
\midrule
\endfirsthead
\multicolumn{7}{l}{\textit{Table \ref{tab:boost100} continued}}\\
\toprule
Stream & N $5\!\times\!20$ & C $5\!\times\!20$ & N $10\!\times\!10$ & C $10\!\times\!10$ & ARF-W & ORF \\
\midrule
\endhead
\bottomrule
\endfoot
\multicolumn{7}{l}{\textbf{Classification (half-Brier)}} \\
Bank Marketing & 0.09066 & 0.08705 & 0.09524 & 0.09738 & 0.08139 & 0.0815 \\
Covtype & 0.09146 & 0.06252 & 0.09571 & 0.06692 & 0.0714 & 0.07461 \\
EEG Eye State & 0.04087 & 0.00615 & 0.03845 & 0.004212 & 0.007691 & 0.00609 \\
Elec2 & 0.1066 & 0.06187 & 0.1122 & 0.05834 & 0.05504 & 0.05335 \\
Gas Sensor Drift & 0.1104 & 0.0747 & 0.1128 & 0.08009 & 0.08749 & 0.05221 \\
HTTP-KDD99 & $5.0\!\times\!10^{-6}$ & $5.0\!\times\!10^{-6}$ & $5.0\!\times\!10^{-6}$ & $5.0\!\times\!10^{-6}$ & $5.0\!\times\!10^{-6}$ & $5.0\!\times\!10^{-6}$ \\
Hotel Bookings & 0.1203 & 0.07769 & 0.1268 & 0.07117 & 0.09053 & 0.06987 \\
INSECTS abrupt & 0.212 & 0.1885 & 0.2267 & 0.2111 & 0.1759 & 0.1766 \\
INSECTS gradual & 0.1893 & 0.1651 & 0.2035 & 0.1836 & 0.1517 & 0.1534 \\
INSECTS recurring & 0.1887 & 0.1635 & 0.2017 & 0.1825 & 0.1523 & 0.1576 \\
Image Segments & 0.1008 & 0.09783 & 0.1099 & 0.1086 & 0.1093 & 0.08884 \\
NOAA Weather & 0.1706 & 0.1521 & 0.1852 & 0.1592 & 0.1448 & 0.1452 \\
Occupancy Detection & 0.01074 & 0.005913 & 0.009547 & 0.005595 & 0.006377 & 0.005877 \\
Phishing & 0.09379 & 0.09254 & 0.1048 & 0.1021 & 0.07077 & 0.07171 \\
Rialto & 0.1194 & 0.1062 & 0.1216 & 0.1142 & 0.1472 & 0.1269 \\
Room Occupancy & 0.03635 & 0.02237 & 0.03208 & 0.01987 & 0.004781 & 0.003843 \\
Spam & 0.04927 & 0.02818 & 0.04688 & 0.0241 & 0.04686 & 0.04305 \\
\midrule
\multicolumn{7}{l}{\textbf{Regression (tail-robust MAE)}} \\
Abalone & 1.461 & 1.44 & 1.38 & 1.369 & 1.315 & 1.285 \\
Air Quality CO & 0.3544 & 0.3279 & 0.3396 & 0.3203 & 0.3146 & 0.304 \\
Appliances Energy & 38.07 & 37.16 & 36.63 & 35.41 & 33.61 & 33.18 \\
Beijing PM$_{2.5}$ & 27.04 & 24.06 & 24.41 & 22.65 & 27.48 & 26.06 \\
Bike & 31.25 & 28.21 & 31.57 & 29.89 & 65.56 & 61.15 \\
Demand & 17.78 & 17.39 & 18.09 & 17.69 & 20.75 & 19.5 \\
Gas Turbine & 2.337 & 2.062 & 2.235 & 2.089 & 2.509 & 2.412 \\
House8L & 17,258 & 17,263 & 18,383 & 18,372 & 17,564 & 17,601 \\
Household Power & 0.2189 & 0.1945 & 0.217 & 0.2052 & 0.1592 & 0.1484 \\
Metro & 1,379 & 1,150 & 1,314 & 1,114 & 1,435 & 1,281 \\
NZEnergy & 1.883 & 1.188 & 1.389 & 1.076 & 1.035 & 0.7075 \\
Online News & 3,038 & 2,848 & 3,544 & 3,097 & 3,210 & 2,965 \\
Seoul Bike & 160.5 & 140.4 & 151.7 & 139.3 & 193.9 & 192.2 \\
Steel Energy & 2.064 & 1.988 & 2.109 & 2.093 & 2.683 & 2.506 \\
Tetouan Power & 896 & 705.3 & 854.7 & 766 & 992.8 & 991.4 \\
Trump Approval & 0.2862 & 0.2412 & 0.2143 & 0.2036 & 0.2867 & 0.2642 \\
\end{longtable}
\endgroup

\FloatBarrier

\subsection{Uncertainty and theoretical scope}
\label{sec:limitations}
Results use three model seeds on the same stream order. Sample SDs describe
seed variation, not confidence intervals for paired method differences.
The three INSECTS streams share a source and are counted separately, so datasets are not independent replicates.

Source order is preserved except that Hotel Bookings is sorted by arrival date
and Gas Sensor Drift is permuted by a fixed label-blind hash within each of its
ten batches. Chronological order is not established for Covtype (not temporal),
Elec2, Image Segments, Phishing, Abalone, House8L, Metro, NOAA Weather or Rialto,
and the Spam vocabulary may have been built from the whole corpus. Their results measure prequential
prediction in the source order. Table~\ref{tab:datasets} records the sources.

The forest dynamic-regret bound concerns bounded individual-tree losses. Its
convexity transfer to prediction loss applies to losses such as half-Brier.
Regression feedback is bounded but nonconvex after capping, so the
tail-robust MAE comparisons are empirical. For boosting, the convex
objectives are classification log loss and unguarded regression half-squared
loss. Appendix~\ref{app:boosting-theory} accounts for gradient clipping; its
candidate-loss bound does not cover the extra regression guard or imply a
trimmed-MAE guarantee.

\section{Conceptual comparison of streaming ensemble components}
\label{app:components}
Table~\ref{tab:baseline-comparison} summarizes the modular distinction used in Sections~3--5.
It compares mechanisms, not prediction quality or computation. Rows describe the
implementations evaluated here (Appendices~\ref{app:forest-algorithms},
\ref{app:boost-algorithms}, and~\ref{app:baselines}), except AXGB
\citep{montiel2020adaptive}, which is included only as a literature comparison.
Prediction weights are distinguished from the example weights used during training.
\begin{table}[!tb]
\centering\footnotesize
\caption{\textbf{Base learning, prediction weighting, and pool adaptation.}
C and R denote classification and regression; online training processes individual
examples. The trigger column concerns pool changes, not weight updates.}
\label{tab:baseline-comparison}
\setlength{\tabcolsep}{2pt}
\renewcommand{\arraystretch}{1.08}
\begin{tabular}{@{}>{\raggedright\arraybackslash}p{0.13\linewidth}
>{\raggedright\arraybackslash}p{0.135\linewidth}
>{\raggedright\arraybackslash}p{0.145\linewidth}
>{\raggedright\arraybackslash}p{0.19\linewidth}
>{\raggedright\arraybackslash}p{0.15\linewidth}
>{\raggedright\arraybackslash}p{\dimexpr0.25\linewidth-20pt\relax}@{}}
\toprule
Method & (0) Base model & (1) Training & (2) Aggregation / weight update & (3) Adaptation trigger & (4) Pool management\\
\midrule
\multicolumn{6}{@{}l}{\textit{Forest methods}}\\[2pt]
ARF100-N / ARF10 (C/R) & Hoeffding trees & Online bagging; random split features & Accuracy-weighted vote (C); median (R) & ADWIN warnings and drift & Train background trees; replace or reset on drift\\[3pt]
ARF-W (C/R) & Hoeffding trees & Same as ARF & MDW tree weights & Same as ARF & Same as ARF\\[3pt]
\textbf{ORF} (C/R) & Hoeffding trees & Online bagging; random split features & MDW tree weights; availability mask & Geometric schedule and paired betting tests & Permanent and dynamic slots; challengers; promote, retain, or renew\\[3pt]
SRP (C/R) & Hoeffding trees & Online bagging; random feature subspaces & Accuracy-weighted vote (C); uniform mean (R) & ADWIN warnings and drift & Train background trees; replace or reset on drift\\[3pt]
SOKNL (R) & FIMT-DD trees; leaf centroids & Online bagging; random feature subspaces & Nearest-leaf mean; self-optimising $k$ & ADWIN; internal tree drift tests & Background-tree replacement; internal subtree adaptation\\
\midrule
\multicolumn{6}{@{}l}{\textit{Boosting methods}}\\[2pt]
OzaBoost (C) & Hoeffding trees & Online boosting; error-based resampling & Vote coefficients from cumulative weighted errors & No explicit drift trigger & Fixed ensemble\\[3pt]
OSB (C) & Hoeffding trees & Online boosting; smooth example weights & Uniform vote (MOA version) & No explicit drift trigger & Fixed ensemble\\[3pt]
SGBT/SGBR (C/R) & FIMT-DD trees & Online gradient boosting; bagging within stages & Sum of stage means; no meta-weight update & Internal tree drift tests & Fixed stages; alternate-subtree replacement\\[3pt]
SGBT/SGBR\newline + correction (C/R) & Same native trees & Same native training & Native score + box-constrained ADER correction; regression guard & Native tree drift tests & Native lifecycle unchanged\\
\midrule
\multicolumn{6}{@{}l}{\textit{Literature comparison (not evaluated here)}}\\[2pt]
AXGB (C) & XGBoost trees & Mini-batches; growing, capped windows & Additive boosted scores & Window completion; ADWIN in drift-aware variant & Push or replace trees; drift-aware variant resets window size\\
\bottomrule
\end{tabular}
\end{table}
Background and challenger trees add physical trees beyond the prediction slots.
ARF100-U uses arithmetic means with the same ARF lifecycle; ARF10 uses ten trees.
ARF-W and ORF retain slot-weight history across replacements.
The boosting correction updates per-tree coefficients in an additive box, whereas
MDW assigns nonnegative tree weights. Native ARF regression uses a median, so
this comparison does not assume that every method uses the same convex aggregation.

\section{Adaptation on synthetic regression streams}
\label{app:synthetic-drift}
\begin{figure}[!tb]
\centering
\includegraphics[width=\linewidth]{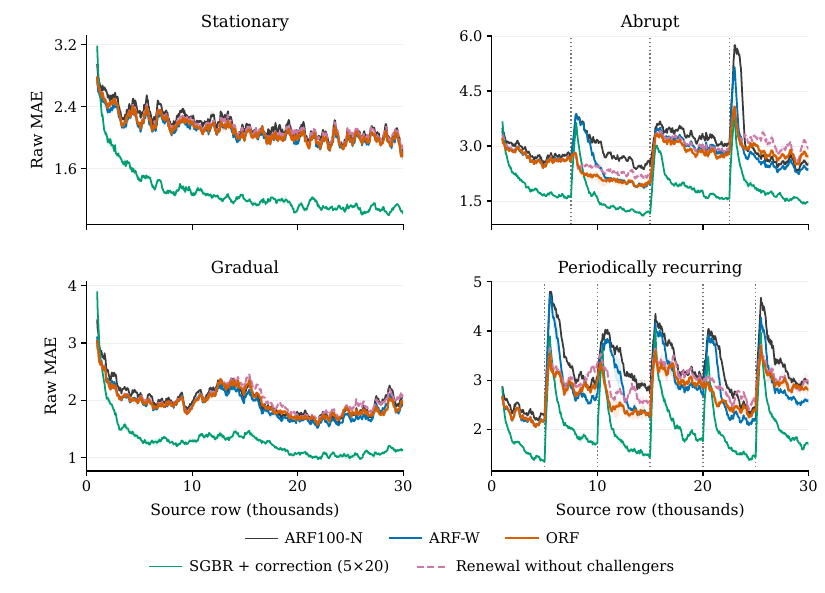}
\caption{\textbf{Regression under controlled changes.} Lines average model seeds;
bands show their range. Dotted lines mark abrupt or recurring regime changes;
the gradual stream changes continuously. The source observation index includes
the unscored calibration prefix.}
\label{fig:synthetic-regression}
\end{figure}

We examine prequential loss on four synthetic regression streams: stationary,
abrupt, gradual, and periodically recurring changes. Each stream has 30,000
observations, 16 features, and a continuous target. Abrupt streams switch among
four regimes every 7,500 observations; recurring streams alternate between two
regimes every 5,000. Gradual streams continuously interpolate regime parameters,
from the first regime to the second over the first half and then to the third
over the second half. The methods use the configurations in
Appendices~\ref{app:protocol} and~\ref{app:boosting}; boosting has five stages
of 20 trees per committee. Figure~\ref{fig:synthetic-regression} shows
500-observation trailing mean raw MAE after the 500-observation calibration prefix.
Each scenario uses one fixed data stream, with model seeds 1--3 for the three
forests and 1--2 for boosting and renewal without challengers. Bands show seed
ranges, not confidence intervals or variation across independently generated streams.

\paragraph{Post-change loss and whole-stream performance.}
ORF has smaller immediate loss spikes than ARF100-N and ARF-W after abrupt
and recurring changes. Averaged over all change points and three model seeds,
its MAE during the first 1,000 observations after each change is 17.5\% lower
than ARF-W on the abrupt stream and 20.3\% lower on the recurring stream.
The corresponding whole-stream reductions are 2.7\% and 4.2\%.
Under gradual change, the forest curves remain close and ARF-W has lower
whole-stream MAE than ORF.

\paragraph{Renewal and boosting.}
Renewal without challengers already exhibits much of the reduction in
post-change spikes. On matched seeds 1--2, the full ORF lifecycle further
reduces whole-stream MAE by 5.2\% on the abrupt stream and 4.9\% on the
recurring stream. SGBR + correction has lower whole-stream MAE than all three
forests on all four streams, despite pronounced post-change spikes. These
controlled examples illustrate reduced transient loss after abrupt and recurring
changes, rather than a uniform advantage across drift types or a guarantee
on recovery time.
\FloatBarrier

\clearpage
\paragraph{Data-generating process.}
Index observations by $t=0,\ldots,29{,}999$, and features by $j=1,\ldots,16$.
Independently over time, draw $z_t\sim\mathcal N(0,I_{16})$ and
$u_t,\epsilon_t\sim\mathcal N(0,1)$, with independent parameter, feature, and
noise generators. Features are
\[
 x_t=\sqrt{0.7}\,z_t+\sqrt{0.3}\,u_t\mathbf1.
\]
Each feature has variance one and distinct features have correlation $0.3$.
Their distribution is stationary; the changes affect the conditional response
mean. For regimes $r=0,\ldots,3$ and score channels $k=0,\ldots,3$, draw
$g_{rk}\sim\mathcal N(0,I_{16})$ and $b_{rk}\sim\mathcal N(0,0.3^2)$
independently and set $w_{rk}=g_{rk}/\|g_{rk}\|_2$. Regression uses channels
zero and one to define
\[
 f_r(x)=3.6(w_{r0}-w_{r1})^\top x+2(b_{r0}-b_{r1})
       +\sin(x_1x_2)-\sin(x_1x_2+1).
\]
The response is
\[
 y_t=\mu_t(x_t)+0.46(1+0.3|x_{t,1}|)\epsilon_t.
\]
The stationary, abrupt, and recurring streams use
$\mu_t=f_0$, $\mu_t=f_{\lfloor t/7500\rfloor}$, and
$\mu_t=f_{\lfloor t/5000\rfloor\bmod2}$, respectively. For gradual change,
\[
 \mu_t=
 \begin{cases}
 (1-t/15000)f_0+(t/15000)f_1,&0\le t<15000,\\
 (1-\lambda_t)f_1+\lambda_t f_2,&15000\le t<30000,
 \end{cases}
 \qquad \lambda_t=(t-15000)/15000.
\]
This linearly interpolates the endpoint weights and biases without
renormalizing them. The last observed index is $29{,}999$; the hypothetical
endpoint at $30{,}000$ is $f_2$.

\paragraph{Generator seeds and draw order.}
The data seed is 52917 for every model seed. For each scenario name
\texttt{stationary}, \texttt{abrupt4}, \texttt{gradual}, or \texttt{recurring},
form a salt by interpreting the first eight hexadecimal digits of SHA-256 of
\texttt{long\_} followed by that name as an integer. NumPy's
\texttt{SeedSequence([52917, salt]).spawn(3)} initializes three
\texttt{default\_rng} generators, in order for parameters, features, and noise.
The parameter generator first draws a standard-normal array of shape
$(4,4,16)$, normalizes each length-16 vector, and then draws the bias array of
shape $(4,4)$ with standard deviation $0.3$. These shapes include the two
channels unused by regression. At each observation the feature generator
draws the 16 coordinates of $z_t$ and then the scalar $u_t$; the noise generator
draws one $\epsilon_t$. Scenario salts give different parameter, feature, and
noise realizations across scenarios, while all methods and model seeds within
one scenario share the same stream. The first 500 observations fit the frozen
calibration transforms only, leaving 29,500 scored observations.

\paragraph{Stationary examples.}
We add a low-noise linear stream with 6,000 observations:
$x_t\sim\mathcal N(0,I_8)$ and $y_t=4w^\top x_t+0.12\epsilon_t$, where
$\epsilon_t\sim\mathcal N(0,1)$ is independent and $w=g/\|g\|_2$ for a
single draw $g\sim\mathcal N(0,I_8)$ fixed throughout the stream.
NumPy's \texttt{SeedSequence([61907,\allowbreak497600190,\allowbreak3455138654]).\allowbreak spawn(3)}
initializes independent \texttt{default\_rng} generators for parameters,
features, and noise. The first normalized row of a $(2,8)$ standard-normal
draw gives $w$; the latter generators draw eight feature coordinates and one
noise value per observation. The calibration prefix and forest settings are
unchanged, with 5,500 scored observations and model seeds 1--3.

\begin{table}[!tb]
\centering
\caption{\textbf{Two stationary regression examples.} Whole-stream raw MAE,
mean $\pm$ sample SD over model seeds 1--3. Each row uses one fixed data stream;
lower is better.}
\label{tab:synthetic-stationary}
\small
\begin{tabular}{@{}lrrr@{}}
\toprule
Stream & ARF100-N & ARF-W & ORF\\
\midrule
Low-noise linear & $\mathbf{0.1183}\pm0.0009$ & $0.1652\pm0.0043$ & $0.1593\pm0.0011$\\
Nonlinear (Figure~\ref{fig:synthetic-regression}) & $2.1835\pm0.0100$ & $\mathbf{2.0879}\pm0.0197$ & $2.1056\pm0.0124$\\
\bottomrule
\end{tabular}
\end{table}

Native ARF100 outperforms both proposed methods on the low-noise linear
example, whereas both improve on native ARF100 on the stationary nonlinear
stream in Figure~\ref{fig:synthetic-regression}. Intuitively, under stationarity,
ARF and ARF-W may maintain a more stable tree pool because replacement requires
a drift alarm, whereas ORF's dynamic slots also undergo scheduled renewal.

\clearpage
\section*{NeurIPS Paper Checklist}

\begin{enumerate}

\Needspace{11\baselineskip}%
\item {\bf Claims}
    \item[] Question: Do the main claims made in the abstract and introduction accurately reflect the paper's contributions and scope?
    \item[] Answer: \answerYes{}
    \item[] Justification: The claims about adaptive weighting and scheduled renewal are supported by the theoretical guarantees in Sections~4--6 and the evaluations in Sections~7--8.

\Needspace{10\baselineskip}%
\item {\bf Limitations}
    \item[] Question: Does the paper discuss the limitations of the work performed by the authors?
    \item[] Answer: \answerYes{}
    \item[] Justification: Theoretical assumptions, empirical uncertainty, and computational tradeoffs are discussed in Section~\ref{sec:theory} and Appendices~\ref{sec:limitations} and~\ref{sec:synth_drift}.

\Needspace{10\baselineskip}%
\item {\bf Theory assumptions and proofs}
    \item[] Question: For each theoretical result, does the paper provide the full set of assumptions and a complete (and correct) proof?
    \item[] Answer: \answerYes{}
    \item[] Justification: Assumptions accompany the theoretical statements; proofs and references to the underlying results are provided in Appendices~\ref{sec:setup}--\ref{app:boosting-theory}.

    \Needspace{11\baselineskip}%
    \item {\bf Experimental result reproducibility}
    \item[] Question: Does the paper fully disclose all the information needed to reproduce the main experimental results of the paper to the extent that it affects the main claims and/or conclusions of the paper (regardless of whether the code and data are provided or not)?
    \item[] Answer: \answerYes{}
    \item[] Justification: Appendices~\ref{app:forest-algorithms}, \ref{app:boost-algorithms}, and~\ref{app:results} provide detailed algorithms and experimental protocols. 

\Needspace{12\baselineskip}%
\item {\bf Open access to data and code}
    \item[] Question: Does the paper provide open access to the data and code, with sufficient instructions to faithfully reproduce the main experimental results, as described in supplemental material?
    \item[] Answer: \answerNo{}
    \item[] Justification: Dataset sources and experimental settings are provided in Table~\ref{tab:datasets} and Appendix~\ref{app:results}; an openly accessible implementation with reproduction instructions is not provided.

\Needspace{12\baselineskip}%
\item {\bf Experimental setting/details}
    \item[] Question: Does the paper specify all the training and test details (e.g., data splits, hyperparameters, how they were chosen, type of optimizer) necessary to understand the results?
    \item[] Answer: \answerYes{}
    \item[] Justification: Section~7 and Appendices~\ref{app:forest-algorithms}--\ref{app:results} specify the algorithms, preprocessing, hyperparameters, seeds, and evaluation metrics; Appendix~\ref{app:synthetic-drift} describes the synthetic protocol.

\Needspace{12\baselineskip}%
\item {\bf Experiment statistical significance}
    \item[] Question: Does the paper report error bars suitably and correctly defined or other appropriate information about the statistical significance of the experiments?
    \item[] Answer: \answerYes{}
    \item[] Justification: Table~\ref{tab:main-datasets} reports means and sample standard deviations over three model seeds on fixed streams; Figure~\ref{fig:synthetic-regression} shows seed means and ranges. Their interpretation is described in Appendices~\ref{sec:limitations} and~\ref{app:synthetic-drift}.

\Needspace{11\baselineskip}%
\item {\bf Experiments compute resources}
    \item[] Question: For each experiment, does the paper provide sufficient information on the computer resources (type of compute workers, memory, time of execution) needed to reproduce the experiments?
    \item[] Answer: \answerYes{}
    \item[] Justification: Appendices~\ref{app:protocol} and~\ref{sec:synth_drift} report hardware, CPU time, and memory for the resource benchmark. 
    
\Needspace{10\baselineskip}%
\item {\bf Code of ethics}
    \item[] Question: Does the research conducted in the paper conform, in every respect, with the NeurIPS Code of Ethics \url{https://neurips.cc/public/EthicsGuidelines}?
    \item[] Answer: \answerYes{}
    \item[] Justification: The research follows the NeurIPS Code of Ethics and evaluates online ensemble methods on existing public benchmarks and synthetic streams.

\Needspace{10\baselineskip}%
\item {\bf Broader impacts}
    \item[] Question: Does the paper discuss both potential positive societal impacts and negative societal impacts of the work performed?
    \item[] Answer: \answerNo{}
    \item[] Justification: The paper focuses on methodological analysis and benchmark evaluation, without a discussion of potential positive and negative societal impacts.
    
\Needspace{11\baselineskip}%
\item {\bf Safeguards}
    \item[] Question: Does the paper describe safeguards that have been put in place for responsible release of data or models that have a high risk for misuse (e.g., pre-trained language models, image generators, or scraped datasets)?
    \item[] Answer: \answerNA{}
    \item[] Justification: The paper does not release high-risk pretrained models, scraped datasets, or other assets requiring controlled-release safeguards.

\Needspace{11\baselineskip}%
\item {\bf Licenses for existing assets}
    \item[] Question: Are the creators or original owners of assets (e.g., code, data, models), used in the paper, properly credited and are the license and terms of use explicitly mentioned and properly respected?
    \item[] Answer: \answerYes{}
    \item[] Justification: The paper credits methods and software and identifies dataset sources and software versions (Table~\ref{tab:datasets}; Appendix~\ref{app:protocol}).

\Needspace{9\baselineskip}%
\item {\bf New assets}
    \item[] Question: Are new assets introduced in the paper well documented and is the documentation provided alongside the assets?
    \item[] Answer: \answerNA{}
    \item[] Justification: The paper does not release new datasets, models, or software assets.

\Needspace{12\baselineskip}%
\item {\bf Crowdsourcing and research with human subjects}
    \item[] Question: For crowdsourcing experiments and research with human subjects, does the paper include the full text of instructions given to participants and screenshots, if applicable, as well as details about compensation (if any)? 
    \item[] Answer: \answerNA{}
    \item[] Justification: The study uses existing benchmark data and synthetic streams and does not recruit participants, conduct crowdsourcing, or carry out a new human-subject study.

\Needspace{13\baselineskip}%
\item {\bf Institutional review board (IRB) approvals or equivalent for research with human subjects}
    \item[] Question: Does the paper describe potential risks incurred by study participants, whether such risks were disclosed to the subjects, and whether Institutional Review Board (IRB) approvals (or an equivalent approval/review based on the requirements of your country or institution) were obtained?
    \item[] Answer: \answerNA{}
    \item[] Justification: The study uses existing benchmark data and synthetic streams; no participants are recruited and no participant-facing interventions are conducted.

\Needspace{13\baselineskip}%
\item {\bf Declaration of LLM usage}
    \item[] Question: Does the paper describe the usage of LLMs if it is an important, original, or non-standard component of the core methods in this research? Note that if the LLM is used only for writing, editing, or formatting purposes and does \emph{not} impact the core methodology, scientific rigor, or originality of the research, declaration is not required.
    \item[] Answer: \answerNA{}
    \item[] Justification: LLMs are not components of the core research methods or experimental evaluation.

\end{enumerate}

\end{document}